\documentclass[10pt,twocolumn,letterpaper]{article}
\usepackage[T1]{fontenc} %

\usepackage[pagenumbers]{cvpr}
\usepackage{multirow}
\usepackage{array}

\newcommand{\ours}{MoDo}   %
\newcommand{\bu}{\mathbf{u}}
\newcommand{\bv}{\mathbf{v}}
\newcommand{\bx}{\mathbf{x}}
\renewcommand{\paragraph}[1]{\par\vspace{.4em}\noindent\textbf{#1}\hspace{.5em}}
\usepackage{capt-of}

\definecolor{linkblue}{rgb}{0.21,0.49,0.74}
\usepackage[pagebackref,breaklinks,colorlinks,allcolors=linkblue]{hyperref}
\newcommand{\suppref}[1]{\ref{#1}}
\newcommand{\BeginSupplementList}{}
\title{Motion from Doppler: Evaluating and Correcting Vehicle Motion\\in Dynamic Gaussian Splatting of Driving Scenes}

\author{Jianyu Wang$^{1}$\quad Junchen Liu$^{2}$\quad Yinhe Li$^{1}$\quad Xuyuan Lin$^{1}$\\
Zeyu Li$^{1}$\quad Mingxuan Song$^{1}$\quad Kaizhi Wang$^{1}$\\[3pt]
{\normalsize $^{1}$Shanghai Jiao Tong University\qquad $^{2}$The Chinese University of Hong Kong, Shenzhen}}

\begin{document}
\twocolumn[{%
  \renewcommand\twocolumn[1][]{#1}%
  \maketitle
  \begin{center}
    \includegraphics[width=\textwidth]{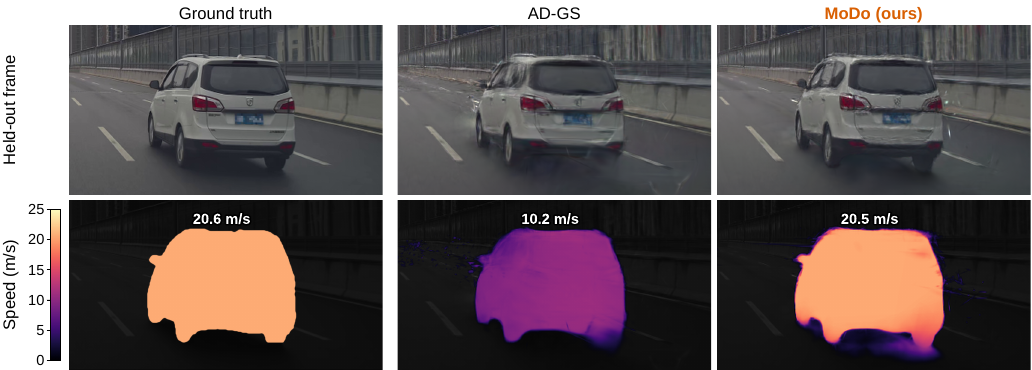}
    \captionof{figure}{\textbf{Same images, different motion.}
    Top: a held-out frame, that is, a camera frame withheld from training, as recorded and as rendered by AD-GS~\cite{ADGS} and by \ours{}.
    Bottom: the speed over the ground of what each method renders, next to the true speed of the vehicle.
    The two renders look alike, yet the SUV, which drives away at 20.6\,m/s, moves at 10.2\,m/s in AD-GS and at 20.5\,m/s in \ours{}.
    The frame lies between two training frames 0.2\,s apart; the model speeds are medians at the LiDAR points on the vehicle.}
    \label{fig:teaser}
  \end{center}
}]

\begin{abstract}
Dynamic Gaussian splatting reconstructs driving scenes that re-render convincingly, yet the reconstructed vehicles do not necessarily move correctly.
On OmniHD-Scenes, three recent self-supervised methods achieve up to 29.9\,dB PSNR on held-out frames while moving vehicles at only 1--17\% of the ground-truth speed.
The error remains hidden because a monocular camera can barely observe motion along its line of sight and held-out frames lie between training frames, which bound the position error.
We evaluate motion causally: a reconstruction built from 3\,s of history must extrapolate the next 1.9\,s, so velocity errors become position errors that images cannot hide.
This exposes a second problem: even for rigid vehicle instances started from a LiDAR-track velocity, photometric training makes this velocity unreliable at the last training frame.
Automotive radar measures the missing line-of-sight component through Doppler.
\ours{} (Motion from Doppler) initializes each instance from a velocity fused from the LiDAR track and Doppler and keeps it in training with an instance-gated Doppler loss.
On 20 test scenes, \ours{} halves the 1--2\,s forecast error of the same instances trained without radar.
Constraining the velocity to the LiDAR track during training reduces this error by about a third, and Doppler yields a further one-third reduction.
\ours{} matches direct extrapolation of the fused measurement and produces a renderable scene.
A shuffled-Doppler control and twelve synthetic scenes with exact motion confirm that the gain arises from the Doppler values.
\end{abstract}

\section{Introduction}
\label{sec:intro}

Self-supervised dynamic Gaussian splatting~\cite{Kerbl3DGS,PVG,DeSiReGS,ADGS,S3Gaussian} turns a short driving log into a scene that can be re-rendered at new times and viewpoints, and it is judged by how well it re-renders held-out frames of the training camera.
A scene used for simulation must also \emph{move} correctly: a vehicle that is in the right place at every training frame but moves at the wrong speed is wrong as soon as the scene is extrapolated beyond the log.

We first measure this on OmniHD-Scenes~\cite{OmniHDScenes}, which provides cameras, LiDAR, six 4D radars and annotated boxes.
Under a common protocol, the best of three recent methods reaches 29.9\,dB PSNR on held-out frames.
Yet across all three, moving vehicles travel on average at only 1--17\% of their true speed, and most of the opacity inside a moving box belongs to Gaussians that barely move.
The reconstructions look right but move wrong.

The error goes unnoticed for two reasons.
First, a monocular camera barely observes motion along its line of sight.
Second, each held-out frame lies between two training frames, and these bound the position error that a wrong velocity can cause.
In \cref{fig:teaser}, AD-GS~\cite{ADGS} and our method, \ours{}, render a held-out frame almost identically, yet AD-GS moves the vehicle at half its true speed.
We therefore evaluate motion causally: models see 3\,s of history and must extrapolate the next 1.9\,s.

This evaluation exposes a second problem.
Even without radar, moving each vehicle as one rigid instance that starts from its \emph{LiDAR track}, a line fitted to its LiDAR points over time, restores most of the motion when frames are dense.
Yet after photometric training, these instances forecast \emph{worse} than the same track extrapolated without any training.
Training makes the velocity at the last training frame unreliable, and inserting a measured velocity after training breaks the scene unless appearance is refit.

Automotive radar measures exactly the missing component: each return carries a Doppler velocity along the radar's line of sight, which for a front radar is nearly the camera's.
Doppler has already supervised deformation in 4D Gaussian splatting on OmniHD-Scenes~\cite{FourDRadarGS}, but that work is judged by images alone, which barely register line-of-sight motion.
\ours{} puts the measurement into training and keeps it there (\cref{fig:method}).
It replaces the per-Gaussian motion of AD-GS by rigid instances, starts each from a velocity fused from its LiDAR track and Doppler, and keeps this velocity with a Doppler loss gated by instance.
A few returns then move the whole vehicle, where a point-wise loss reaches only the Gaussians next to a return.

\paragraph{Contributions.}
\begin{itemize}
\item \textbf{A causal evaluation protocol for vehicle motion}, in which a reconstruction built from 3\,s of history must forecast the next 1.9\,s.
\item \textbf{The degradation of a measured velocity by photometric training}: rigid instances forecast worse after training than the LiDAR tracks from which they were initialized.
\item \textbf{\ours{}}, a method that fuses LiDAR and radar Doppler into per-instance velocity and retains it via an instance-gated Doppler loss, halving the forecast error relative to the same instances trained without radar.
\end{itemize}

\section{Related work}
\label{sec:related}

\paragraph{Evaluating reconstructions beyond appearance.}
DyCheck and EUVS~\cite{DyCheck,EUVS} showed that evaluation near the training trajectory overrates dynamic and urban view synthesis; evaluation between training frames likewise overrates motion along the line of sight.
Appearance does not imply correct geometry or physics~\cite{ThreeDGSRealSurfaces,WorldLens,PhysGaia}, and high-quality rendering need not identify consistent motion~\cite{FreeTimeGSpp}; coupling viewpoint and time along one trajectory confuses view- and time-dependent appearance~\cite{PhysConsistent4D}.
Driving reconstructions score motion as scene flow on observed frames~\cite{EmerNeRF,STORM}, and monocular 4D reconstruction models motion uncertainty~\cite{UncertaintyMatters,GP4DGS}.
Closest to ours, HUGS~\cite{HUGS} reports that, without a motion model, photometric refinement of noisy boxes increases pose error, and NeuRAD~\cite{NeuRAD} that learned sensor poses misalign with the evaluation poses; we show the same effect for a measured object velocity under causal forecasting.

\paragraph{Dynamic urban scene reconstruction.}
Gaussian splatting~\cite{Kerbl3DGS} has been extended to driving logs with box-supervised, refinable object layers~\cite{StreetGaussians,OmniRe} and, without boxes, with periodic motion and temporal opacity~\cite{PVG,DeSiReGS}, object-aware B-spline deformation~\cite{ADGS} or feature planes~\cite{S3Gaussian}, following emergent neural fields~\cite{EmerNeRF}; such reconstructions drive closed-loop simulators~\cite{HUGSIM,NeuroNCAP,SplatAD}.
The rigid instances of our variants relate to SE(3) spline motion bases~\cite{SE3BSplineGS} and to label-free instance-aware reconstruction~\cite{DIALGS}.
Other work learns velocity or flow fields~\cite{VeloGauss,Flux4D} or extrapolates scenes as dynamical systems~\cite{EvoGS,ODEGS}, judged by rendering future frames.
Our baselines supervise motion with cameras only and are judged by re-rendering, leaving line-of-sight motion unconstrained.

\paragraph{Radar in reconstruction and motion estimation.}
On OmniHD-Scenes, 4DRadar-GS~\cite{FourDRadarGS} uses radar to segment moving objects and supervises their deformation with optical flow and a per-Gaussian Doppler loss, judged by rendering.
Any4D~\cite{Any4D} accepts simulated Doppler in feed-forward 4D reconstruction, RIGS~\cite{RIGS} de-aliases Doppler for radial velocity in a camera--radar occupancy network, and TriO~\cite{TriO} self-supervises an occupancy world model with radar.
Radar is also rendered, including Doppler tensors of dynamic scenes~\cite{DART,RadarFields,RF4D,RadarSplat,DyRAD}.
Doppler gives velocity with optical flow~\cite{FullVelocityRadarCam,CaRLiV} or per scan~\cite{InstantVelocityHeading} and guides scene flow~\cite{CMFlow,RadarMP,IterFlow} and tracking~\cite{DopplerTracking}.
None tests a reconstruction's motion beyond its training frames; we use radar to set, keep and check the rigid motion of reconstructed instances.

\paragraph{Forecasting.}
Forecasting models~\cite{SHARP,BeyondSight,CRISP} and occupancy or Gaussian world models~\cite{UnO,GEM,Envision4D} are trained to predict the future; we test whether a reconstruction that was only fitted to its history extrapolates correctly.

\section{Velocity ambiguity under\texorpdfstring{\\}{ }image supervision}
\label{sec:analysis}
Fitting the training images does not determine the speed of the vehicles.
On our test scenes, trained on the first 3\,s, the original, deformable AD-GS moves its vehicles at 13\% of their true speed at the last training frame $t_c$, and \ours{} at 98\%.
Yet both reach 48.0\,dB PSNR on the training images, with a median paired difference of 0.06\,dB.
Three properties of image supervision and evaluation explain this.

\paragraph{Line-of-sight motion is weakly observed.}
Consider a vehicle of width $W$ at range $\rho$ on the optical axis of a camera with focal length $f$.
Moving it by $\delta$ across the line of sight shifts its image by $f\delta/\rho$ pixels; moving it along the line of sight keeps the image centered and scales it by $\rho/(\rho+\delta)$, which moves each edge by about $fW\delta/(2\rho^2)$.
The second shift is $2\rho/W$ times smaller, whatever the focal length.
For $\rho=30$\,m and $W=1.8$\,m the factor is 33: 1\,m of motion shifts the image by 27\,px sideways but each edge by 0.8\,px along the line of sight ($f\approx825$\,px in our crop).
Monocular video confuses this motion with depth~\cite{DynamoDepth}, which matters for driving: over 99\% of the annotated moving boxes in our development scenes move within $30^\circ$ of the line of sight (Supp.~\suppref{sec:supp:los}).
A front radar measures exactly this component: ours is 0.8\,m off the camera's axis, so the lines of sight to a vehicle 30\,m ahead differ by under $2^\circ$.

\paragraph{Interpolation bounds the error; forecasting lets it grow.}
If a model reproduces the training frames at $t_a$ and $t_b$, a velocity error $\Delta v(t)$ that keeps both frames correct leaves a position error $|e(t)|\le\max|\Delta v|\cdot\min(t-t_a,\,t_b-t)$ in between, at most $0.1\,\text{s}\cdot\max|\Delta v|$ when every fourth frame of a 10\,Hz log is held out, as is common.
After $t_c$, the same error grows as $\Delta v\,(t-t_c)$: 1.1--1.9\,s ahead it is 11--19 times that bound.
Interpolation frames therefore test appearance more than motion, and a forecast tests the velocity itself.

\paragraph{Appearance can stand in for motion.}
Under these weak constraints a model can match every training image by making Gaussians appear and disappear instead of moving them.
We measure this as the \emph{static mass} of a moving box, the opacity-weighted share of its visible Gaussians that move slower than 30\% of the true speed; it is 0.76--1.00 for the three baselines (\cref{tab:baselines}).
Likewise, training can change a measured velocity at no cost in the images.
On the development scenes we compare two versions of the same rigid instances started from the LiDAR-track velocity: one, \emph{LiDAR init}, is trained as usual; the other keeps the velocity frozen while its appearance trains.
Both fit the training images equally well, at 48.4\,dB with a median paired difference of 0.05\,dB, yet the trained version forecasts 49\% worse.
Once appearance has adapted, the photometric loss barely distinguishes line-of-sight velocities.
This ambiguity explains what our experiments find: training changes a measured initial velocity, a velocity inserted afterwards breaks the scene until appearance is refit, and a measurement that supervises the velocity throughout training, as in \ours{}, preserves its accuracy.

\section{Method}
\label{sec:method}

\begin{figure*}[t]
  \centering
  \includegraphics[width=\textwidth]{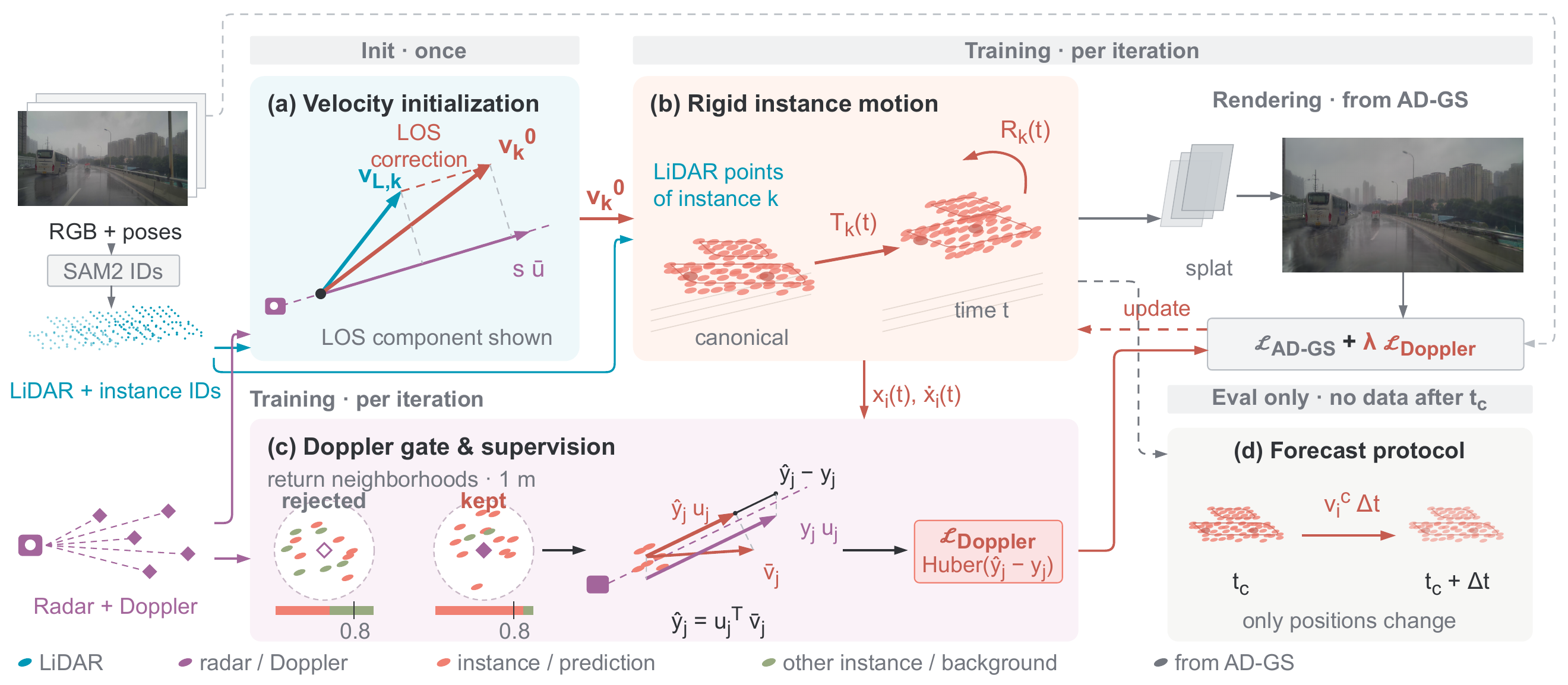}
  \caption{\textbf{Overview of \ours{}.}
  Radar Doppler initializes instance motion and supervises it throughout training.
  (a)~Radar returns associated with instance~$k$ give a radial velocity~$s$ along their mean line of sight (LOS)~$\bar\bu$, which is fused with the LiDAR-track velocity~$\bv_{L,k}$ into~$\bv_k^0$ (\cref{eq:fusion}).
  (b)~The instance's Gaussians share one rigid motion $R_k(t),T_k(t)$, whose translation starts at the constant velocity~$\bv_k^0$; AD-GS's~\cite{ADGS} renderer and losses are kept.
  (c)~Gated Doppler loss: a return supervises a group (one instance or the background) only if that group holds at least 80\% of the weight in the return's 1\,m neighborhood; the loss compares the Doppler~$y_j$ with the group's velocity along the line of sight~$\bu_j$.
  (d)~Forecast protocol: after the last training frame~$t_c$, each object Gaussian moves on with its velocity at~$t_c$, $\bv_i^c$.}
  \label{fig:method}
  \vspace{-5mm}
\end{figure*}

We build on AD-GS~\cite{ADGS} and keep its losses, densification and appearance model.
In AD-GS, object Gaussians start from the LiDAR points inside SAM2~\cite{SAM2} instance masks of the training images; each carries the mask's track id, its instance~$k$.
Each object Gaussian follows its own B-spline-plus-Fourier curve and is visible only in a learned time window, its temporal mask; a global translation $b(t)$ moves all Gaussians.
Under image supervision, most of a moving vehicle's opacity sits on Gaussians that barely move (\cref{sec:analysis}).
A Doppler loss repairs this only in part: with one curve per Gaussian, a radar return corrects the few Gaussians next to it, not the vehicle.
We therefore move each instance as one rigid body, fuse its initial velocity from LiDAR and radar, and keep it with a gated Doppler loss (\cref{fig:method}).

\subsection{Rigid instance motion}
\label{sec:rigid}
We replace the per-Gaussian object curves by one rigid motion per instance $k$ (\cref{fig:method}b),
\begin{equation}
  \bx_i(t) = R_k(t)\,(\bx_i - \mathbf{c}_k) + \mathbf{c}_k + T_k(t) + b(t),
  \label{eq:rigid}
\end{equation}
where $\bx_i$ is the canonical position of Gaussian $i$ of instance $k$, $\mathbf{c}_k$ the center of the instance's initial points, $T_k(t)$ a translation and $R_k(t)=\exp([\mathbf{w}_k(t)]_\times)$ a rotation with axis-angle vector $\mathbf{w}_k(t)$.
$T_k$ and $\mathbf{w}_k$ use AD-GS's B-spline and Fourier basis, with 20 coefficients per axis in the forecast protocol, so an instance can accelerate and turn.
Orientations are composed with $R_k(t)$.
Cloned and split Gaussians inherit their instance; the temporal masks are unchanged.

\subsection{Radar-initialized velocity}
\label{sec:radarinit}
Images do not determine an instance's velocity, so it starts from a measured one.
LiDAR alone gives its \emph{LiDAR track}: a straight line fitted over time to the median of its LiDAR points in each training frame, with planar velocity $\bv_{L,k}$ and uncertainty $\sigma_L$ from the fit residual.
The track is unreliable for vehicles seen in few frames, whereas every radar sweep measures radial velocity directly, so we fuse the two per instance.
Each radar return is assigned to the instance whose LiDAR points are nearest, within 1\,m in the ground plane; an instance's static returns are dropped as clutter if enough others move.
The remaining returns give a signed radial velocity $s$ along their mean line of sight $\bar\bu$, with uncertainty $\sigma_R$.
We correct the LiDAR velocity along $\bar\bu$ (\cref{fig:method}a),
\begin{equation}
  \bv_k^0 = \bv_{L,k} + \bar\bu\,w\,(s-\bar\bu^\top\bv_{L,k}),\qquad w=\frac{\sigma_L^2}{\sigma_L^2+\sigma_R^2},
  \label{eq:fusion}
\end{equation}
so a well-tracked vehicle ($w\approx0$) keeps its LiDAR velocity, while a poorly tracked one ($w\approx1$) takes its line-of-sight velocity from radar.
With at least five returns spanning $10^\circ$ in azimuth, radar gives a planar velocity~\cite{KellnerDoppler} and also corrects the component across $\bar\bu$, with a smaller weight.
Returns of a neighboring car can give a confident but wrong Doppler: when LiDAR and radar disagree along $\bar\bu$ by more than three combined standard deviations, we keep the LiDAR velocity, unless its own speed is implausible.
The instance starts on the line $T_k^0(t)=\bv_k^0(t-\bar t)$, with $\bar t$ the mean time of its training frames, and each of its LiDAR points is moved to the canonical frame, $\bx_i = \bx^{\text{LiDAR}}_i - T_k^0(t_i)$, with $t_i$ the time of the point's frame.
We call this step \emph{radar initialization}; Supp.~\suppref{sec:supp:A} lists all settings and an example.

\subsection{Instance-gated Doppler loss}
\label{sec:gate}
Photometric training changes the initial velocity, so each step also draws one radar sweep, taken at time $t$.
For each return $j$, with line of sight $\bu_j$ and ego-motion-compensated Doppler $y_j$, we take the up to eight nearest Gaussians $n$ within 1\,m with opacity $\alpha_n>0.05$ at time $t$, and weight them by $\omega_{jn}\propto\exp(-d_{jn}^2/2\sigma_d^2)\,\alpha_n$, where $d_{jn}$ is their distance to the return and $\sigma_d=0.5$\,m.
The gate (\cref{fig:method}c) assigns every neighbor to a group, the background or one instance, and keeps the return only if one group holds at least 80\% of the weight.
The return then supervises that group alone, so returns of other vehicles and clutter do not pull an instance; an instance with fewer than two such returns in a sweep is skipped.
With the weights renormalized within the group, the predicted Doppler is $\hat y_j=\bu_j^\top\bar\bv_j$ with $\bar\bv_j=\sum_n\omega_{jn}\dot\bx_n(t)$, where $\dot\bx_n$ is the velocity of Gaussian $n$.
Background Gaussians move only with $b(t)$, so background returns constrain this global term.
The loss is the mean of $\lambda\,\text{Huber}_{1\,\text{m/s}}(\hat y_j-y_j)$ over the retained returns, with $\lambda=0.01$.
Neighbors and weights are detached: the loss can change velocities but cannot be lowered by moving or hiding Gaussians.
Without the gate, the loss is close to the per-Gaussian radial loss of 4DRadar-GS~\cite{FourDRadarGS}, used there with optical flow; on the original AD-GS, which has its own flow loss, it is our \emph{point-wise Doppler} baseline.

\section{Experiments}
\label{sec:exp}

\subsection{Setup}
\label{sec:protocol}
\paragraph{Data.}
We develop the method on six \emph{development scenes} of OmniHD-Scenes~\cite{OmniHDScenes}, covering urban, highway, night and rain, and evaluate it on 20 \emph{test scenes}: the clips with the most moving objects in each lighting, road and weather stratum, at ego speeds above 4\,m/s, 14 from the official validation and test splits and 6 training-split clips we had not used.
Each scene has 50 frames at 10\,Hz.
Following 4DRadar-GS~\cite{FourDRadarGS}, we train with the front camera and the front radar; the two side radars are kept for a check.
LiDAR points of the training frames initialize all methods.
Ground-truth boxes, annotated at 2\,Hz keyframes and interpolated in between, are used only for evaluation; a box is \emph{moving} if its center moves faster than 1\,m/s.

\paragraph{Protocols.}
\emph{Dense}: in each scene every fourth frame is held out, as in~\cite{FourDRadarGS}, leaving 38 training and 12 held-out frames.
\emph{Forecast}: seven training frames 0, 5, \dots, 30 cover 3\,s at the 2\,Hz annotation rate, with all radar sweeps (13.2\,Hz) up to frame 30, the last training frame $t_c$; no later data is used.
\label{sec:propagate}
After $t_c$, each object Gaussian keeps its velocity $\bv_i^c=[\bx_i(t_c)-\bx_i(t_c-0.1\,\text{s})]/0.1\,\text{s}$, with orientation, opacity and appearance fixed (\cref{fig:method}d), and its positions 0.1--1.9\,s ahead are scored against the boxes.
With this sparse history the images do not fix the motion between frames; a 10\,Hz history gives the same conclusions.
The test scenes, protocols and metrics were fixed beforehand.

\paragraph{Models and baselines.}
We compare with three self-supervised methods that use no boxes: DeSiRe-GS~\cite{DeSiReGS}, built on PVG~\cite{PVG}, AD-GS~\cite{ADGS} and S$^3$Gaussian~\cite{S3Gaussian}.
4DRadar-GS~\cite{FourDRadarGS} has no public code, so \emph{point-wise Doppler} adds a Doppler loss like its own, without our gate, to deformable AD-GS.
All other variants use rigid instances.
\emph{LiDAR init} starts from the LiDAR-track velocity and trains without radar.
\emph{Anchored LiDAR} adds a loss that holds the instance velocity to that track during training.
\ours{} starts from the fused velocity and trains with the gated Doppler loss.
Two \emph{training-free lines} move a vehicle's LiDAR points at $t_c$ with a measured velocity and no reconstruction: the \emph{LiDAR line} with the LiDAR-track velocity, the \emph{LiDAR+radar line} with that velocity fused with the radar's last second, whereas \ours{}'s initial velocity fuses all 3\,s.
\emph{Shuffled Doppler} is \ours{} with the Doppler values permuted within each sweep, in initialization and loss.

\paragraph{Implementation.}
All variants use AD-GS's official configuration with 60k iterations and the same priors from Depth Anything V2~\cite{DepthAnythingV2}, SAM2~\cite{SAM2} and CoTracker3~\cite{CoTracker3}, computed on training frames only; DeSiRe-GS and S$^3$Gaussian use their official configurations.
Renders of $960\times540$ pixels are scored on a common $926\times516$ crop.
A \emph{run} is one training of one model on one scene; in the forecast protocol each model has two runs per test scene and three per development scene, tables mark comparisons with fewer runs, and the dense protocol uses one.

\subsection{Images agree, motion does not}
\label{sec:exp:diagnosis}
\paragraph{Metrics.}
Held-out frames are scored by PSNR and LPIPS-VGG~\cite{LPIPS} on the crop, by \emph{dynamic PSNR} inside projected moving boxes and by \emph{box LPIPS} on their crops.
Motion is scored at the keyframes: for each moving box, enlarged by 10\%, the opacity-weighted mean velocity $\hat\bv$ of all visible Gaussians inside it is compared with the box velocity $\bv$, a central difference over $\pm0.5$\,s.
This gives the GT velocity error $|\hat\bv-\bv|$, the speed ratio $|\hat\bv|/|\bv|$ and the static mass of \cref{sec:analysis}.
Velocities and opacities are each method's own.

\begin{figure}[t]
  \centering
  \includegraphics[width=\linewidth]{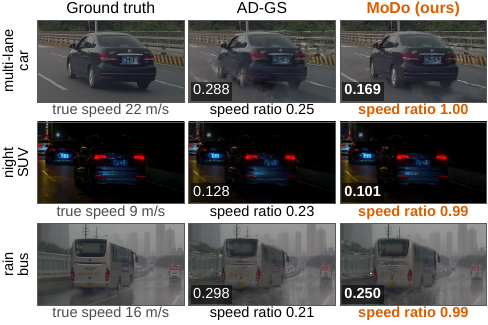}
  \caption{\textbf{Images agree, motion does not.} Held-out frames of the dense protocol in three of the six development scenes, chosen by rule (all: Supp.~\suppref{sec:supp:dense}). Inset: box LPIPS of the marked vehicle (lower is better); below: its true speed and speed ratios.}
  \label{fig:qual}
  \vspace{-5mm}
\end{figure}

\paragraph{Diagnosis.}
In the dense protocol of \cref{tab:baselines}, no baseline moves its vehicles at the right speed: on the development scenes their speed ratios are 0.01--0.17 and their static masses 0.76--1.00.
The images do not show it: on the test scenes AD-GS and \ours{} reach 29.93 and 30.00\,dB PSNR but speed ratios of 0.15 and 0.86 (single vehicles: \cref{fig:teaser,fig:qual}).
The failure is directional: AD-GS recovers 76\% of the velocity across the camera's line of sight but 10\% of the velocity along it, with less along than across in each of the five scenes with lateral motion (Supp.~\suppref{sec:supp:los_split}).

The baselines behave as published.
On OmniHD-Scenes they rank as in~\cite{FourDRadarGS}, where S$^3$Gaussian is also over 5\,dB below AD-GS.
On KITTI~\cite{KITTI}, AD-GS's own benchmark with two cameras at 10\,Hz, our runs reproduce its PSNR, 29.11 against 29.16\,dB.
Its failure is milder there, a speed ratio of 0.39 against 0.17 in \cref{tab:baselines}, with the same direction: object Gaussians recover 93\% of the lateral component but 39\% of the line-of-sight one (Supp.~\suppref{sec:supp:kitti}).

LiDAR init already recovers most of the motion without radar: its speed ratio is 0.95 on the development and 0.83 on the test scenes.
In one test scene both leave the vehicles nearly static, at 0.22 and 0.17 (Supp.~\suppref{sec:supp:dense_heldout}).
\ours{} keeps the images and lowers the GT velocity error in 17 of the 20 test scenes, by 18\% in the median scene.

\begin{table}[t]
\caption{\textbf{Dense protocol, means over scenes} (one run each; DeSiRe: DeSiRe-GS, S$^3$G: S$^3$Gaussian). Last two rows: m/s, the last at unseen side radars. Static mass counts road in the box (object Gaussians alone, development: 0.69 for AD-GS, $\le$0.01 for ours). $^\dagger$Per-scene median (ideal: 1): mean, min, max over scenes.}
\label{tab:baselines}
\vspace{-5pt}
\centering\scriptsize
\setlength{\tabcolsep}{2pt}
\begin{tabular}{@{}l ccccc @{\hskip 6pt} ccc@{}}
\toprule
 & \multicolumn{5}{c}{6 development scenes} & \multicolumn{3}{c}{20 test scenes} \\
\cmidrule(r{4pt}){2-6}\cmidrule(l{0pt}){7-9}
 & \multicolumn{3}{c}{\emph{deformable baselines}} & \multicolumn{2}{c}{\emph{rigid (ours)}} & \emph{baseline} & \multicolumn{2}{c}{\emph{rigid (ours)}} \\
\cmidrule(r{2pt}){2-4}\cmidrule(lr{2pt}){5-6}\cmidrule(lr{2pt}){7-7}\cmidrule(l{2pt}){8-9}
 & DeSiRe & AD-GS & S$^3$G & LiDAR & \ours{} & AD-GS & LiDAR & \ours{} \\[-1.5pt]
 & & & & init & & & init & \\
\midrule
PSNR $\uparrow$ & 29.48 & 29.88 & 24.22 & 30.08 & \textbf{30.15} & 29.93 & 29.92 & \textbf{30.00} \\
LPIPS $\downarrow$ & 0.282 & 0.233 & 0.362 & \textbf{0.221} & \textbf{0.221} & 0.221 & \textbf{0.217} & \textbf{0.217} \\
Dyn.\ PSNR $\uparrow$ & 23.53 & 24.45 & 19.72 & 25.02 & \textbf{25.08} & 24.92 & 25.30 & \textbf{25.48} \\
Box LPIPS $\downarrow$ & 0.313 & 0.236 & 0.388 & 0.204 & \textbf{0.201} & 0.217 & \textbf{0.195} & \textbf{0.195} \\
\midrule
Speed ratio$^\dagger$ & 0.02 & 0.17 & 0.01 & 0.95 & 0.97 & 0.15 & 0.83 & 0.86 \\
\quad min & 0.01 & 0.11 & 0.01 & 0.91 & 0.94 & 0.07 & 0.11 & 0.17 \\
\quad max & 0.04 & 0.31 & 0.03 & 0.99 & 1.00 & 0.28 & 1.01 & 0.99 \\
Static mass $\downarrow$ & 0.96 & 0.76 & 1.00 & 0.17 & 0.15 & 0.77 & 0.27 & 0.24 \\
GT vel.\ err.\ $\downarrow$ & 14.48 & 12.45 & 14.86 & 2.87 & \textbf{2.15} & 9.36 & 3.32 & \textbf{2.61} \\
Unseen radar $\downarrow$ & 14.63 & 12.80 & 14.76 & 7.45 & \textbf{6.54} & 9.58 & 6.19 & \textbf{4.96} \\
\bottomrule
\end{tabular}
\vspace{2.7pt}
\end{table}

\paragraph{Doppler for an unseen radar.}
\label{sec:exp:audit}
A reconstruction that moves correctly can predict the measurements of a radar it never saw.
At each return of the two side radars with Doppler $|y|>1$\,m/s, we compare $y$ with the model's radial velocity from its visible Gaussians within 1\,m.
On the test scenes the error falls from 9.58\,m/s for AD-GS to 6.19 for LiDAR init and 4.96 for \ours{} (\cref{tab:baselines}).
The check needs no labels and separates deformable from rigid models, but not models of similar accuracy: the side radars see nearly the same radial component as the training radar, and the error has a floor near 4\,m/s (Supp.~\suppref{sec:supp:audit}).

\begin{table*}[t]
\caption{\textbf{Forecast protocol: change in \ours{}'s displacement error 1--2\,s ahead against each reference} (negative: \ours{} better; median per-run change, 95\% confidence interval (CI) [lower, upper], runs with \ours{} better). One run: AD-GS rows, shuffled Doppler (test); two: anchored LiDAR (development). $^\dagger$Other GPU, like AD-GS (development); AD-GS differs by under 1\%. Bold: main result.}
\label{tab:forecast}
\vspace{-5pt}
\centering\small
\setlength{\tabcolsep}{7pt}
\begin{tabular}{@{}l r@{\ }l c @{\hskip 18pt} r@{\ }l c@{}}
\toprule
 & \multicolumn{3}{c}{Test: 18 of 20 scenes $\times$ 2 runs} & \multicolumn{3}{c}{Development: 6 scenes $\times$ 3 runs} \\
\cmidrule(r{12pt}){2-4}\cmidrule(l{0pt}){5-7}
\ours{} compared with & \multicolumn{2}{c}{error change [95\% CI]} & runs better & \multicolumn{2}{c}{error change [95\% CI]} & runs better \\
\midrule
AD-GS (deformable, no radar) & $-93\%$ & [$-96$, $-90$] & 18/18 & $-95\%$ & [$-98$, $-93$] & 6/6 \\
AD-GS + point-wise Doppler$^\dagger$ & $-79\%$ & [$-91$, $-68$] & 17/18 & $-87\%$ & [$-93$, $-85$] & 6/6 \\
\midrule
LiDAR init (rigid, no radar) & {\boldmath$-52\%$} & [$-77$, $-46$] & 36/36 & {\boldmath$-56\%$} & [$-78$, $-48$] & 18/18 \\
\quad along the line of sight & $-67\%$ & [$-85$, $-53$] & 36/36 & $-73\%$ &  & 18/18 \\
\quad lateral & $+5\%$ & [$-5$, $+21$] & 16/36 & $+6\%$ &  & 7/18 \\
anchored LiDAR (rigid, no radar) & $-33\%$ & [$-47$, $-14$] & 29/36 & $-21\%$ & [$-51$, $+21$] & 8/12 \\
\midrule
LiDAR line (training-free) & $-30\%$ & [$-41$, $-15$] & 29/36 & $-40\%$ & [$-58$, $-5$] & 15/18 \\
LiDAR+radar line (training-free) & $-14\%$ & [$-20$, $+1$] & 24/36 & $-34\%$ & [$-40$, $-9$] & 16/18 \\
\midrule
shuffled Doppler (its error relative to \ours{}'s) & $+198\%$ & [$+143$, $+591$] & 16/16 & $+367\%$ & [$+82$, $+877$] & 18/18 \\
\bottomrule
\end{tabular}
\vspace{-9.2pt}
\end{table*}

\begin{figure}[t]
  \centering
  \includegraphics[width=\linewidth]{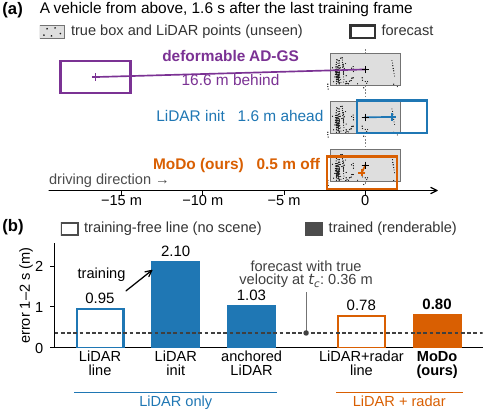}
  \caption{\textbf{Forecast on the test scenes.} (a)~A typical vehicle (median gain in the median scene): its box at $t_c$ moved with each model's velocity; labels: displacement error. (b)~Median over the 36 runs of the per-run median error, on the 1365 pairs shared by all five; dashed: forecast with the true velocity at $t_c$. The ratio of two bars is not the median per-run change of \cref{tab:forecast}.}
  \label{fig:forecast}
  \vspace{-5mm}
\end{figure}

\subsection{Forecasting on test scenes}
\label{sec:exp:forecast}
\paragraph{Reporting.}
The forecast moves the visible object Gaussians inside each moving box at $t_c$ or, for a training-free line, the vehicle's LiDAR points; their centroid displacement minus the box displacement is the \emph{displacement error}, split into line-of-sight and lateral parts.
A model \emph{loses} a vehicle with fewer than five object Gaussians at $t_c$, one vehicle in five and mostly distant ones; a comparison \emph{scores} the vehicles that neither model loses, and keeping the lost ones as stationary does not change the result (\cref{tab:checks}).
A model's error in a run is its median over the scored vehicle--frame pairs 1.1--1.9\,s after $t_c$, called 1--2\,s ahead.
We report the median over runs of the per-run relative change of one error against another; a ratio of median errors, as in \cref{fig:forecast}b, can differ.
Brackets give the 95\% confidence interval (CI) of this median, [lower, upper], from a bootstrap over scenes; if it contains zero, the sign is uncertain.

\paragraph{Main result.}
\ours{} halves the forecast error of LiDAR init on the 18 test scenes with a scored vehicle (\cref{tab:forecast,fig:forecast}); one of the other two has no moving vehicle, and in one \ours{} loses its only vehicle.
Deformable AD-GS moves its vehicles at 13\% of their true speed at $t_c$ (\cref{fig:forecast}a); its median error is 14.7\,m, against 15.0\,m for leaving every vehicle in place.
\ours{}'s error is 93\% lower than that of AD-GS and 79\% lower than that of point-wise Doppler, which recovers 69\% of the speed (Supp.~\suppref{sec:supp:pointwise}).

Against LiDAR init, \ours{} forecasts better in all 36 runs: the median per-run change is $-52\%$, and 134 of 180 vehicle-runs improve.
The gain lies along the line of sight, where the error falls by 67\%; the lateral error does not change, as expected from a radial measurement.
Shuffled Doppler loses every vehicle in two scenes and is worse in the other 16: the gain depends on the Doppler values.

\subsection{Training damages a measured velocity}
\label{sec:exp:degrade}
The trained LiDAR-init model forecasts \emph{worse} than the LiDAR line it started from (\cref{fig:forecast}b, left).
The median per-run change is $+39\%$ $[+15,+189]$ on the test scenes, where 27 of 36 runs are worse, and $+59\%$ $[-7,+244]$ on the development scenes, where the interval includes zero.
\Cref{fig:forecast}b shows medians of the errors, 0.95 and 2.10\,m, not this change; the damage is uneven: a quarter of the runs are unharmed and a few fail badly.

Three checks on the development scenes locate the damage (\cref{tab:checks}, top).
(a)~Scoring a line on LiDAR points and a model on its Gaussians is not the cause: a model with the line's velocity frozen while appearance trains scores within 3\% of the line, and trained LiDAR init is 49\% worse than it.
(b)~The flexible temporal basis is not the whole cause: with instances restricted to constant velocity, the trained model is still 22\% worse than its line.
(c)~The damage sits in the last 0.1\,s, over which the forecast reads the velocity: with the mean slope over the last second it shrinks to $+2\%$.
With the flexible basis, training thus leaves the mean motion near its initialization but makes the velocity at $t_c$ unreliable.
With the 1\,s read-out \ours{} is still 43\% better than LiDAR init.
A denser history does not prevent the damage: with 31 training frames at 10\,Hz, LiDAR init is again worse than its line, and \ours{} is 71\% better than LiDAR init.
At the same 60k iterations, hence fewer per frame, both forecast worse than with seven frames, and \ours{} is 10\% better than the two training-free lines, which coincide here (Supp.~\suppref{sec:supp:density}, \suppref{sec:supp:readout}).

\paragraph{Simpler repairs.}
Inserting a measured velocity after training raises box LPIPS by 31\% on the unseen history frames of the development scenes, because appearance has adapted to the trained velocity; a 2k-step appearance refit leaves it 10\% worse than with the velocity frozen during training (Supp.~\suppref{sec:supp:override}).
Holding the velocity to the LiDAR track during training repairs most of the damage: on the test scenes, anchored LiDAR is 31\% better than LiDAR init and ties the LiDAR line (\cref{fig:forecast}b).
Keeping a measured velocity during training is the first part of \ours{}'s gain.

\paragraph{What Doppler adds.}
\label{sec:exp:fix}
Doppler is the second part: on the test scenes \ours{} is a further 33\% better than anchored LiDAR and 30\% better than the LiDAR line (\cref{tab:forecast}).
Against the strongest label-free reference, the training-free LiDAR+radar line, \ours{} ties on the test scenes at $-14\%$ $[-20,+1]$ and is 34\% better on the development scenes.
Training with the gated loss therefore keeps the accuracy of the fused measurement and yields a renderable scene; radar initialization without this loss loses it (\cref{tab:ablation}).
Freezing the fused velocity while appearance trains is simpler but less accurate: \ours{} is 16\% better than this variant on the test scenes (\cref{tab:checks}), and the variant is 20\% worse than \ours{} on the development scenes.

\begin{table}[t]
\caption{\textbf{Checks at a glance} (change, CI and run counts as in \cref{tab:forecast}). Top: error of trained LiDAR init against its LiDAR line, and three checks. Bottom: error of \ours{} against LiDAR init, or of the two models a row names. Development; $^\ast$test scenes.}
\label{tab:checks}
\vspace{-5pt}
\centering\footnotesize
\setlength{\tabcolsep}{2pt}
\begin{tabular}{@{}l r@{\ }l c c@{}}
\toprule
\emph{Training damage} & \multicolumn{2}{l}{change [95\% CI]} & worse & Supp. \\
\midrule
LiDAR init against its LiDAR line & $+59\%$ & [$-7$, $+244$] & 15/18 & \suppref{sec:supp:readout} \\
\quad on the test scenes$^\ast$ & $+39\%$ & [$+15$, $+189$] & 27/36 & \suppref{sec:supp:density} \\
(a) Against the frozen-line model & $+49\%$ & & 5/6 & \suppref{sec:supp:unified} \\
(b) Constant-velocity instances & $+22\%$ & & 5/6 & \suppref{sec:supp:unified} \\
(c) Velocity over 1\,s, not 0.1\,s & $+2\%$ & [$-19$, $+99$] & 9/18 & \suppref{sec:supp:readout} \\
\midrule
\emph{Gain of \ours{}} & \multicolumn{2}{l}{change [95\% CI]} & better & Supp. \\
\midrule
Radar sweeps only at 7 frame times & $-59\%$ & & 6/6 & \suppref{sec:supp:tm50} \\
Gate 0.6/0.95, loss weight 0.003/0.03 & \multicolumn{2}{l}{$-57$ to $-66\%$} & 6/6 & \suppref{sec:supp:sensitivity} \\
Radar returns: all / half / a tenth & \multicolumn{2}{l}{$-62$ / $-61$ / $-34\%$} & 6/6 & \suppref{sec:supp:thin} \\
\addlinespace[2pt]
LiDAR init + LiDAR depth loss$^\ast$ & $-16\%$ & [$-36$, $-2$] & 14/19 & \suppref{sec:supp:round3} \\
\quad \ours{} against that model$^\ast$ & $-52\%$ & [$-64$, $-38$] & 18/18 & \suppref{sec:supp:round3} \\
\ours{} against frozen fused velocity$^\ast$ & $-16\%$ & [$-36$, $-7$] & 25/36 & \suppref{sec:supp:round3} \\
Official val/test scenes only$^\ast$ & $-49\%$ & [$-79$, $-39$] & 26/26 & \suppref{sec:supp:forecast} \\
Lost vehicles kept as stationary$^\ast$ & $-54\%$ & [$-76$, $-42$] & 37/38 & \suppref{sec:supp:lost} \\
\bottomrule
\end{tabular}
\vspace{-9.2pt}
\end{table}

\paragraph{Label-based references.}
Box-based methods~\cite{StreetGaussians,OmniRe,HUGS} take a box track as input, so their forecast extrapolates it.
On the test scenes, ground-truth boxes up to $t_c$ give 0.63\,m with their last 0.5\,s and 0.83\,m with a 3\,s fit; \ours{}, which uses no labels, gives 0.83\,m on the same pairs.
Without ground-truth boxes the track comes from a detector and a tracker: the dataset's supervised LiDAR detector~\cite{PointPillars} with a Kalman tracker in the style of AB3DMOT~\cite{AB3DMOT}, run on the same seven sweeps.
On the 14 test scenes outside its training split, it tracks 48\% of the pairs and is better than \ours{} on them, 0.58 against 0.82\,m; with each untracked vehicle left where it was at $t_c$, \ours{} is better, 0.90 against 5.32\,m.
A reconstruction should keep such a track rather than overwrite it (Supp.~\suppref{sec:supp:forecast}, \suppref{sec:supp:tracker}).

\subsection{Other data}
\label{sec:exp:synthetic}
\begin{figure}[t]
  \centering
  \includegraphics[width=\linewidth]{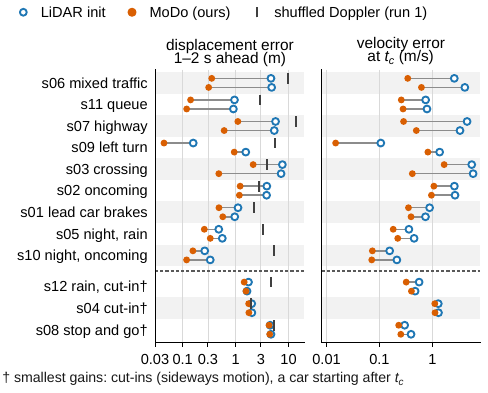}
  \caption{\textbf{Twelve scripted CARLA scenarios with exact motion,} sorted by first-run gain; rows show two training runs, the first above; tick: shuffled Doppler, first run. Left: median displacement error; right: mean velocity error at $t_c$ against the simulator.}
  \label{fig:carla}
  \vspace{-5mm}
\end{figure}

\paragraph{Synthetic scenes with exact motion.}
A simulator gives the true motion exactly.
We scripted twelve CARLA~\cite{CARLA} scenarios with the sensor layout of OmniHD-Scenes and a ray-cast radar calibrated to its front radar (Supp.~\suppref{sec:supp:carla}), and ran the unchanged pipeline in the forecast protocol.
Against LiDAR init, \ours{} lowers the displacement error and the velocity error at $t_c$ in every scenario and run, least in the three marked $\dagger$ (\cref{fig:carla}); the median displacement error over the scenarios falls from 1.88 to 0.79\,m in the first run and from 1.84 to 0.59\,m in the second.
Shuffled Doppler, trained once, is worse than \ours{} in every scenario and worse than LiDAR init in nine.
The synthetic radar has no moving clutter or multipath; with clutter and other defects added in five, the gain is kept in three and shrinks or vanishes in two.

\paragraph{A second dataset.}
On View-of-Delft~\cite{VoD} we test 29 windows of 50 frames in three pre-registered groups (Supp.~\suppref{sec:supp:vod}).
Against LiDAR init the error changes by $-23\%$ in the first (8 windows; 13 of 16 runs better), $-11\%$ in the second (11) and $-25\%$ in the third (10), against $-52\%$ on OmniHD-Scenes; only the first interval excludes zero.
Most scored cars of the second group barely move; pedestrians, which rigid instances do not fit, gain nothing.

\subsection{Ablations and checks}
\label{sec:exp:ablation}
\Cref{tab:ablation} varies the Doppler loss and the initial velocity.
The gated loss carries the gain: added to LiDAR init, it lowers the error by 61\% on the development scenes, in all 12 runs, and by 54\% on the test scenes, in 17 of 18.
Without the gate, where returns of other vehicles and clutter also pull an instance, the same loss lowers it by 27\% and 22\%, and on the development scenes the interval includes zero.
Compared directly, the gated loss is 38\% and 32\% better than the not-gated one, in 15 of 18 test scenes.

Radar initialization adds little on top of the gated loss.
Alone it gains 23\% on the test and 11\% on the development scenes, where the interval includes zero.
With the gated loss, \ours{} and that loss alone tie on the development scenes, at $+11\%$ $[-17,+17]$, and on the test scenes \ours{} has the lower median error but is better in only 7 of 18 scenes.
We keep it because \ours{} is the only variant better than LiDAR init in every test scene: in one, all three LiDAR-initialized variants fail, and \ours{}'s error is 1.8\,m against 14.4\,m for the gated loss alone.

\begin{table}[t]
\caption{\textbf{Ablation of the rigid variants (forecast).} Median displacement error 1--2\,s ahead on the pairs shared by all rows of a block; median per-run change against (a), LiDAR init, not the change between rows; runs better than (a); median velocity error at $t_c$. Fused: \cref{eq:fusion}. Runs and pairs differ from \cref{tab:forecast}. Bold: lowest. Details: Supp.~\suppref{sec:supp:round3}, \suppref{sec:supp:abl2}.}
\label{tab:ablation}
\vspace{-5pt}
\centering\footnotesize
\setlength{\tabcolsep}{2.2pt}
\begin{tabular}{@{}l l l c r@{\ }l c c@{}}
\toprule
 & initial & Doppler & error & \multicolumn{2}{c}{per-run change} & & vel.\ err. \\
 & velocity & loss & (m) & \multicolumn{2}{c}{[95\% CI]} & better & (m/s) \\
\midrule
\multicolumn{8}{@{}l}{\emph{Development (thresholds set here): 6 scenes $\times$ 2 runs}} \\
(a) & LiDAR & -- & 2.63 & \multicolumn{2}{c}{--} & -- & 1.68 \\
(b) & LiDAR & not gated & 1.44 & $-27\%$ & [$-47$, $+5$] & 8/12 & 1.37 \\
(c) & LiDAR & gated & \textbf{0.75} & $-61\%$ & [$-79$, $-54$] & 12/12 & \textbf{0.43} \\
(d) & fused & -- & 2.15 & $-11\%$ & [$-25$, $+4$] & 7/12 & 1.36 \\
(e) \ours{} & fused & gated & 0.89 & $-51\%$ & [$-85$, $-48$] & 12/12 & 0.45 \\
\midrule
\multicolumn{8}{@{}l}{\emph{Test: 18 scenes $\times$ 1 run}} \\
(a) & LiDAR & -- & 2.10 & \multicolumn{2}{c}{--} & -- & 1.53 \\
(b) & LiDAR & not gated & 1.35 & $-22\%$ & [$-59$, $-7$] & 14/18 & 0.62 \\
(c) & LiDAR & gated & 0.98 & $-54\%$ & [$-74$, $-44$] & 17/18 & 0.40 \\
(d) & fused & -- & 2.20 & $-23\%$ & [$-29$, $-14$] & 14/18 & 1.35 \\
(e) \ours{} & fused & gated & \textbf{0.91} & $-53\%$ & [$-75$, $-45$] & 18/18 & \textbf{0.38} \\
\bottomrule
\end{tabular}
\vspace{-9.2pt}
\end{table}

The gain of \ours{} over LiDAR init passes the checks of \cref{tab:checks} (bottom).
On the development scenes it holds with radar sweeps only at the seven training-frame times, so it is not due to denser sampling, with other gate thresholds and loss weights, and with half of the radar returns; with a tenth it shrinks from $-62\%$ to $-34\%$.
On the test scenes it holds on those of the official validation and test splits alone, and a LiDAR depth loss in place of radar gains 16\%, with \ours{} 52\% better than that model.
On the 21 vehicle-runs that accelerate after $t_c$, \ours{} is 74\% worse than the LiDAR+radar line, and on braking ones 40\% better; three variants that favor the recent past did not help (Supp.~\suppref{sec:supp:accel}).

\section{Limitations and conclusion}
\label{sec:conclusion}

\paragraph{Limitations.}
Our real-data evidence comes mainly from one dataset and one base method, and point-wise Doppler follows only the Doppler loss of 4DRadar-GS~\cite{FourDRadarGS}.
The common benchmarks lack the sensor we need: Waymo~\cite{Waymo} and KITTI have no radar, and nuScenes~\cite{nuScenes} has a conventional radar with few returns per vehicle.
On View-of-Delft the gain is smaller and absent on pedestrians.
Radar helps only the objects it observes, and only along the radar's line of sight: objects without returns and crossing vehicles gain little, a much sparser radar gives less, and articulated objects are untested.
Where a supervised detector and tracker has a track, on 48\% of the pairs outside its training split, its forecast is better than ours.
On accelerating vehicles \ours{} falls behind the LiDAR+radar line.
The forecast tests the learned velocity, not the rendering of future frames, which stay visually poor for every method.
Retraining the same model changes its error by 6--43\% (Supp.~\suppref{sec:supp:readout}); the main comparisons and the development ablation use at least 12 runs, most other studies one per scene.
We will release code, scene lists and the evaluation protocol, and plan to record and release a 4D-radar dataset for motion evaluation in follow-up work.

\paragraph{Conclusion.}
Dynamic Gaussian reconstructions can look right but move wrong: images barely see motion along the camera's line of sight, which Doppler measures.
A causal forecast exposes this, and shows that photometric training makes even a measured velocity unreliable.
\ours{} keeps the measurement through training, halving the forecast error of LiDAR init and matching the training-free LiDAR+radar line while producing a renderable scene.

\section*{LLM Usage Statement}
Assistants based on large language models (LLMs) were used extensively in this work.
Specifically, Claude models (provided by Anthropic and accessed through Claude Code) and OpenAI's Codex/GPT models were used to search for and summarize related work; to write and debug the code for data preparation, the modifications of AD-GS, the evaluation pipeline and the generation of figures and tables; to draft the experiment protocols (which the authors reviewed and approved before the experiments were run); to launch and monitor the experiments and to analyze their outputs; to review drafts of the paper; and to write and edit the text of the paper and of the supplementary material (including grammar polishing).
The research question and the experimental plan were chosen by the authors; the authors also checked that the numbers reported in the paper agree with the experiment outputs, and verified the references against their original sources.
The authors take full responsibility for the content of this paper.

\clearpage
\appendix
\setcounter{figure}{0}
\setcounter{table}{0}
\renewcommand{\theHfigure}{supp.\arabic{figure}}
\renewcommand{\theHtable}{supp.\arabic{table}}
\maketitlesupplementary
\addtocontents{toc}{\protect\BeginSupplementList}
\renewcommand{\thesection}{\Alph{section}}
\renewcommand{\thetable}{S\arabic{table}}
\renewcommand{\thefigure}{S\arabic{figure}}

\noindent This supplement gives the per-scene and per-run results, the controls and the method details behind the statements of the paper, which refers to it by section number (Supp.~A--I). Each subsection can be read on its own. Figures and tables of this supplement are numbered S1, S2, \dots; a number without S refers to the paper.

\paragraph{Video.}
The companion video (1\,min\,55\,s, no audio, played at half speed) is not included in this preprint. It shows over time what Fig.~1 and Fig.~4a of the paper show at one instant.
Part~1 is the dense protocol on all six development scenes and all 50 frames of each clip, with the held-out frames marked: the ground-truth image and the renders of AD-GS and \ours{}, and below them the speed of what each pixel shows relative to the static scene, with the definition and the colour scale of Fig.~1; the ground-truth speed is painted on the projected annotated boxes.
The PSNR and the speed ratio printed for each scene are those of \cref{tab:supp:dense}.
Part~2 is the forecast protocol seen from above on the same scenes, first training run: for each of the 31 vehicles that none of the three models loses, the ground-truth box and, for deformable AD-GS, LiDAR init and \ours{}, the box at $t_c$ moved with the model's velocity at $t_c$, as in Fig.~4a, at the 19 LiDAR sweeps after $t_c$.
Four of these vehicles, all of them oncoming, are moved in the wrong direction by all three models; \cref{sec:supp:933451} analyses the oncoming vehicles of 933451.
No scene, frame or vehicle was selected by hand, and no model was trained or changed for the video.

\paragraph{Contents.}
{\footnotesize\makeatletter
\renewcommand*\l@section[2]{\addpenalty\@secpenalty\addvspace{3pt}\setlength\@tempdima{1.3em}\begingroup
  \parindent\z@ \rightskip\@pnumwidth \parfillskip-\@pnumwidth \leavevmode\bfseries
  \advance\leftskip\@tempdima \hskip-\leftskip #1\nobreak\hfil\nobreak\hb@xt@\@pnumwidth{\hss #2}\par\endgroup}
\renewcommand*\l@subsection{\@dottedtocline{2}{1.3em}{2.2em}}
\renewcommand*\numberline[1]{#1\hskip 1em}
\setlength{\parskip}{0pt}\par\nobreak
\let\SavedSection\l@section
\let\SavedSubsection\l@subsection
\let\SavedSubsubsection\l@subsubsection
\let\l@section\@gobbletwo
\let\l@subsection\@gobbletwo
\let\l@subsubsection\@gobbletwo
\renewcommand{\BeginSupplementList}{\let\l@section\SavedSection\let\l@subsection\SavedSubsection\let\l@subsubsection\SavedSubsubsection}
\@starttoc{toc}
\makeatother\par}

\paragraph{Reading conventions.}
As in the paper, the method was designed on the six \emph{development scenes} and fixed before the 20 \emph{test scenes} were run.
A pair in brackets after a change is its 95\% confidence interval (CI), [lower, upper]: the 2.5th and 97.5th percentiles of the same statistic over bootstrap resamples of the scenes, with all runs of a drawn scene kept together, unless a caption names another resampling unit (clips on View-of-Delft).
Each caption states whether a change is taken over runs, scenes or vehicles; where a table prints median errors next to a median change, the two need not rank the models alike.
\emph{Pre-registered}, or \emph{fixed before the runs}, means that the variants, the rule for which pairs count and the decision rule were committed before the experiment was run (\cref{sec:supp:ledger}).
A100, A800 and RTX~4090 name the GPUs of the three machines on which models were trained (\cref{sec:supp:xmachine}).

\section{Method details}
\label{sec:supp:A}

\subsection{Hyper-parameters}
\label{sec:supp:hparams}
\Cref{tab:hparams} lists every setting that differs from, or is added to, the official AD-GS configuration. All variants of a scene share the AD-GS settings, the priors and the training views; they differ only in the rows marked with their name. The main forecasting comparisons (Tab.~2 of the paper) train each test scene twice and each development scene three times, as does shuffled Doppler on the development scenes; anchored LiDAR, the frozen fused velocity on the test scenes, the ablation on the development scenes, View-of-Delft and the synthetic scenes have two runs; every other variant and control is trained once per scene.

\begin{table*}[t]
\caption{\textbf{Settings.} Values of the official AD-GS configuration and of our changes to it.}
\label{tab:hparams}
\centering\small\setlength{\tabcolsep}{4pt}
\resizebox{\textwidth}{!}{\begin{tabular}{l l}\toprule
\textbf{AD-GS (all variants)} & \\
iterations & 60{,}000 \\
SH degree & 3 \\
position learning rate & $1.6\times10^{-4}\to1.6\times10^{-6}$ \\
densification & every 200 steps until 30{,}000 \\
opacity reset & every 10{,}000 steps \\
$\lambda_{\mathrm{D\text{-}SSIM}}$ & 0.2 \\
\midrule
\textbf{Rigid instances} & \\
initial velocity & LiDAR track (\emph{LiDAR init}) or radar-fused (\emph{radar init}) \\
rotation & axis-angle basis coefficients start within $\pm10^{-6}$ (identity) \\
optimizer & separate Adam for $T_k$ and $\mathbf{w}_k$, learning rate of AD-GS's deformation (rotation: one tenth) \\
\midrule
\textbf{Anchored LiDAR (baseline)} & \\
velocity anchor & weight 0.01, Huber $\delta=0.5$\,m/s, instance velocity against its LiDAR-track velocity at 31 times up to $t_c$ \\
\midrule
\textbf{Radar initialization (Sec.~4.2 of the paper)} & \\
association gate & 1.0\,m in $xy$, $|\Delta z|\leq2$\,m \\
sweeps used & within 0.06\,s of a frame (pass 0), 0.35\,s (passes 1--2); 3 passes \\
moving returns & $|y|>1$\,m/s, at least 3 and 10\,\% of the associated returns \\
full planar solve & LOS azimuth spread $\geq10^\circ$ and $\geq5$ returns; Huber IRLS, $\delta=1$\,m/s \\
uncertainty floors & radar $\sigma\geq0.3$\,m/s; LiDAR residual $\geq1.0$\,m \\
speed cap & a LiDAR track faster than 45\,m/s is discarded \\
conflict check & LiDAR line kept when radar and LiDAR disagree by $>3\sigma$, unless $|v_{\mathrm{LiDAR}}|>\max(20, 1.5\,v_{\mathrm{ego}})$\,m/s \\
\midrule
\textbf{Gated Doppler loss} & \\
weight / start & 0.01 from step 1{,}000, one sweep per step, 256 returns per sweep \\
neighborhood & at most 8 nearest Gaussians within 1\,m, weights $\exp(-d^2/(2\cdot0.5^2))\times$opacity, effective opacity $>0.05$ \\
loss & Huber, $\delta=1$\,m/s, on the LOS-projected weighted mean velocity \\
gate & one group per return (background or one instance) holding $\geq80\,\%$ of the neighbor weight; $\geq2$ returns per instance and sweep \\
shuffled control & $y$ permuted within each sweep once at load time \\
\midrule
\textbf{Forecast} & \\
velocity at $t_c$ & backward difference over 0.1\,s; background term held at $t_c$ \\
\bottomrule
\end{tabular}}
\end{table*}

\subsection{Radar-initialized velocity: details}
\label{sec:supp:radarinit}
This section gives the steps that Sec.~4.2 of the paper summarizes.
The LiDAR track of Sec.~4.2 (the line fitted to an instance's per-frame median LiDAR point; \emph{LiDAR line} below) fails for vehicles seen once (zero velocity) or twice (the centroids of two different partial views give an unreliable slope), so we estimate a planar initial velocity $\bv_k^0$ per instance from both sensors.

\paragraph{Association.}
A return at time $t$ is assigned to the instance whose LiDAR points (from its nearest training frame, moved by $\bv_k^0\,(t-t_\text{frame})$) are closest in the ground plane, within 1\,m horizontally and 2\,m vertically. Association and estimation alternate three times: the first pass uses $\bv_k^0=0$ and only sweeps within 60\,ms of a training frame, the later passes the current estimate and sweeps within 350\,ms.

\paragraph{Radar estimate.}
Static clutter (barriers, road) often outnumbers a car's own returns: if at least three associated returns have $|y|>1$\,m/s ($y$: ego-compensated Doppler) and make up at least 10\% of the returns, only these are used; with at least five returns spanning $10^\circ$ in azimuth we solve the planar velocity by Huber-weighted least squares on $y_j=\bu_j^\top\bv$~\cite{KellnerDoppler}, otherwise we estimate only the signed radial velocity $s$ along the mean line of sight $\bar\bu$.
Its uncertainty $\sigma_R$ is the robust spread (1.4826 times the median absolute deviation) of the per-sweep median residuals, divided by the square root of the number of sweeps and floored at 0.3\,m/s; sweeps rather than returns are counted because errors within a sweep are correlated.

\paragraph{Fusion.}
The LiDAR line gives a full planar velocity $\bv_{L,k}$ with $\sigma_L=\max(\text{rms},1\,\text{m})/\sqrt{\sum_f(t_f-\bar t)^2}$, where rms is the residual of the line fit.
Eq.~2 of the paper corrects it along $\bar\bu$ with the weight $w=\sigma_L^2/(\sigma_L^2+\sigma_R^2)$; without LiDAR the radar estimate is used, and without radar the LiDAR one; a LiDAR line faster than 45\,m/s is discarded.
When radar resolves both planar components, we also correct the tangential component toward its estimate, with the weaker weight $\sigma_L^2/[\sigma_L^2+(5\sigma_R)^2]$.

\paragraph{Conflict check.}
When $|s-\bar\bu^\top\bv_{L,k}|>3\sqrt{\sigma_L^2+\sigma_R^2}$ we keep the LiDAR velocity unless its speed exceeds $\max(20\,\text{m/s},\,1.5\,v_\text{ego})$, with $v_\text{ego}$ the median speed of the training cameras; above that speed the fused velocity of Eq.~2 is used.
On the development scenes the check changes one vehicle, in 633416: without it, the returns of an oncoming car override the vehicle's correct LiDAR velocity, and its forecast error is 25.0\,m.
An earlier version of the check counted the returns that support each velocity; it failed in exactly this case, because the returns of the other car supported the wrong velocity.
The result $\bv_k^0$ (with the vertical component of the LiDAR line, if any) defines $T_k^0(t)=\bv_k^0(t-\bar t)$, which is projected onto the temporal basis.

\subsection{Instance preparation (an ablation, not part of \ours{})}
\label{sec:instprep}
SAM2 masks lifted to LiDAR also catch the ground and whatever lies behind an object inside its mask, and one vehicle can be split into several tracks.
Before initialization we (a) stamp object points with the LiDAR capture time instead of the camera time (66--100\,ms earlier on OmniHD-Scenes, 1.3--2\,m at 20\,m/s), (b) drop points within 0.3\,m of the local ground, (c) keep, per frame, the connected component nearest the camera among those holding at least 20\% of the points, since the object occludes what lies behind it, and (d) merge instances that touch in a shared frame or whose velocity-propagated tracks coincide, unless they were seen apart in one frame.
Against ground-truth boxes these steps raise the share of instance points on the object from 75--94\% to 85--99\% while keeping 85--99\% of the object points, and cut the number of split objects from 25 to 11 (summed over the sparse and forecast preparations of the six scenes) without a false merge.
We report these steps as an ablation and do not use them in \ours{}, because their effect after training is mixed.
Added to \ours{} as a sixth variant of the two-run ablation (\cref{sec:supp:abl2}), they lower the median error from 0.89 to 0.75\,m and the velocity error at $t_c$ from 0.37 to 0.32\,m/s, and on 833427 they reduce the smearing behind fast vehicles and raise the dynamic-ROI PSNR of the forecast frames from 13.25 to 17.0\,dB.
Per scene and run, however, the forecast error changes in both directions (\cref{tab:forecast_dev}), and without radar the preparation fails on 933451.

\subsection{A worked example}
\label{sec:supp:worked}
\begin{figure*}[t]
  \centering
  \includegraphics[width=\textwidth]{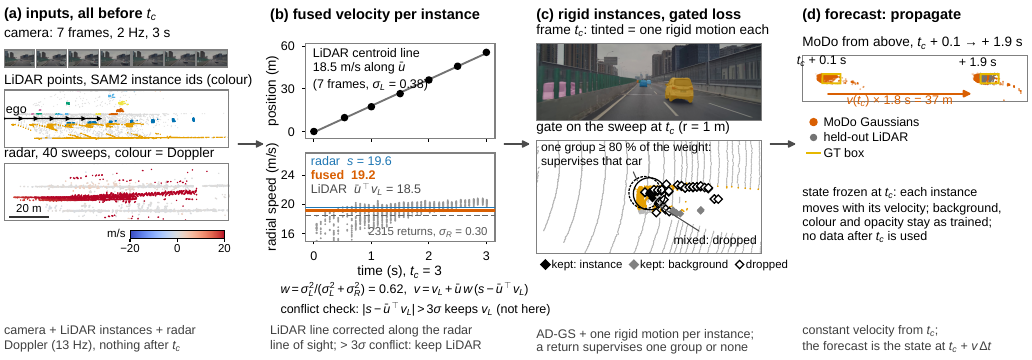}
  \caption{\textbf{\ours{} on one scene (833427, forecast protocol).} (a) Inputs before $t_c$: training frames, LiDAR points with SAM2 instance ids and front-radar returns colored by Doppler. (b) The fused velocity of one instance (the car of Fig.~1 of the paper): LiDAR line 18.5\,m/s along the radar's mean line of sight $\bar\bu$, radar 19.6\,m/s, fusion with $w=0.62$: 19.2\,m/s (Sec.~4.2 of the paper). (c) The frame at $t_c$ with its instances tinted (one rigid motion each) and the Doppler gate on the sweep nearest $t_c$, drawn on the LiDAR points of $t_c$ in place of the Gaussians: a return (diamond) is kept only if one group holds at least 80\% of its 1\,m neighborhood weight and then supervises that group alone; mixed returns are dropped (hollow). (d) Forecast: the state is frozen at $t_c$ and each instance moves with its velocity; \ours{}'s Gaussians, GT box and held-out LiDAR at $t_c+0.1$ and $+1.9$\,s. Here $v(t_c)$ is the trained velocity of the instance at $t_c$, whereas (b) shows the component of its initial velocity along $\bar\bu$.}
  \label{fig:supp:worked}
\end{figure*}

\Cref{fig:supp:worked} follows one scene through the steps of Fig.~2 of the paper.

\subsection{Velocity read-out and radar processing}
\label{sec:supp:readvel}
\paragraph{Velocities of each method.}
All motion metrics use a method's own motion model, evaluated at the query time~$t$.
A Gaussian's position is the function its renderer uses at~$t$: the periodic-vibration position of the PVG representation~\cite{PVG} for DeSiRe-GS, the mean after the HexPlane deformation for S$^3$Gaussian, the B-spline and Fourier trajectory plus the global term for AD-GS, and the rigid instance motion plus the global term for our variants.
Its velocity is a central difference of this position over $\pm1$\,ms (for DeSiRe-GS it agrees with the analytic derivative).
Its weight is the method's own opacity at~$t$, including the temporal opacity of DeSiRe-GS and AD-GS; Gaussians with an effective opacity below 0.05 are not counted.
A method that shows a moving vehicle with short-lived Gaussians that do not move therefore has a low speed ratio and a high static mass by construction.
This is what the two numbers are meant to expose: such a model passes the image test without carrying a motion that can be extrapolated or compared with a radar.
DeSiRe-GS's rasterizer culls content within 4.9--8.4\,m of the camera; re-scoring the dense protocol beyond 8.5\,m leaves the ranking of Tab.~1 of the paper unchanged.

\paragraph{Radar processing.}
Every radar return keeps the time stamp of its sweep (13.2\,Hz); sweeps are not resampled to the camera frames.
Position and line of sight are moved to the world frame with the ego pose interpolated at the sweep time and the radar's extrinsic calibration; returns within 1\,m of the sensor are dropped.
The measured radial velocity is compensated for ego motion by adding the projection of the radar's own velocity on the line of sight, where that velocity is a 50\,ms backward difference of the radar's position and thus includes the lever arm.
During training one sweep is drawn per step and the model is evaluated at that sweep's time; in the forecast protocol only sweeps up to $t_c$ exist.

\section{Dense protocol: diagnosis}
\label{sec:supp:B}

\subsection{Line-of-sight share of motion}
\label{sec:supp:los}
\Cref{tab:los_dev,tab:los_new} report, per scene, how much of the ground-truth motion is along the camera line of sight. Over the six development scenes, 257 of the 258 moving box-keyframes (99.6\,\%) move within $30^\circ$ of it, the share quoted in Sec.~3 of the paper. In 25 of the 26 scenes 90--100\,\% of the moving box-keyframes move within $30^\circ$ of the line of sight (67\,\% in 433491, which has three keyframes): none of our scenes is dominated by crossing traffic, which is why most of the velocity error lies along the line of sight (\cref{tab:los_split}, last column) and why the lateral position is left to the images (\cref{sec:supp:sparse}).

\begin{table}[t]
\caption{\textbf{Line-of-sight share of motion, development scenes.} Per moving box-keyframe (GT speed $>1$\,m/s): angle between the GT velocity and the camera$\to$object line of sight; median $|\cos|$, share within $30^\circ$, median radial and tangential GT speed.}\label{tab:los_dev}
\centering\small\setlength{\tabcolsep}{4pt}
\resizebox{\linewidth}{!}{\begin{tabular}{l r r r r r}\toprule
scene & keyframes & median $|\cos|$ & within $30^\circ$ & radial (m/s) & tangential (m/s) \\\midrule
633496 & 20 & 0.99 & 1.00 & 15.8 & 2.8 \\
633416 & 87 & 0.99 & 1.00 & 8.1 & 1.0 \\
833427 & 19 & 0.99 & 1.00 & 20.9 & 2.5 \\
933451 & 38 & 0.98 & 0.97 & 16.5 & 3.6 \\
933468 & 38 & 0.99 & 1.00 & 15.8 & 2.0 \\
633424 & 56 & 1.00 & 1.00 & 8.9 & 0.9 \\
\bottomrule\end{tabular}}
\end{table}

\begin{table}[t]
\caption{\textbf{Line-of-sight share of motion, test scenes.} Same definition as \cref{tab:los_dev}.}\label{tab:los_new}
\centering\small\setlength{\tabcolsep}{4pt}
\resizebox{\linewidth}{!}{\begin{tabular}{l r r r r r}\toprule
scene & keyframes & median $|\cos|$ & within $30^\circ$ & radial (m/s) & tangential (m/s) \\\midrule
633395 & 29 & 0.97 & 1.00 & 13.9 & 3.2 \\
633436 & 37 & 0.99 & 1.00 & 14.3 & 2.2 \\
733462 & 55 & 0.98 & 1.00 & 8.9 & 1.1 \\
733417 & 46 & 1.00 & 1.00 & 9.2 & 0.6 \\
133413 & 9 & 1.00 & 1.00 & 9.8 & 0.2 \\
133491 & 71 & 1.00 & 0.97 & 6.1 & 0.5 \\
933459 & 62 & 0.99 & 0.98 & 6.9 & 1.0 \\
933427 & 115 & 0.97 & 0.97 & 6.3 & 1.2 \\
033331 & 82 & 0.99 & 1.00 & 6.3 & 0.9 \\
833519 & 41 & 0.98 & 0.90 & 9.7 & 1.3 \\
433491 & 3 & 0.92 & 0.67 & 17.3 & 8.0 \\
233404 & 91 & 1.00 & 1.00 & 10.2 & 0.8 \\
933417 & 21 & 0.99 & 0.95 & 15.6 & 1.7 \\
933355 & 47 & 1.00 & 0.96 & 14.1 & 1.0 \\
933454 & 61 & 0.99 & 1.00 & 11.2 & 1.3 \\
933460 & 37 & 0.97 & 1.00 & 17.6 & 4.5 \\
633437 & 37 & 0.99 & 0.97 & 7.1 & 0.9 \\
633408 & 6 & 0.94 & 1.00 & 10.1 & 3.6 \\
633351 & 63 & 0.97 & 0.92 & 4.7 & 0.9 \\
633414 & 22 & 1.00 & 0.95 & 12.5 & 0.9 \\
\bottomrule\end{tabular}}
\end{table}

\subsection{Dense protocol: \ours{} per scene and the frame of Fig.~1 of the paper}
\label{sec:supp:dense}
\Cref{tab:supp:dense} compares \ours{} with AD-GS per scene on the dense protocol of Tab.~1 of the paper: the same 38 training frames and 12 held-out frames, one run per scene; \ours{} also trains on the front radar over the whole segment, so this is interpolation, not forecasting.
Part~1 of the video shows these six scenes at all 50 frames.
\ours{} has the higher PSNR in all six scenes (median $+0.22$\,dB), a higher dynamic-ROI PSNR and a lower box LPIPS in all six, a speed ratio of 0.94--1.00 against 0.11--0.31 for AD-GS, and a GT velocity error 73--93\% lower.
The criteria (image at par: median PSNR difference within $\pm0.3$\,dB and at least four of six scenes within $\pm0.5$\,dB; motion: speed ratio in $[0.8, 1.2]$ and GT velocity error at least 50\% lower in at least four scenes) were fixed before any of these runs, including those of the two scenes that ran first, 633424 and 633496. Both criteria are met in all six scenes.

\paragraph{Baselines against published numbers.}
4DRadar-GS~\cite{FourDRadarGS} evaluates the same protocol (every fourth frame held out, front camera) on eight sequences of OmniHD-Scenes at $1920\times1080$ pixels and reports, on the held-out frames, 25.42\,dB PSNR for AD-GS, 25.15 for PVG, 25.11 for DeSiRe-GS and 20.24 for S$^3$Gaussian.
Our six development scenes at $960\times540$ give 29.88, 29.48 (DeSiRe-GS) and 24.22\,dB (Tab.~1 of the paper): each method is 4.0--4.5\,dB higher on our scenes and at our resolution, the ranking is the same, and S$^3$Gaussian is 5.2\,dB below AD-GS there and 5.7\,dB here.
DeSiRe-GS uses the dynamic Gaussians of PVG, and the two differ by 0.04\,dB in that table.
4DRadar-GS itself reports 26.68\,dB, 1.3\,dB above AD-GS, and no motion metric; its code is not public, so our point-wise Doppler baseline (\cref{sec:supp:pointwise}) reproduces its Doppler loss but not its radar-based initialization and tracking.

\begin{table*}[t]
\caption{\textbf{Dense protocol per scene.} Differences are \ours{} minus AD-GS (dB) or relative to AD-GS (\%); GT velocity error in m/s. \ours{} covers 37 of 38 box-keyframes in 933468 and all of them elsewhere. In 933451 and 933468 its mean error is dominated by a few vehicles (its median is 0.50 and 0.31\,m/s).}
\label{tab:supp:dense}
\centering\small\setlength{\tabcolsep}{6pt}
\begin{tabular}{@{}lcccccc@{}}\toprule
 & 633424 & 633496 & 833427 & 633416 & 933451 & 933468 \\\midrule
PSNR, AD-GS & 35.39 & 30.06 & 28.52 & 29.35 & 29.91 & 26.05 \\
PSNR, \ours{} & 35.43 & 30.17 & 28.93 & 29.40 & 30.24 & 26.71 \\
Dyn.-ROI PSNR diff.\ (dB) & $+0.05$ & $+0.62$ & $+1.05$ & $+0.25$ & $+0.70$ & $+1.09$ \\
Box LPIPS change & $-7\%$ & $-6\%$ & $-18\%$ & $-13\%$ & $-13\%$ & $-26\%$ \\\midrule
Speed ratio, AD-GS & 0.11 & 0.15 & 0.31 & 0.15 & 0.15 & 0.15 \\
Speed ratio, \ours{} & 0.95 & 0.98 & 1.00 & 0.94 & 0.98 & 0.98 \\
GT vel.\ error, AD-GS & 8.46 & 13.92 & 15.68 & 7.37 & 15.35 & 13.94 \\
GT vel.\ error, \ours{} & 1.14 & 1.89 & 1.08 & 1.49 & 4.11 & 3.20 \\\bottomrule
\end{tabular}
\end{table*}

\paragraph{The frame of Fig.~1 of the paper.} The main vehicle is the largest moving box fully in view with a true speed of at least 5\,m/s. A frame qualifies if (R1) the whole-frame and dynamic-ROI PSNR differences (\ours{} minus AD-GS) lie in $[-1.0, +0.5]$\,dB and the main vehicle's box-LPIPS ratio \ours{}/AD-GS is at least its median over the 12 frames minus 0.05 and at most 1.25, so the frame does not favor \ours{}; (R2) the visible-surface speed of the main vehicle in AD-GS is at least its 12-frame median, so the frame does not understate AD-GS; (R3) every moving vehicle in view with at least 300 SAM2 pixels moves at least half its true speed in \ours{}; (R4) the main vehicle lies fully in the image and in the zoom window.
The candidates were frames 19 and 15 of 833427, in this order, and the first to pass is shown: frame 19 passes ($-0.48$ and $-0.36$\,dB, ratio 0.90 against a median of 0.78). Frame 15 fails R1 ($+2.04$\,dB: it favors \ours{}); had neither passed, the figure would show frame 19 of 633496.
We wrote these constants after inspecting the \ours{} renders of 633424 and 633496 and the AD-GS renders of 833427 (which set the order 19, 15), but before any \ours{} output of 833427 existed.
The ground-truth panel paints the annotated box speed on the vehicle's pixels, a SAM2 mask prompted with the projected box.
The speeds in the figure are medians of $|v - b'(t)|$, the speed relative to the static scene ($b'$: velocity of the global term), at the vehicle's LiDAR returns of that frame, moved with the box to the camera time; Tab.~1 of the paper instead averages all Gaussians in the box (AD-GS: 31\% of the true speed on 833427).

\paragraph{Failure modes.} Two failures limit the choice of frames. Vehicles visible in only one or two held-out frames stay nearly static in both models (7 of the 8 such vehicles with LiDAR returns in 633496), and in 633424 a large, slow van (3--5\,m/s) does not move in \ours{} either, so no frame of that scene passes R3.

\begin{figure*}[t]
\centering
\includegraphics[width=\textwidth]{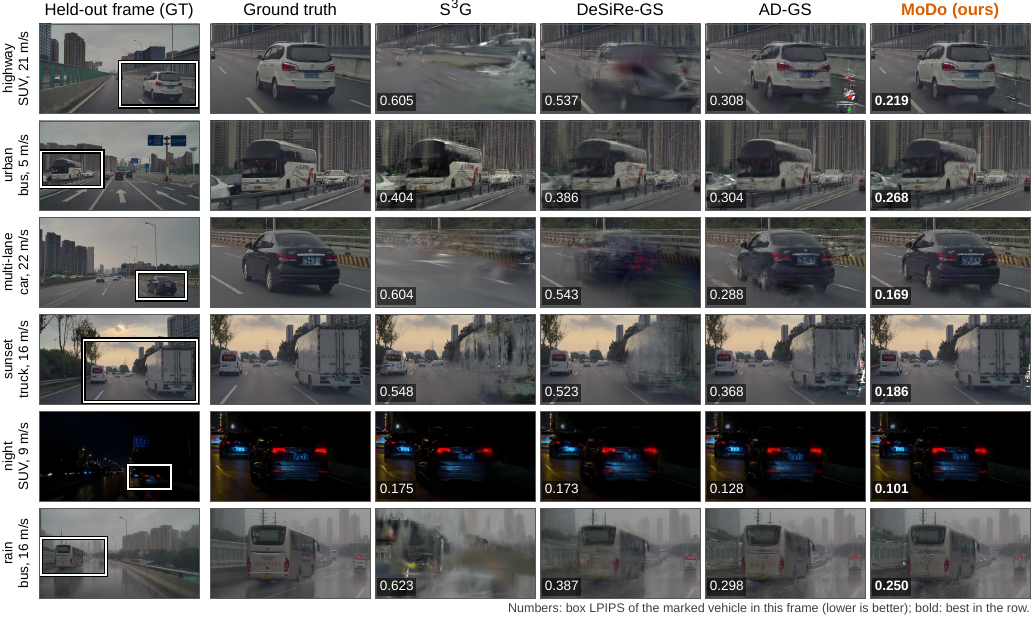}
\caption{\textbf{Held-out frames of the dense protocol, one per scene.} Every frame lies 0.1\,s from a training frame on either side (interpolation, not forecasting). Left: the held-out frame with the zoom window; right: the window in the ground truth and in each method's render; numbers: box LPIPS of the marked vehicle in this frame (lower is better; bold: best in the row).
Vehicle: the largest moving vehicle fully in view in any held-out frame, chosen from the ground truth only. Frame: among the frames in which its box is at least 2/3 of its largest size, the one whose \ours{}/AD-GS box-LPIPS ratio is closest to the vehicle's median over all its frames (Fig.~1 of the paper follows its own rule, above, and shows frame 19 of 833427).
Shown ratio, median, and rank of the frame among the vehicle's frames (most favorable to \ours{} first): highway 833427 frame 15, 0.71 / 0.78, 4 of 12; urban 633416 frame 39, 0.88 / 0.79, 9 of 9; multi-lane 933451 frame 27, 0.59 / 0.62, 4 of 10; sunset 933468 frame 47, 0.50 / 1.01, 1 of 7; night 633424 frame 47, 0.79 / 0.80, 6 of 12; rain 633496 frame 19, 0.84 / 0.87, 6 of 12.
In 633416 and 933468 only one frame shows the vehicle large enough, so the rule had no choice: the bus frame is the least favorable to \ours{} of its nine, the truck frame the most favorable of its seven (\ours{} is better in 3 of the truck's 7 frames, and in all or all but one of the frames elsewhere).
Per-frame gaps exceed the scene-level changes of \cref{tab:supp:dense}. DeSiRe-GS and S$^3$Gaussian (S$^3$G): official configurations, final stage at 30k iterations.}
\label{fig:supp:qual}
\end{figure*}

\paragraph{One held-out frame per scene.} \Cref{fig:supp:qual} shows one vehicle and frame per scene, both chosen by rules rather than by eye.

\paragraph{The three rows of Fig.~3 of the paper.}
Fig.~3 of the paper shows three of the six rows of \cref{fig:supp:qual} with the ground truth, AD-GS and \ours{}: the rows whose shown frame is closest to its vehicle's median ratio (933451, 633424 and 633496; the difference between the shown and the median ratio is 0.03, 0.01 and 0.03, against 0.07 to 0.51 for the other three).
The speed ratio printed below each crop is that of the marked vehicle: the median over its 2\,Hz box-keyframes (seven to nine per vehicle) of the ratio between the model's and the ground-truth planar speed, from the evaluation behind Tab.~1 of the paper.

\subsection{Line-of-sight split of the dense-protocol velocity error}
\label{sec:supp:los_split}
For every moving GT box-keyframe of the six development scenes (dense protocol) we split the GT and the predicted planar velocity at the camera's line of sight (camera center to box center at the keyframe) into a component along it and one across it (\cref{tab:los_split}; computed from the same evaluation as Tab.~1 of the paper).
Almost all vehicles move within $30^\circ$ of the line of sight (256--257 of the 257--258 box-keyframes a method covers), so the cross component is small for most of them; the ratio of each component is therefore taken only over the box-keyframes whose GT component exceeds 2\,m/s.
AD-GS recovers 76\% of the cross (lateral) component but only 10\% of the line-of-sight one; its cross ratio exceeds its line-of-sight ratio in all five scenes with cross motion (0.40--1.05 vs.\ 0.07--0.22; the sixth has one such box-keyframe).
DeSiRe-GS and S$^3$Gaussian barely move their Gaussians in either direction, the static-mass failure of Sec.~3 of the paper.
\begin{table}[h]
\caption{\textbf{Dense protocol, velocity components along and across the camera's line of sight.} Median ratio of predicted to GT component over box-keyframes whose GT component exceeds 2\,m/s (count in parentheses); last column: share of the squared velocity error that lies along the line of sight.}
\label{tab:los_split}
\centering\small
\setlength{\tabcolsep}{3pt}
\resizebox{\linewidth}{!}{%
\begin{tabular}{lccc}
\toprule
 & \multicolumn{2}{c}{median speed ratio (box-keyframes)} & LoS share \\
\cmidrule(lr){2-3}
 & along line of sight & across line of sight & of sq.\ error \\
\midrule
DeSiRe-GS & 0.00 (257) & 0.08 (77) & 0.97 \\
AD-GS & 0.10 (258) & 0.76 (78) & 0.98 \\
S$^3$Gaussian & 0.00 (203) & 0.00 (69) & 0.96 \\
LiDAR init & 0.94 (258) & 0.95 (78) & 0.94 \\
\ours{} & 0.97 (257) & 0.96 (78) & 0.94 \\
\bottomrule
\end{tabular}}
\end{table}

\subsection{Held-out LiDAR geometry, dense protocol}
\label{sec:supp:dense_geom}
The LiDAR of the 12 held-out frames (never used for initialization or priors) gives the true surface of the moving vehicles.
For each vehicle and frame we take the offset between the LiDAR centroid and the opacity-weighted centroid of the visible Gaussians inside the box grown by 2\,m, split into components along and across the line of sight, and the distance from each LiDAR point to its nearest visible Gaussian (\cref{tab:dense_geom}; DeSiRe-GS and S$^3$Gaussian have no geometry export).
\ours{} places the vehicles closer to the held-out LiDAR along the line of sight than LiDAR init in all six development scenes (centroid offset 0.54--1.65 vs.\ 0.79--2.10\,m per scene) and in 16 of the 20 test scenes ($-11\%$ [$-17$, $-3$]), while the images of Tab.~1 of the paper barely change.
\begin{table}[h]
\caption{\textbf{Dense protocol, held-out LiDAR on moving vehicles.} Centroid offset along the line of sight (LoS) and lateral, and nearest-Gaussian distance (m): medians over scenes of the per-scene medians (399 vehicle-frames per method on the development scenes, 1393 on the test scenes).}
\label{tab:dense_geom}
\centering\small
\setlength{\tabcolsep}{3pt}
\resizebox{\linewidth}{!}{%
\begin{tabular}{lccc ccc}
\toprule
 & \multicolumn{3}{c}{Development, 6 scenes} & \multicolumn{3}{c}{Test, 20 scenes} \\
\cmidrule(lr){2-4}\cmidrule(lr){5-7}
 & LoS & lateral & nearest & LoS & lateral & nearest \\
\midrule
AD-GS & 1.65 & 1.01 & 0.303 & 1.40 & 0.85 & 0.255 \\
LiDAR init & 1.34 & 0.61 & 0.248 & 1.15 & \textbf{0.60} & 0.225 \\
\ours{} & \textbf{1.07} & \textbf{0.58} & \textbf{0.187} & \textbf{1.10} & \textbf{0.60} & \textbf{0.192} \\
\bottomrule
\end{tabular}}
\end{table}

\subsection{Dense protocol on the test scenes}
\label{sec:supp:dense_heldout}
We trained AD-GS, LiDAR init and \ours{} once per test scene under the dense protocol, with the data preparation and priors of the development scenes; the protocol and the reporting rule were fixed before these runs.
Tab.~1 of the paper gives their means.
\ours{} lowers the GT velocity error of LiDAR init in 17 of the 20 scenes (median $-18\%$ [$-29$, $-10$]).
Unlike on the development scenes, where 93\% of the gain comes from 833427, no test scene contributes more than 20\% of the summed gain (the largest, 633408).
The gain lies along the line of sight: the median radial error falls from 1.88 to 1.18\,m/s, while the tangential one stays at 0.32--0.36\,m/s.
Three scenes get worse (733462 $+9\%$, 933355 $+2\%$, 933460 $+25\%$); in 633351 both models leave the vehicles nearly static (speed ratio 0.22 for LiDAR init and 0.17 for \ours{}), and in 633408 \ours{} raises the speed ratio from 0.11 to 0.31.

\subsection{Doppler at unseen radars against the ground truth}
\label{sec:supp:audit}
\begin{figure}[t]
  \centering
  \includegraphics[width=\linewidth]{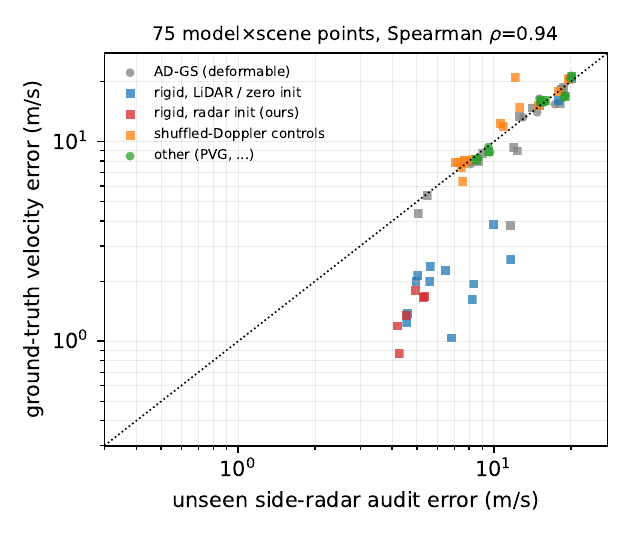}
  \caption{\textbf{The unseen-radar audit ranks motion without labels.} One point per model, scene and protocol (75 points, 31 combinations); the title gives the rank correlation on these points, and \cref{tab:audit_rho} reports it on a larger set of models. In the legend, \emph{rigid, radar init} are radar-initialized instances with or without the gated loss (\ours{} is one of them), \emph{AD-GS (deformable)} includes point-wise Doppler supervision, and \emph{other} are the remaining baselines. The audit error has a floor near 4\,m/s (unmatched and clutter returns); above it, it orders models as the ground truth does.}
  \label{fig:audit}
\end{figure}

We call the Doppler error at the returns of the unseen side radars the \emph{audit} error (row ``Unseen radar'' of Tab.~1 of the paper). \Cref{fig:audit} is the scatter plot behind the unseen-radar check of Sec.~5.2 of the paper: one point per model, scene and protocol (75 points, 31 model--protocol combinations), unseen side-radar audit error against the ground-truth velocity error.

\Cref{tab:audit_rho} reports the correlation on a larger set of points that also contains variants not shown in the paper, per protocol and for the models with a low ground-truth error. Over all 263 points $\rho=0.72$, and among the 13--23 candidates of a forecast scene the lowest-audit model is never the ground-truth best. The check thus separates deformable from rigid models but not models of similar accuracy, the conclusion that Sec.~5.2 of the paper states in words.

\begin{table*}[t]
\caption{\textbf{How far the unseen-radar audit ranks models.} Spearman correlation between the audit error (MAE on the returns with $|y|>1$\,m/s) and the ground-truth velocity error over (method, scene, protocol) points of a larger set that also contains variants not shown in the paper (and not the dense rigid columns of Tab.~1 of the paper); the last column uses only returns after $t_c$ (sweeps no model has seen; 204 points, the runs with returns after $t_c$). On exactly the models of Tab.~1 of the paper and \cref{tab:sparse} (48 dense and sparse points) the correlation is 0.79 (0.86 with the mean instead of the median GT error), and the lowest-audit model is the GT best in 7 of 8 scenes. The audit separates model families (dense and sparse protocols) but not competitive models (forecast protocol, or models within 3\,m/s of the truth), because the side radars see the same radial component through the same association rule as the training loss and the per-return error has a floor of about 4\,m/s.}
\label{tab:audit_rho}
\centering\small\setlength{\tabcolsep}{4pt}
\resizebox{\ifdim\width>\textwidth\textwidth\else\width\fi}{!}{\begin{tabular}{l r r r r r}\toprule
subset & points & $\rho$ side radars & $\rho$ (method means) & $\rho$ all radars & $\rho$ side, after $t_c$ \\\midrule
all protocols & 263 & 0.72 & 0.82 & 0.73 & 0.61 \\
dense & 19 & 0.95 & 1.00 & 0.95 & -- \\
sparse & 40 & 0.92 & 0.85 & 0.90 & -- \\
forecast, constant velocity & 110 & 0.53 & 0.63 & 0.55 & 0.57 \\
forecast, held at $t_c$ & 94 & 0.66 & 0.56 & 0.63 & 0.30 \\
GT error $<3$\,m/s & 144 & 0.36 & 0.16 & 0.33 & 0.47 \\
GT error $<3$\,m/s, forecast & 86 & 0.38 & 0.14 & 0.36 & 0.29 \\
\midrule\multicolumn{6}{l}{lowest-audit model is the ground-truth best per scene: dense 6/6, sparse 5/6, forecast 0/6 (constant velocity and held)} \\
\bottomrule\end{tabular}}
\end{table*}

\subsection{AD-GS on its own benchmark (KITTI), and which Gaussians are counted}
\label{sec:supp:kitti}
To test whether the diagnosis of Tab.~1 of the paper is a property of our data, we trained AD-GS, unchanged, on the benchmark it was built for: the three KITTI tracking sequences of its paper (0001, 0002 and 0006~\cite{KITTI}) with its official preprocessing and configuration (both cameras, 10\,Hz, every fourth frame held out), one run each.
We fixed the rules before training and committed the evaluation code before any motion number was computed.
The runs count as a reproduction if their mean test PSNR is within 5\% of the published 29.16\,dB; they reach 29.11\,dB.
Motion is measured as in Tab.~1 of the paper on the held-out frames, with KITTI's annotated 3D boxes as ground truth (box velocity from the centers 0.5\,s before and after); the diagnosis \emph{reproduces} if the speed ratio is at most 0.5 and the static mass at least 0.5, and \emph{does not reproduce} if the speed ratio is at least 0.8; anything in between is a partial reproduction.
The evaluation code checks its own geometry: the poses it derives from the raw data equal the training poses, and every fully visible box center projects into its labeled 2D box.

\Cref{tab:kitti} gives the result: a speed ratio of 0.39 and a static mass of 0.40, a partial reproduction by the rule (0.38 and 0.40 on all frames instead of the held-out ones).
The 19 moving vehicles move at well under half of their speed, but most of the weight that does not move is not on the vehicles.
The definition of Tab.~1 counts every visible Gaussian inside the box enlarged by 10\%, which reaches below the road: 15--46\% of the in-box weight belongs to AD-GS's static scene Gaussians, and 71--97\% of that lies in the lowest fifth of the box.
Having seen this, we added a second reading, fixed before it was computed: only the model's object Gaussians.
Under it AD-GS moves the KITTI vehicles at 60\% of their speed (45--68\% per sequence) with a static mass of 0.11, still a partial reproduction by the rule.
What reproduces is the direction of the error.
The object Gaussians recover 93\% of the motion across the line of sight but 39\% of the motion along it, and the same holds in each sequence (0.88--0.97 vs.\ 0.32--0.52), although two cameras and three quarters of the frames at 10\,Hz constrain depth far better than our single camera.

The same two readings on OmniHD-Scenes (\cref{tab:kitti}, top; the three models of Tab.~1 of the paper that flag their object Gaussians) leave the diagnosis of the paper unchanged.
The rule for the second reading was to qualify the diagnosis if AD-GS's speed ratio on OmniHD-Scenes exceeded 0.5 under it.
AD-GS's object Gaussians move at 21\% of the true speed (17\% with all Gaussians), 69\% of their weight is static, and they recover 98\% of the cross component but 13\% of the line-of-sight one.
For the rigid models, scene Gaussians inside the box account for the whole static mass of Tab.~1 of the paper (0.17 and 0.15 with all Gaussians, 0.00 and 0.01 among object Gaussians), and \ours{} keeps its lower velocity error (1.23 vs.\ 1.72\,m/s).
On its own benchmark AD-GS's object Gaussians thus reach about three times the speed ratio they reach on OmniHD-Scenes (0.60 against 0.21), and the error that remains is the one this paper is about: motion along the line of sight.
KITTI has no radar, so \ours{} cannot be run there.

\begin{table*}[t]
\caption{\textbf{Motion of AD-GS on its own benchmark, and two readings of the motion metrics.} Speed ratio (per-scene or per-sequence median), static mass and GT velocity error (m/s; means) over moving box-keyframes, with the aggregation of Tab.~1 of the paper; \emph{along} and \emph{across}: median ratio of the predicted to the GT velocity component along and across the camera's line of sight over the boxes whose GT component exceeds 2\,m/s, pooled over scenes or sequences (\cref{tab:los_split}). Left: every visible Gaussian inside the box enlarged by 10\%, as in Tab.~1 of the paper; right: only the Gaussians the model flags as objects. Boxes: all moving box-keyframes. KITTI: test PSNR and moving vehicles in parentheses; 3 of the 37 boxes of 0002 hold fewer than five Gaussians and are not scored (4 among object Gaussians).}
\label{tab:kitti}
\centering\small\setlength{\tabcolsep}{4pt}
\resizebox{0.95\textwidth}{!}{\begin{tabular}{l c ccccc ccccc}
\toprule
 & & \multicolumn{5}{c}{All Gaussians in the box (definition of Tab.~1 of the paper)} & \multicolumn{5}{c}{Object Gaussians only} \\
\cmidrule(lr){3-7}\cmidrule(l){8-12}
 & boxes & speed ratio & static mass & error & along & across & speed ratio & static mass & error & along & across \\
\midrule
\multicolumn{12}{@{}l}{\emph{OmniHD-Scenes, six development scenes, dense protocol}} \\
AD-GS & 258 & 0.17 & 0.76 & 12.45 & 0.10 & 0.76 & 0.21 & 0.69 & 12.16 & 0.13 & 0.98 \\
LiDAR init & 258 & 0.95 & 0.17 & 2.87 & 0.94 & 0.95 & 0.99 & 0.00 & 1.72 & 0.99 & 1.01 \\
\ours{} & 258 & 0.97 & 0.15 & 2.15 & 0.97 & 0.96 & 1.00 & 0.01 & 1.23 & 1.00 & 1.00 \\
\midrule
\multicolumn{12}{@{}l}{\emph{KITTI, AD-GS (official setting), held-out frames}} \\
0001 (27.47\,dB, 3 vehicles) & 18 & 0.45 & 0.32 & 3.51 & 0.36 & 0.60 & 0.68 & 0.04 & 2.56 & 0.52 & 0.90 \\
0002 (31.14\,dB, 6 vehicles) & 37 & 0.33 & 0.53 & 5.14 & 0.12 & 0.35 & 0.68 & 0.09 & 3.45 & 0.32 & 0.88 \\
0006 (28.72\,dB, 10 vehicles) & 56 & 0.39 & 0.33 & 7.13 & 0.31 & 0.81 & 0.45 & 0.20 & 6.51 & 0.39 & 0.97 \\
Mean of the sequences (29.11\,dB) & 111 & 0.39 & 0.40 & 5.26 & 0.27 & 0.61 & 0.60 & 0.11 & 4.17 & 0.39 & 0.93 \\
\bottomrule
\end{tabular}}
\end{table*}

\section{Sparse protocol and point-wise Doppler}
\label{sec:supp:C}

\subsection{Sparse interpolation: where Doppler helps}
\label{sec:supp:sparse}
The sparse protocol trains on 9 frames (0, 5, 10, 20, 25, 30, 40, 45, 49) and evaluates the 12 held-out frames of the dense protocol; \cref{tab:sparse} reports it on two scenes.
Point-wise Doppler on AD-GS raises the speed ratio on 833427 from 0.13 to 0.56 and lowers the velocity error by 28--40\%, but leaves images unchanged and tears vehicles apart.
Rigid instances help most, on 833427 through the LiDAR initialization (\cref{sec:supp:zeroinit}).
With radar-initialized velocities and the gated loss the velocity error halves on 833427 and drops on 633416, while shuffled Doppler raises it far above LiDAR init.
Radar corrects depth, not lateral position (\cref{sec:supp:bev}).
Point-wise Doppler also harms objects with fewer than five returns through mixed neighborhoods; rigid instances and the gate remove this (\cref{sec:supp:visibility}).

\begin{table}[t]
\caption{\textbf{Sparse protocol (9 training frames).} GT velocity error and audit error at the unseen side radars (m/s), box LPIPS; on 833427 the audit ranks the radar-init rows behind LiDAR init despite half the GT error (\cref{sec:supp:audit}).}
\label{tab:sparse}
\centering\small
\setlength{\tabcolsep}{3pt}
\resizebox{\linewidth}{!}{%
\begin{tabular}{l ccc ccc}
\toprule
 & \multicolumn{3}{c}{833427 (highway)} & \multicolumn{3}{c}{633416 (urban)} \\
\cmidrule(lr){2-4}\cmidrule(lr){5-7}
 & vel. & audit & box & vel. & audit & box \\
\midrule
AD-GS & 18.03 & 18.39 & .570 & 7.81 & 8.10 & .426 \\
\quad + point-wise Doppler & 10.83 & 11.96 & .562 & 5.64 & 5.49 & .427 \\
\quad + shuffled Doppler & 20.13 & 19.51 & .556 & 8.16 & 8.27 & .425 \\
\midrule
Rigid, LiDAR init & 3.81 & 8.23 & .386 & 3.43 & 5.04 & .366 \\
\quad + Doppler (not gated) & 5.17 & \textbf{6.82} & .390 & 3.21 & 4.96 & .362 \\
\quad + shuffled Doppler & 12.32 & 10.60 & .386 & 6.41 & 7.55 & .375 \\
\midrule
Rigid, radar init & 2.26 & 9.42 & \textbf{.363} & 3.38 & 4.77 & .356 \\
\quad + gated Doppler (\ours{}) & \textbf{1.89} & 8.26 & .367 & \textbf{3.05} & \textbf{4.36} & \textbf{.354} \\
\quad + shuffled, gated & 13.81 & 11.03 & .410 & 5.21 & 7.25 & .359 \\
\bottomrule
\end{tabular}}
\end{table}

\subsection{Bird's-eye views on 833427}
\label{sec:supp:bev}
\begin{figure}[t]
  \centering
  \includegraphics[width=\linewidth]{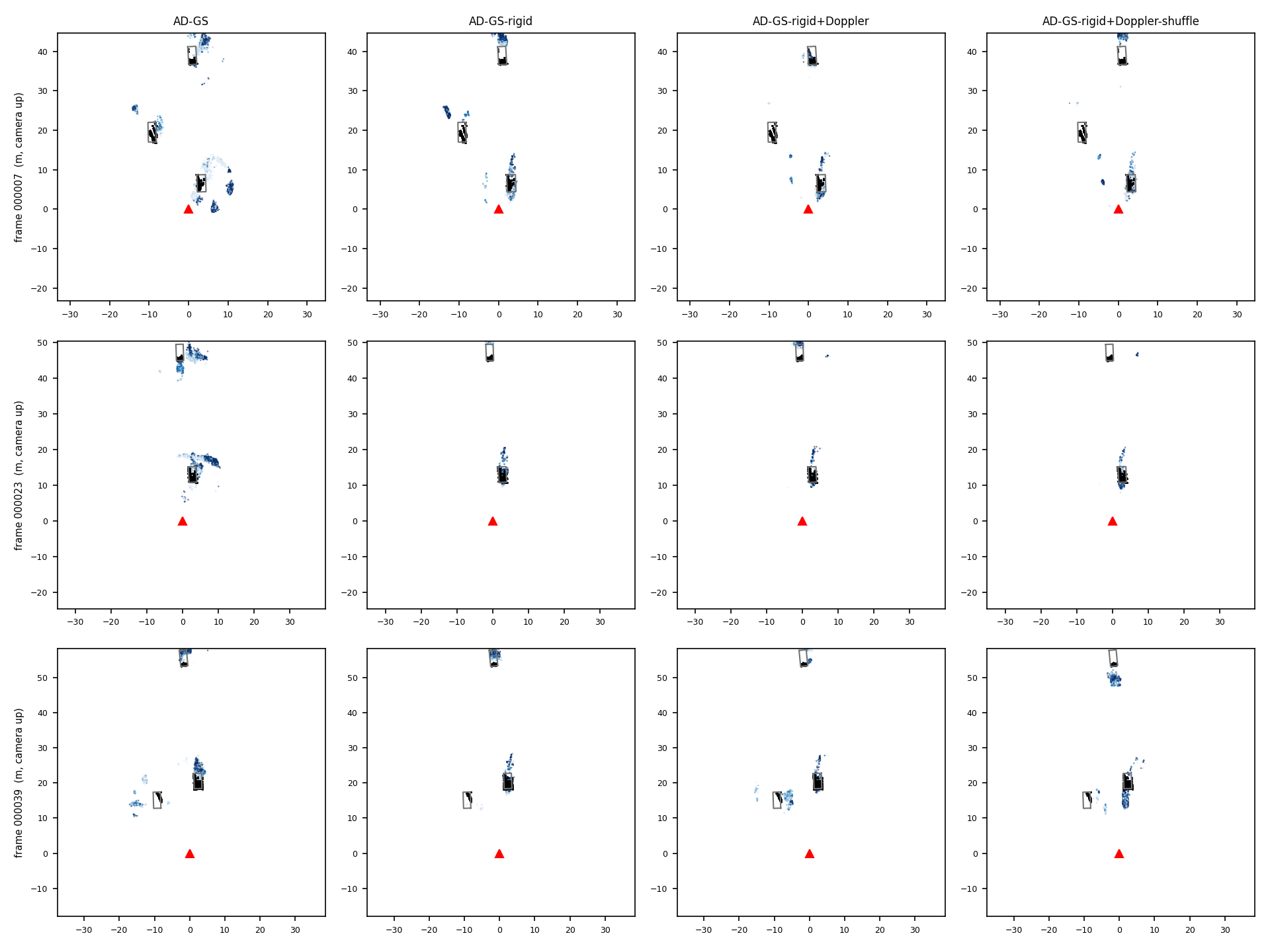}
  \caption{\textbf{Bird's-eye view at three held-out times (833427, sparse).} Black: held-out LiDAR on the vehicles; grey: ground-truth boxes; blue: visible object Gaussians. AD-GS leaves scattered ghosts, LiDAR-init rigid instances stretch along the line of sight, the not-gated Doppler loss places them on the boxes, and shuffled Doppler creates a displaced copy.}
  \label{fig:bev}
\end{figure}

\Cref{fig:bev} shows three held-out times of the sparse protocol (\cref{sec:supp:sparse}): over 32 object--frame pairs, LiDAR-init rigid instances are off the held-out LiDAR surface by 2.58\,m along the line of sight and 0.20\,m laterally; the not-gated Doppler loss on these instances reduces the line-of-sight error to 0.66\,m and the nearest-surface error from 1.32 to 0.24\,m, while shuffled Doppler leaves it at 1.05\,m.

\subsection{Zero-initialized rigid instances (833427)}
\label{sec:supp:zeroinit}
For rigid instances started from zero velocity (not listed in \cref{tab:sparse}), GT velocity error / unseen side-radar audit (m/s) / box LPIPS are 20.64 / 20.17 / .512 without Doppler, 14.49 / 17.89 / .512 with the not-gated Doppler loss, and 20.20 / 19.76 / .517 with shuffled Doppler (speed ratio 0.04 $\to$ 0.27 with Doppler); the LiDAR initialization carries most of the gain of rigid instances.

\subsection{Visibility and radar coverage}
\label{sec:supp:visibility}
\begin{figure}[t]
  \centering
  \includegraphics[width=\linewidth]{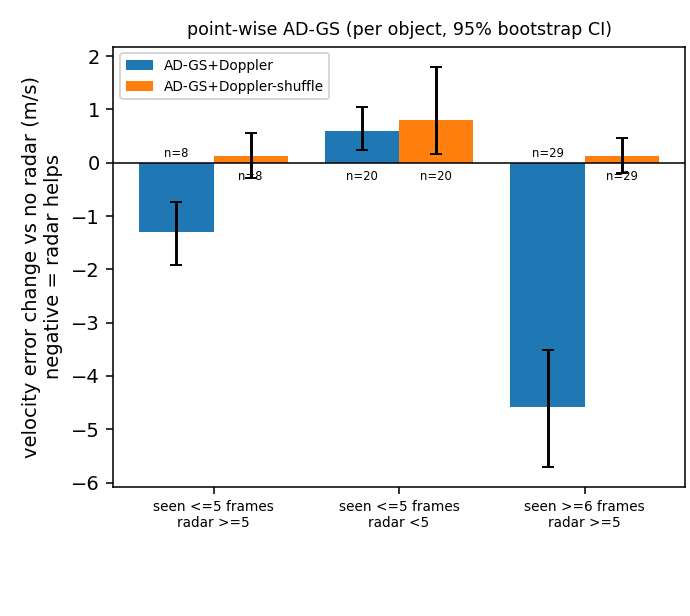}
  \caption{\textbf{Doppler helps the objects it observes.} Change in per-object velocity error from point-wise Doppler (blue) and a shuffled control (orange), six scenes, 95\% bootstrap intervals; negative is better. Objects are split by training frames with LiDAR support and by front-radar returns; left to right: at most five frames and at least five returns (8 objects), at most five frames and fewer than five returns (20), at least six frames and at least five returns (29).}
  \label{fig:split}
\end{figure}

\Cref{fig:split} splits the moving objects of the six development scenes by LiDAR visibility and front-radar coverage.

\paragraph{Visibility and radar coverage (numbers).} Over the six development scenes, point-wise Doppler lowers the velocity error of well-observed, radar-covered objects by 32\% (29 objects; the 95\% CI excludes zero) and of rarely seen but radar-covered objects by 32\% (8 objects); on rarely seen objects with fewer than five returns it raises the error by 8\% (20 objects, CI $[+0.24,+1.03]$\,m/s) and a shuffled loss by 11\%. With rigid instances, radar initialization and the gated loss, all three groups improve on 633416 ($-29\%$, $-42\%$ and $-27\%$ for the well-observed covered, rarely seen covered and rarely seen uncovered groups, relative to LiDAR-init rigid instances), and the harm on the rarely seen, uncovered objects disappears.

\subsection{Point-wise Doppler on deformable Gaussians}
\label{sec:supp:pointwise}
\Cref{tab:pointwise} gives the numbers behind the comparison with point-wise Doppler supervision of deformable AD-GS in Tab.~2 and Sec.~5.3 of the paper. On the six development scenes deformable AD-GS keeps its vehicles almost still at $t_c$ (13\% of the true speed) and is 23.6\,m off after 1--2\,s; the point-wise loss lowers this in all six scenes ($-62\%$; here and below, the median of the per-scene changes) but recovers only 70\% of the speed, and gating the point-wise loss helps little (5.58 vs.\ 6.87\,m); rigid instances alone have a 64\% lower error than the point-wise loss (6 of 6 scenes), and \ours{} an 87\% lower one ([$-93$, $-85$]).
The test scenes repeat this (AD-GS and its point-wise version trained on the A800, LiDAR init and \ours{} on the A100): AD-GS recovers 9\% of the speed and is 14.2\,m off on the pairs of the four models (13\% and 14.7\,m for its A100 run on the pairs of \cref{sec:supp:round3}, the numbers of the paper), the point-wise loss lowers this by 66\% (18 of 18) but recovers 69\% of the speed, rigid instances alone are 46\% better than it (15 of 18) and \ours{} 79\% better ([$-91$, $-68$], 17 of 18).
Gated point-wise Doppler was not run on the test scenes.

\begin{table*}[t]
\caption{\textbf{Point-wise Doppler on deformable Gaussians vs.\ rigid instances (forecast).} Median over scenes of the median displacement error 1--2\,s ahead on the (vehicle, frame) pairs present in all models of a column group (five on the development scenes, four on the test scenes), of the speed recovered at $t_c$ ($|\hat v|/|v|$) and of the velocity error at $t_c$. Test scenes: deformable rows on the A800, rigid rows on the A100; development: deformable rows on the A100, rigid rows on the A800 (\cref{sec:supp:xmachine}).}
\label{tab:pointwise}
\centering
\centering\small
\setlength{\tabcolsep}{4pt}
\resizebox{0.8\textwidth}{!}{%
\begin{tabular}{l ccc ccc}
\toprule
 & \multicolumn{3}{c}{Development, 6 scenes} & \multicolumn{3}{c}{Test, 18 scenes} \\
\cmidrule(lr){2-4}\cmidrule(lr){5-7}
 & disp. (m) & speed & vel.\ err.\ (m/s) & disp. (m) & speed & vel.\ err.\ (m/s) \\
\midrule
AD-GS (deformable) & 23.57 & 13\% & 16.02 & 14.17 & 9\% & 9.77 \\
\quad + point-wise Doppler & 6.87 & 70\% & 4.92 & 4.75 & 69\% & 3.28 \\
\quad + gated point-wise Doppler & 5.58 & 70\% & 3.63 & -- & -- & -- \\
Rigid, LiDAR init & 2.50 & 92\% & 1.77 & 2.37 & 89\% & 1.53 \\
\ours{} & \textbf{0.83} & \textbf{98\%} & \textbf{0.34} & \textbf{0.92} & \textbf{98\%} & \textbf{0.42} \\
\bottomrule
\end{tabular}}
\end{table*}

\section{Forecast protocol}
\label{sec:supp:D}

\subsection{Forecasting, per scene}
\label{sec:supp:forecast}
\Cref{tab:forecast_heldout} lists the 20 test scenes of Tab.~2 of the paper with both training runs and \cref{tab:forecast_dev} the six development scenes with three runs each.

\begin{table*}[t]
\caption{\textbf{Forecast protocol, the 20 test scenes, two training runs.} Median displacement error (m) 1.1--1.9\,s ahead on the pairs shared by LiDAR init and \ours{} in each run, its line-of-sight and lateral parts (LiDAR init / \ours{}), and the training-free LiDAR line on its own pairs, which are the same in both runs (in parentheses: the change of \ours{} against it on the pairs shared by all three). Split: official validation/test clips, or training clips not used before. The selection was fixed before any result. Vehicles lost (fewer than five Gaussians at $t_c$) over the 20 scenes: LiDAR init 19 and 21 in the two runs, \ours{} 21 and 22; 433491 is the only scene whose single vehicle is lost.}
\label{tab:forecast_heldout}
\centering\small\setlength{\tabcolsep}{4pt}
\resizebox{\textwidth}{!}{%
\begin{tabular}{l l c c c c c c c}
\toprule
Scene & split & run & pairs / veh. & LiDAR init & \ours{} (change) & line of sight & lateral & training-free LiDAR line (\ours{} change) \\
\midrule
133413 & train & 1 & 9 / 1 & 1.84 & 0.29 ($-$85\%) & 1.83 / 0.13 & 0.23 / 0.25 & 0.60 ($-$53\%) \\
133413 & train & 2 & 9 / 1 & 2.31 & 0.42 ($-$82\%) & 2.29 / 0.23 & 0.34 / 0.35 & 0.60 ($-$31\%) \\
633395 & train & 1 & 36 / 4 & 2.79 & 1.25 ($-$55\%) & 2.54 / 0.98 & 0.81 / 0.63 & 2.13 ($-$41\%) \\
633395 & train & 2 & 36 / 4 & 2.30 & 1.44 ($-$37\%) & 2.12 / 1.20 & 0.54 / 0.52 & 2.13 ($-$33\%) \\
933454 & train & 1 & 45 / 5 & 1.12 & 0.62 ($-$45\%) & 1.10 / 0.37 & 0.31 / 0.41 & 0.94 ($-$33\%) \\
933454 & train & 2 & 45 / 5 & 0.82 & 0.38 ($-$54\%) & 0.77 / 0.20 & 0.24 / 0.33 & 0.94 ($-$60\%) \\
633414 & train & 1 & 18 / 2 & 1.89 & 0.68 ($-$64\%) & 1.77 / 0.40 & 0.26 / 0.51 & 0.48 (+42\%) \\
633414 & train & 2 & 18 / 2 & 2.74 & 0.54 ($-$80\%) & 2.62 / 0.28 & 0.40 / 0.30 & 0.48 (+13\%) \\
633351 & train & 1 & 45 / 5 & 5.82 & 2.91 ($-$50\%) & 2.92 / 0.93 & 1.23 / 2.02 & 2.30 ($-$52\%) \\
633351 & train & 2 & 45 / 5 & 5.76 & 2.35 ($-$59\%) & 3.25 / 0.80 & 2.21 / 2.02 & 2.30 ($-$55\%) \\
633408 & train & 1 & \multicolumn{6}{l}{no moving vehicle in the forecast window} \\
633408 & train & 2 & \multicolumn{6}{l}{no moving vehicle in the forecast window} \\
733462 & val/test & 1 & 63 / 7 & 5.32 & 1.03 ($-$81\%) & 5.23 / 0.45 & 0.65 / 0.65 & 0.81 (+27\%) \\
733462 & val/test & 2 & 45 / 5 & 2.92 & 0.52 ($-$82\%) & 2.90 / 0.30 & 0.48 / 0.36 & 0.81 ($-$41\%) \\
733417 & val/test & 1 & 45 / 5 & 1.75 & 0.40 ($-$77\%) & 1.74 / 0.23 & 0.16 / 0.28 & 0.44 ($-$9\%) \\
733417 & val/test & 2 & 45 / 5 & 1.68 & 0.31 ($-$81\%) & 1.66 / 0.22 & 0.13 / 0.28 & 0.44 ($-$29\%) \\
133491 & val/test & 1 & 54 / 6 & 1.45 & 1.08 ($-$26\%) & 1.45 / 0.99 & 0.13 / 0.15 & 0.85 (+17\%) \\
133491 & val/test & 2 & 54 / 6 & 1.26 & 0.85 ($-$33\%) & 1.26 / 0.84 & 0.10 / 0.15 & 0.85 ($-$0\%) \\
933427 & val/test & 1 & 117 / 13 & 2.88 & 1.62 ($-$44\%) & 2.83 / 1.49 & 0.70 / 0.59 & 2.25 ($-$41\%) \\
933427 & val/test & 2 & 117 / 13 & 2.49 & 1.08 ($-$57\%) & 1.87 / 1.02 & 0.46 / 0.59 & 2.25 ($-$56\%) \\
233404 & val/test & 1 & 81 / 9 & 2.19 & 1.08 ($-$51\%) & 2.18 / 0.74 & 0.31 / 0.43 & 2.41 ($-$65\%) \\
233404 & val/test & 2 & 81 / 9 & 2.18 & 1.23 ($-$44\%) & 2.05 / 1.05 & 0.54 / 0.35 & 2.41 ($-$66\%) \\
933355 & val/test & 1 & 49 / 6 & 3.09 & 0.86 ($-$72\%) & 2.58 / 0.59 & 0.58 / 0.68 & 1.45 ($-$41\%) \\
933355 & val/test & 2 & 49 / 6 & 2.38 & 1.29 ($-$46\%) & 2.12 / 1.09 & 0.58 / 0.54 & 1.45 ($-$11\%) \\
633436 & val/test & 1 & 27 / 3 & 14.09 & 1.84 ($-$87\%) & 9.81 / 1.51 & 8.11 / 1.05 & 0.95 (+94\%) \\
633436 & val/test & 2 & 27 / 3 & 13.91 & 0.81 ($-$94\%) & 9.38 / 0.50 & 5.14 / 0.70 & 0.95 ($-$15\%) \\
933459 & val/test & 1 & 45 / 5 & 1.78 & 0.91 ($-$49\%) & 1.78 / 0.76 & 0.48 / 0.53 & 1.01 ($-$10\%) \\
933459 & val/test & 2 & 45 / 5 & 1.75 & 0.82 ($-$53\%) & 1.73 / 0.70 & 0.39 / 0.39 & 1.01 ($-$18\%) \\
933417 & val/test & 1 & 18 / 2 & 4.54 & 0.62 ($-$86\%) & 4.49 / 0.22 & 0.49 / 0.48 & 0.34 (+83\%) \\
933417 & val/test & 2 & 18 / 2 & 3.94 & 0.67 ($-$83\%) & 3.89 / 0.17 & 0.65 / 0.56 & 0.34 (+98\%) \\
933460 & val/test & 1 & 31 / 4 & 0.60 & 0.55 ($-$9\%) & 0.37 / 0.12 & 0.33 / 0.52 & 0.74 ($-$23\%) \\
933460 & val/test & 2 & 31 / 4 & 1.19 & 0.61 ($-$48\%) & 1.18 / 0.39 & 0.41 / 0.51 & 0.74 ($-$24\%) \\
433491 & val/test & 1 & \multicolumn{6}{l}{single vehicle lost by \ours{} (fewer than five Gaussians at $t_c$); LiDAR init keeps it --- counted as a failure} \\
433491 & val/test & 2 & \multicolumn{6}{l}{single vehicle lost by \ours{} (fewer than five Gaussians at $t_c$); LiDAR init keeps it --- counted as a failure} \\
033331 & val/test & 1 & 58 / 7 & 6.07 & 3.34 ($-$45\%) & 6.07 / 3.27 & 0.91 / 0.93 & 6.33 ($-$47\%) \\
033331 & val/test & 2 & 58 / 7 & 6.22 & 5.19 ($-$17\%) & 6.21 / 5.14 & 0.59 / 0.74 & 6.33 ($-$18\%) \\
633437 & val/test & 1 & 36 / 4 & 7.63 & 5.05 ($-$34\%) & 3.13 / 1.28 & 6.15 / 1.98 & 0.99 ($-$20\%) \\
633437 & val/test & 2 & 18 / 2 & 1.27 & 0.67 ($-$48\%) & 1.09 / 0.39 & 0.58 / 0.53 & 0.99 ($-$32\%) \\
833519 & val/test & 1 & 36 / 4 & 1.21 & 0.91 ($-$25\%) & 1.13 / 0.74 & 0.45 / 0.49 & 1.87 ($-$68\%) \\
833519 & val/test & 2 & 36 / 4 & 0.94 & 0.89 ($-$5\%) & 0.84 / 0.71 & 0.49 / 0.53 & 1.87 ($-$67\%) \\
\bottomrule
\end{tabular}}
\end{table*}

\begin{table*}[t]
\caption{\textbf{Forecast protocol, development scenes, six scenes $\times$ three runs.} Median displacement error (m) over all (vehicle, frame) pairs 1.1--1.9\,s after the last training frame. Within each scene and run the first three rows share the same pairs (vehicles in the header; 933451: four in run 1, five in runs 2 and 3). Shuffled Doppler loses vehicles, so it is compared with LiDAR init alone on the pairs the two share (LiDAR init's median on those pairs in parentheses). Runs 1 and 2: A800; run 3: RTX 4090.}
\label{tab:forecast_dev}
\centering\small
\setlength{\tabcolsep}{5pt}
\resizebox{\textwidth}{!}{%
\begin{tabular}{l c cccccc}
\toprule
 & run & 633416 (10) & 833427 (2) & 633424 (6) & 933451 (4/5) & 633496 (3) & 933468 (4) \\
\midrule
\multirow{3}{*}{Rigid, LiDAR init} & 1 & 2.70 & 1.40 & 1.09 & 1.68 & 2.56 & 3.50 \\
 & 2 & 2.18 & 1.38 & 1.64 & 2.04 & 3.24 & 3.40 \\
 & 3 & 1.95 & 1.05 & 0.75 & 2.16 & 2.84 & 3.25 \\
\midrule
\multirow{3}{*}{\ours{} (radar init + gated Doppler)} & 1 & \textbf{0.93} & \textbf{0.49} & \textbf{0.74} & 0.86 & 1.21 & 0.41 \\
 & 2 & \textbf{1.21} & 0.70 & 0.86 & 1.06 & 1.17 & \textbf{0.42} \\
 & 3 & \textbf{0.83} & 0.64 & \textbf{0.68} & \textbf{0.67} & 1.28 & \textbf{0.39} \\
\midrule
\multirow{3}{*}{\quad + instance preparation} & 1 & 1.03 & 0.80 & 0.76 & \textbf{0.49} & \textbf{0.82} & \textbf{0.40} \\
 & 2 & 2.16 & \textbf{0.53} & \textbf{0.74} & \textbf{0.64} & \textbf{0.99} & 0.65 \\
 & 3 & 1.69 & \textbf{0.40} & 0.90 & 0.74 & \textbf{1.00} & 0.53 \\
\midrule
\multirow{3}{*}{Shuffled Doppler (shuffled init + loss)} & 1 & 6.58 (3.01) & 4.83 (2.92) & 14.37 (0.75) & 42.18 (19.57) & 18.12 (11.03) & 12.69 (3.75) \\
 & 2 & 4.31 (2.61) & 5.69 (2.03) & 3.15 (0.66) & 4.82 (2.04) & 15.13 (11.59) & 10.07 (3.49) \\
 & 3 & 5.04 (3.03) & 7.47 (2.46) & 6.49 (0.37) & 22.57 (9.18) & 12.18 (11.69) & 2.88 (2.85) \\
\bottomrule
\end{tabular}}
\end{table*}

\Cref{tab:anchor_heldout} lists anchored LiDAR on the same scenes.
The rule fixed before its development runs asked that \ours{} be at least 10\% better than anchored LiDAR in at least four of the six scenes, and the same rule was applied to the test scenes.
On the development scenes, with two runs, \ours{} is 21\% better ([$-51$, $+21$], 8 of 12 runs, 4 of 6 scenes): the rule is met at its threshold and the interval includes zero.
On the test scenes it is 33\% better ([$-47$, $-14$], 29 of 36 runs, 15 of 18 scenes).
Fig.~4b of the paper uses one set of pairs for all its bars: the 1365 pairs, over 36 runs, shared by LiDAR init, anchored LiDAR, \ours{} and the two training-free lines. On this set the changes of \ours{} read: vs.\ LiDAR init $-56\%$ [$-70$, $-47$], 35/36; vs.\ the training-free LiDAR line $-30\%$ [$-41$, $-15$], 29/36; vs.\ the training-free LiDAR+radar line $-16\%$ [$-21$, $+1$], 24/36; vs.\ anchored LiDAR $-31\%$ [$-48$, $-10$], 27/36.
In Tab.~2 of the paper each row instead uses the pairs its two models share: 1590 (vs.\ LiDAR init: $-52\%$ [$-77$, $-46$], 36 of 36 runs), 1374 (vs.\ the training-free lines), 1563 (vs.\ anchored LiDAR), 791 (vs.\ AD-GS) and 795 (vs.\ AD-GS + point-wise Doppler, both one run per scene) test-scene pairs.
\Cref{tab:forecast_official} repeats Tab.~2 of the paper on the official validation/test scenes alone; every comparison keeps its sign and stays within 8 points of the full test set.
Against LiDAR init without radar, shuffled Doppler on the test scenes is $+75\%$ [$-10$, $+193$] (worse in 10 of 16 scenes; the interval includes zero).

\begin{table}[t]
\caption{\textbf{Forecast protocol on the official validation/test scenes:} the 13 of the 14 official clips among the 20 test scenes that have a scored vehicle (433491 loses its only vehicle), 26 runs. Same pairs and statistics as Tab.~2 of the paper; error of LiDAR init $\to$ \ours{}: 2.28 $\to$ 0.90\,m.}
\label{tab:forecast_official}
\centering\small\setlength{\tabcolsep}{3pt}
\resizebox{\linewidth}{!}{%
\begin{tabular}{@{}l c c@{}}
\toprule
\ours{} compared with & error change [95\% CI] & runs better \\
\midrule
AD-GS, published, no radar & $-92\%$ [$-96$, $-88$] & 13/13 \\
AD-GS + point-wise Doppler & $-72\%$ [$-91$, $-66$] & 12/13 \\
\midrule
LiDAR init, trained without radar & $-49\%$ [$-79$, $-39$] & 26/26 \\
\quad along the line of sight & $-62\%$ [$-86$, $-47$] & 26/26 \\
\quad lateral & $+5\%$ [$-9$, $+26$] & 12/26 \\
anchored LiDAR, trained without radar & $-33\%$ [$-48$, $-9$] & 20/26 \\
\midrule
training-free LiDAR line & $-22\%$ [$-41$, $-10$] & 21/26 \\
training-free LiDAR+radar line & $-11\%$ [$-22$, $+13$] & 16/26 \\
\midrule
shuffled Doppler (error relative to \ours{}) & $+206\%$ [$+177$, $+901$] & 13/13 worse \\
\bottomrule
\end{tabular}}
\end{table}

\paragraph{Ground-truth box lines as references.}
These lines use the annotations and are references, not competitors; they are scored like the training-free lines.
Extrapolating the ground-truth velocity at $t_c$, the slope of the 2\,Hz box segment that contains $t_c$ (it starts at $t_c$ when $t_c$ is a keyframe, so it uses the next box), gives the error a constant-velocity forecast keeps with a perfect velocity: on the pairs of \ours{} and LiDAR init in Tab.~2 of the paper it is 0.40\,m on the test scenes (0.36\,m on the pairs of Fig.~4b of the paper), against 0.87\,m for \ours{} and 2.31\,m for LiDAR init (\ours{} $+101\%$ [$+61$, $+174$] above it, below it in 1 of 36 runs), and 0.28\,m on the development scenes (\ours{} 0.78\,m).
A perfect velocity at $t_c$ would therefore halve the remaining error of \ours{}; the rest is motion that changes after $t_c$, which no constant-velocity forecast follows.
A box-based reconstruction (Street Gaussians, OmniRe, HUGS) trained on annotations up to $t_c$ would extrapolate a causal box velocity: the last 0.5\,s of boxes gives 0.63\,m and a least-squares fit to the 3\,s of boxes 0.83\,m, against 0.83\,m for \ours{}, which uses no labels, on the same 1402 pairs (\ours{} $+51\%$ [$+14$, $+112$] and $-12\%$ [$-26$, $+24$], better in 8 and 23 of 36 runs).
Leaving every vehicle at its position at $t_c$ gives 15.0\,m, the error that a model which barely moves its vehicles approaches (DeSiRe-GS and S$^3$Gaussian in Tab.~1 of the paper).

\begin{table*}[t]
\caption{\textbf{Anchored LiDAR on the test scenes, two training runs.} Median displacement error (m) 1.1--1.9\,s ahead on the (vehicle, frame) pairs shared by the LiDAR-init, anchored and \ours{} models of a scene and run; the training-free values are medians on the subset of these pairs for which the training-free line exists. 633408 has no moving vehicle; in 433491 \ours{} loses its only vehicle. Anchored LiDAR loses 21 and 22 vehicles over the 20 scenes in the two runs, as many as \ours{}; the soft anchor was chosen over a frozen-trajectory variant on the development scenes before the test-scene runs.}
\label{tab:anchor_heldout}
\centering\small\setlength{\tabcolsep}{4pt}
\begin{tabular}{l c c c c c c}
\toprule
Scene & run & pairs & LiDAR init & anchored LiDAR (vs.\ LiDAR init) & \ours{} (vs.\ anchored) & LiDAR line / LiDAR+radar line \\
\midrule
133413 & 1 & 9 & 1.84 & 0.57 ($-$69\%) & 0.29 ($-$50\%) & 0.60 / 0.51 \\
133413 & 2 & 9 & 2.31 & 0.60 ($-$74\%) & 0.42 ($-$30\%) & 0.60 / 0.51 \\
633395 & 1 & 36 & 2.79 & 2.14 ($-$23\%) & 1.25 ($-$42\%) & 2.13 / 1.55 \\
633395 & 2 & 36 & 2.30 & 2.22 ($-$4\%) & 1.44 ($-$35\%) & 2.13 / 1.55 \\
933454 & 1 & 45 & 1.12 & 1.37 (+22\%) & 0.62 ($-$55\%) & 0.94 / 0.75 \\
933454 & 2 & 45 & 0.82 & 1.56 (+90\%) & 0.38 ($-$76\%) & 0.94 / 0.75 \\
633414 & 1 & 18 & 1.89 & 0.60 ($-$68\%) & 0.68 (+13\%) & 0.48 / 0.37 \\
633414 & 2 & 18 & 2.74 & 0.56 ($-$80\%) & 0.54 ($-$3\%) & 0.48 / 0.37 \\
633351 & 1 & 45 & 5.82 & 3.88 ($-$33\%) & 2.91 ($-$25\%) & 2.30 / 1.17 \\
633351 & 2 & 36 & 4.03 & 2.83 ($-$30\%) & 1.70 ($-$40\%) & 0.92 / 1.24 \\
733462 & 1 & 63 & 5.32 & 0.99 ($-$81\%) & 1.03 (+4\%) & 0.81 / 0.68 \\
733462 & 2 & 45 & 2.92 & 0.83 ($-$72\%) & 0.52 ($-$38\%) & 0.81 / 0.68 \\
733417 & 1 & 45 & 1.75 & 0.37 ($-$79\%) & 0.40 (+9\%) & 0.44 / 0.31 \\
733417 & 2 & 45 & 1.68 & 0.47 ($-$72\%) & 0.31 ($-$33\%) & 0.44 / 0.31 \\
133491 & 1 & 54 & 1.45 & 0.83 ($-$43\%) & 1.08 (+31\%) & 0.85 / 0.68 \\
133491 & 2 & 54 & 1.26 & 0.94 ($-$25\%) & 0.85 ($-$10\%) & 0.85 / 0.68 \\
933427 & 1 & 117 & 2.88 & 2.95 (+2\%) & 1.62 ($-$45\%) & 2.25 / 1.27 \\
933427 & 2 & 108 & 2.28 & 1.26 ($-$44\%) & 0.99 ($-$22\%) & 2.25 / 1.27 \\
233404 & 1 & 81 & 2.19 & 2.17 ($-$1\%) & 1.08 ($-$50\%) & 2.41 / 1.28 \\
233404 & 2 & 81 & 2.18 & 2.36 (+8\%) & 1.23 ($-$48\%) & 2.41 / 1.28 \\
933355 & 1 & 49 & 3.09 & 0.92 ($-$70\%) & 0.86 ($-$7\%) & 1.45 / 1.36 \\
933355 & 2 & 49 & 2.38 & 1.27 ($-$47\%) & 1.29 (+1\%) & 1.45 / 1.36 \\
633436 & 1 & 27 & 14.09 & 22.53 (+60\%) & 1.84 ($-$92\%) & 0.95 / 0.82 \\
633436 & 2 & 27 & 13.91 & 19.35 (+39\%) & 0.81 ($-$96\%) & 0.95 / 0.82 \\
933459 & 1 & 45 & 1.78 & 1.04 ($-$42\%) & 0.91 ($-$12\%) & 1.01 / 0.85 \\
933459 & 2 & 45 & 1.75 & 1.05 ($-$40\%) & 0.82 ($-$22\%) & 1.01 / 0.85 \\
933417 & 1 & 18 & 4.54 & 0.41 ($-$91\%) & 0.62 (+49\%) & 0.34 / 0.25 \\
933417 & 2 & 18 & 3.94 & 0.45 ($-$89\%) & 0.67 (+49\%) & 0.34 / 0.25 \\
933460 & 1 & 31 & 0.60 & 1.34 (+124\%) & 0.55 ($-$59\%) & 0.74 / 0.71 \\
933460 & 2 & 31 & 1.19 & 1.12 ($-$6\%) & 0.61 ($-$45\%) & 0.74 / 0.71 \\
033331 & 1 & 58 & 6.07 & 6.76 (+11\%) & 3.34 ($-$51\%) & 6.33 / 6.28 \\
033331 & 2 & 58 & 6.22 & 6.05 ($-$3\%) & 5.19 ($-$14\%) & 6.33 / 6.28 \\
633437 & 1 & 27 & 2.96 & 1.73 ($-$42\%) & 1.16 ($-$33\%) & 0.99 / 1.06 \\
633437 & 2 & 18 & 1.27 & 1.00 ($-$22\%) & 0.67 ($-$33\%) & 0.99 / 1.06 \\
833519 & 1 & 36 & 1.21 & 2.00 (+66\%) & 0.91 ($-$55\%) & 1.87 / 0.74 \\
833519 & 2 & 36 & 0.94 & 1.88 (+101\%) & 0.89 ($-$53\%) & 1.87 / 0.74 \\
\bottomrule
\end{tabular}
\end{table*}

\paragraph{The vehicle of Fig.~4a of the paper.}
The rule was fixed before any picture was drawn.
Of the two test scenes at the median first-run change of \ours{} against LiDAR init (233404, $-51\%$, and 633351, $-50\%$) we take the one with more scored vehicles (233404, nine).
In it we take, among the eight vehicles that all three models keep and that have a box and at least ten LiDAR points in the sweep of frame 47, the one with the median ratio of \ours{} to LiDAR-init error at that frame (with eight candidates, the lower of the two middle ones); the ratios range from 0.17 to 4.9.
The panel is drawn at the LiDAR timestamp of that frame, 1.63\,s after $t_c$: the ground-truth box, the points of the sweep inside it, and the box at $t_c$ moved with each model's velocity at $t_c$ (first run).
The center errors are 16.6\,m for deformable AD-GS, 1.65\,m for LiDAR init and 0.51\,m for \ours{}.
Part~2 of the video shows the same drawing over time for the vehicles of the six development scenes that none of the three models loses.

\subsection{Line-of-sight and lateral error per run}
\label{sec:supp:los_lat}
\begin{figure}[t]
  \centering
  \includegraphics[width=\linewidth]{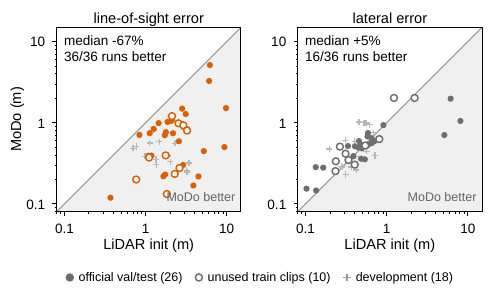}
  \caption{\textbf{Radar corrects the line-of-sight error and leaves the lateral error alone.} Forecast displacement error 1--2\,s ahead of LiDAR-init instances (x) and \ours{} (y), split into the component along the camera's line of sight (left) and across it (right); one point per test-scene run (18 scenes $\times$ 2 runs; filled: official val/test clips, hollow: unused training clips), light crosses: the six development scenes $\times$ 3 runs ($-73\%$, 18 of 18; $+6\%$, 7 of 18). Points below the diagonal favor \ours{}: the line-of-sight error falls in all 36 runs (median $-67\%$), the lateral error does not change ($+5\%$, 16 of 36), as expected from a sensor that measures radial velocity (Sec.~3 of the paper).}
  \label{fig:los}
\end{figure}

\Cref{fig:los} splits the forecast error of every test-scene run (and, as light crosses, of the development runs) into its line-of-sight and lateral parts; the medians are the rows of Tab.~2 of the paper.

\subsection{Displacement error as a function of the horizon}
\label{sec:supp:horizon}
\begin{figure}[t]
  \centering
  \includegraphics[width=\linewidth]{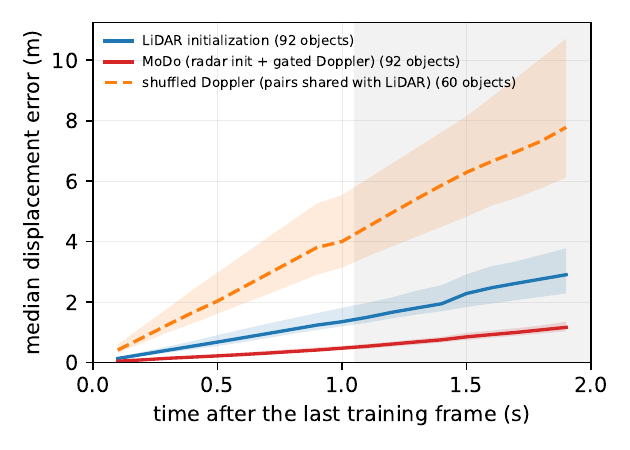}
  \caption{\textbf{Displacement error grows with the horizon.} Median over the (vehicle, frame) pairs shared by the LiDAR-init and \ours{} runs of the six development scenes and three runs (92 vehicle--run pairs, the \emph{objects} of the legend; 30 vehicles); band: 95\% bootstrap interval over vehicle--run pairs; grey: the 1.1--1.9\,s window of Tab.~2 of the paper. Shuffled Doppler is paired with LiDAR init alone.}
  \label{fig:horizon}
\end{figure}

\Cref{fig:horizon} plots the median displacement error of the forecast against the time after the last training frame, on the shared pairs of the development runs (\cref{tab:forecast_dev}). The error of all three models grows about linearly with the horizon, as expected from a constant-velocity extrapolation whose velocity is wrong by a fixed amount; the gap between \ours{} and LiDAR init is already present at 0.5\,s.
One vehicle of 833427 shows how the gap grows: the opacity-weighted median offset of its Gaussians from the box center along the line of sight is $-3.0$, $-4.7$, $-6.1$ and $-6.5$\,m for LiDAR init and $-2.4$, $-2.5$, $-2.8$ and $-2.9$\,m for \ours{} at 0.1, 1.0, 1.7 and 1.9\,s after $t_c$ (negative: behind the box center, toward the camera). Both models start 2--3\,m behind the center, and only the LiDAR-init gap grows.

\subsection{Lost vehicles}
\label{sec:supp:lost}
A vehicle is \emph{lost} by a model when fewer than five object Gaussians lie in its ground-truth box at $t_c$; Tab.~2 of the paper drops it for both models.
Over the test-scene runs, 234 vehicle-runs have a moving vehicle in view at $t_c$ (box center inside the image crop), and 50 of them are lost by at least one model (40 by LiDAR init, 43 by \ours{}, 33 by both); they are farther away than the others (median range 52 against 41\,m).
Of the 184 kept by both, four (two vehicles of 033331, in both runs) have no ground-truth box 1.1--1.9\,s after $t_c$, which leaves the 180 vehicle-runs of Sec.~5.3 of the paper.
As a worst case we keep every one of these vehicles and charge a model that lost it the error of leaving it where it was at $t_c$.
\ours{} then changes the error by $-54\%$ [$-76$, $-42$] against LiDAR init (better in 37 of 38 runs and 18 of 19 scenes, now with 433491), against $-52\%$ on the kept vehicles; on the development scenes the worst case is $-41\%$ [$-77$, $-16$] (18 of 18 runs; 16 of 108 vehicle-runs lost).
The rule written before this computation, at most $-40\%$ with an interval excluding zero and at least 15 test scenes better, is met.

\subsection{A supervised detector and tracker}
\label{sec:supp:tracker}
Box-based reconstructions take their box tracks from annotations or from a detector and a tracker.
To measure what such a track gives in our protocol, we ran the dataset's official LiDAR detector (PointPillars~\cite{PointPillars}, trained on the annotated boxes of the 140 training clips) on the seven LiDAR sweeps that initialize every model, and tracked its car and large-vehicle detections with a constant-velocity Kalman filter and Hungarian association in the manner of AB3DMOT~\cite{AB3DMOT}, in our own implementation.
The filter's velocity at the last sweep is extrapolated like the other lines and scored on the same pairs.
A second version fuses the front radar into that velocity with Eq.~2 of the paper and the settings of \cref{tab:hparams}.
Ground-truth boxes are used only to match each scored vehicle to the nearest track within 2\,m at $t_c$.
The protocol, the scoring code and the conclusion for each possible outcome were fixed before any tracker result; the filter settings (score threshold 0.2, zero initial velocity, acceleration noise 3\,m/s$^2$, position noise 0.5\,m) were chosen on the development scenes and frozen before the test scenes were scored once.
Because the six development scenes and six of the test scenes are training clips of the detector, the 14 test scenes from the official validation and test splits are the primary set.

\Cref{tab:tracker} gives the result.
On the vehicles it tracks, the detector and tracker has a lower median error than \ours{}: 0.58 against 0.82\,m on the primary set (\ours{} $+48\%$, with an interval that reaches zero; $+35\%$ [$+6$, $+85$] against the version with Doppler, \ours{} better in 7 of 26 runs), and it is as accurate as ground-truth boxes on the same pairs (0.65\,m with their last 0.5\,s, 1.01\,m with a 3\,s fit, 0.39\,m with the ground-truth velocity).
By the pre-registered rule, under which an interval above zero means that the tracker is better, one below zero that it is worse and one that includes zero a tie, the first comparison is a tie and the second favors the tracker.
Fusing Doppler into the tracker does not change it ($-0\%$ [$-17$, $+9$]; the fusion applies to 51 of the 196 matched tracks of the 20 test scenes), and the least-squares slope of the track over the 3\,s is much worse than the filter's end-point velocity (0.98\,m), as for the ground-truth boxes.

The tracker covers 48\% of the scored pairs on the primary set; the rule asked for the coverage to be reported if it was below 80\%.
Of 75 scored vehicles it tracks 36; of the other 39, 15 lie outside the detector's range (60\,m ahead, 40\,m to the side), 10 have no detection at the last sweep, 3 are detected in fewer than three sweeps, and 11 are detected but not linked by the filter at 2\,Hz.
The untracked vehicles are farther away (47 against 38\,m), and \ours{} forecasts them with 1.03\,m against 0.89\,m for the tracked ones (medians over the pairs of all runs; \cref{tab:tracker} gives medians over runs).
With an untracked vehicle left where it was at $t_c$, the tracker's median error is 5.32\,m against 0.90\,m for \ours{} ($-82\%$ [$-92$, $-17$], 21 of 26 runs).
A supervised track is thus the better velocity where it exists, and LiDAR init is three times worse than it ($+203\%$): this is the measurement a reconstruction should keep, and \ours{}, which needs no labels and is not limited to the detector's range, could take it as its initial velocity in place of the LiDAR line; we have not tested this.

\begin{table*}[t]
\caption{\textbf{A supervised LiDAR detector with a Kalman tracker (forecast protocol).} Medians over runs of the per-run median displacement error 1--2\,s ahead on the pairs of \ours{} and LiDAR init that have a track: the tracker's filtered velocity, the least-squares slope of its track, and the velocity fused with Doppler; per-run change of \ours{} against the tracker with a 95\% scene-cluster interval and the runs in which \ours{} is better; last columns: all pairs, an untracked vehicle being left where it was at $t_c$. The medians over runs and the per-run changes need not rank the estimates alike. The detector was trained on the development scenes and on six of the 20 test scenes. $^\ast$Filter settings were chosen on these scenes.}
\label{tab:tracker}
\centering\small\setlength{\tabcolsep}{4pt}
\resizebox{\textwidth}{!}{\begin{tabular}{l c ccccc cc cc}
\toprule
 & & \multicolumn{5}{c}{Median error on the tracked pairs (m)} & \multicolumn{2}{c}{\ours{} vs.\ tracker} & \multicolumn{2}{c}{All pairs (m)} \\
\cmidrule(lr){3-7}\cmidrule(lr){8-9}\cmidrule(l){10-11}
Scenes & tracked pairs & \ours{} & LiDAR init & tracker & slope & + Doppler & change [95\% CI] & runs & \ours{} & tracker \\
\midrule
14 official val/test (primary) & 620 / 1284 (48\%) & 0.82 & 1.79 & 0.58 & 0.98 & 0.68 & $+48\%$ [$-0$, $+84$] & 8/26 & 0.90 & 5.32 \\
All 20 test scenes & 818 / 1590 (51\%) & 0.76 & 1.79 & 0.58 & 0.97 & 0.67 & $+45\%$ [$+1$, $+76$] & 11/36 & 0.87 & 5.20 \\
6 development$^\ast$ & 540 / 780 (69\%) & 0.65 & 1.50 & 0.54 & 0.76 & 0.53 & $-2\%$ [$-25$, $+27$] & 10/18 & 0.78 & 0.67 \\
\bottomrule
\end{tabular}}
\end{table*}

\subsection{Accelerating and braking vehicles}
\label{sec:supp:accel}
A constant-velocity forecast is exact only for a vehicle that keeps its speed.
\Cref{tab:accel} splits the scored vehicles by the change of their ground-truth speed over the 1.5\,s after $t_c$, a property of the future that no model can use.
On vehicles that keep their speed, \ours{} is close to the training-free LiDAR+radar line ($-8\%$).
On braking vehicles it is better ($-40\%$, 17 of 20 vehicle-runs), and on accelerating vehicles it is worse ($+74\%$, better in 8 of 21; on the 18 test-scene vehicle-runs alone $+163\%$, better in 5, with median errors of 2.63\,m for \ours{} and 2.02\,m for the line).
\ours{}'s initial velocity and its Doppler loss cover the whole 3\,s history, whereas the line uses the radar's last second. Three variants that rely more on the recent past (the initial velocity from the radar's last second, a Doppler loss that samples recent sweeps more often, and the last-second fused velocity frozen while appearance trains) failed their adoption rule (\cref{tab:ledger}).

\begin{table*}[t]
\caption{\textbf{Forecast error by the vehicle's change of speed after $t_c$.} One row per vehicle and run (20 test scenes, two runs; six development scenes, three runs) with all four estimates and a ground-truth speed 1.5\,s after $t_c$ (234 vehicle-runs): median relative change of the vehicle's median displacement error 1--2\,s ahead and the vehicle-runs in which \ours{} is better; medians of the four errors. The LiDAR+radar line uses the radar's last second.}
\label{tab:accel}
\centering\small
\setlength{\tabcolsep}{3pt}
\resizebox{\ifdim\width>\textwidth\textwidth\else\width\fi}{!}{%
\begin{tabular}{l r ccc c}
\toprule
 & & \multicolumn{3}{c}{\ours{} against} & median error (m) \\
\cmidrule(lr){3-5}
GT speed change & rows & LiDAR init & LiDAR line & LiDAR+radar line & init / line / +radar / \ours{} \\
\midrule
accelerating, $>1$\,m/s & 21 & $-18\%$, 15/21 & $+23\%$, 10/21 & $+74\%$, 8/21 & 3.34 / 2.88 / 1.37 / 2.08 \\
braking, $<-1$\,m/s & 20 & $-8\%$, 12/20 & $-52\%$, 20/20 & $-40\%$, 17/20 & 2.43 / 2.88 / 2.22 / 1.29 \\
steady & 193 & $-48\%$, 154/193 & $-15\%$, 121/193 & $-8\%$, 106/193 & 1.91 / 1.04 / 0.79 / 0.76 \\
\bottomrule
\end{tabular}}
\end{table*}

\subsection{The two vehicles of 933451}
\label{sec:supp:933451}
\Cref{tab:933451} gives the two oncoming vehicles that every variant forecasts badly in 933451 (\cref{tab:forecast_dev}). Both have a raw Doppler outside the front radar's Doppler acceptance window (no return in any training sweep), enter the field of view in the last 0.6\,s of the training window, and are represented by 15--200 Gaussians at $t_c$.

\begin{table*}[t]
\caption{\textbf{933451: a vehicle the radar sees and two it cannot.} Raw Doppler of the window's sweeps spans $-17.2$ to $+5.0$\,m/s (0.1st--99.9th percentile).}
\label{tab:933451}
\centering\small\setlength{\tabcolsep}{4pt}
\resizebox{\textwidth}{!}{\begin{tabular}{l r r r}\toprule
 & vehicle 5 & vehicle 81 & vehicle 79 \\\midrule
GT velocity along $x$ (m/s; ego $+17.2$) & $+22.0$ & $-16.9$ & $-15.5$ \\
range at $t_c$ (m) & 16.5 & 43.9 & 60.4 \\
expected raw Doppler (m/s) & $+4.6$ & $-32.5$ & $-30.0$ \\
front-radar returns in the box, training window & 927 & 0 & 0 \\
training sweeps with a GT box & 40 & 8 & 1 \\
Gaussians at $t_c$ (LiDAR / \ours{}) & 14{,}540 / 4{,}902 & 18 / 87 & 198 / 179 \\
velocity error at $t_c$ (LiDAR / \ours{} / shuffled, m/s) & 1.8 / 0.4 / 2.5 & 22.4 / 19.0 / 35.2 & 13.1 / 14.1 / 32.2 \\
displacement error 1--2\,s (LiDAR / \ours{}, m), runs 1/2/3 & 2.4/1.8/1.8 \,/\, 1.0/1.0/0.6 & 33.7/30.1/32.7 \,/\, 28.6/38.2/25.9 & 19.6/20.2/21.3 \,/\, 21.0/19.9/20.1 \\
\bottomrule
\end{tabular}}
\end{table*}

\subsection{Image quality in the forecast protocol}
\label{sec:supp:imagequality}
Radar changes motion far more than images: over the 18 development runs the box LPIPS of \ours{} and LiDAR init on the predicted frames differ by $+0.4\%$ (95\% scene-cluster interval $[-2.4, +2.0]$; \ours{} better in 9 of 18 runs) and the full-frame LPIPS by $-0.1\%$; the dynamic-ROI PSNR moves by between $-1.4$ (633424) and $+2.4$\,dB (833427) across scenes, with no consistent sign. Backgrounds are limited by the number of training views for all methods (training-frame PSNR about 48\,dB vs.\ 24\,dB on held-out frames).

\section{Training damage}
\label{sec:supp:E}

\subsection{Per-run view and the number of training frames}
\label{sec:supp:density}
\begin{figure}[t]
  \centering
  \includegraphics[width=\linewidth]{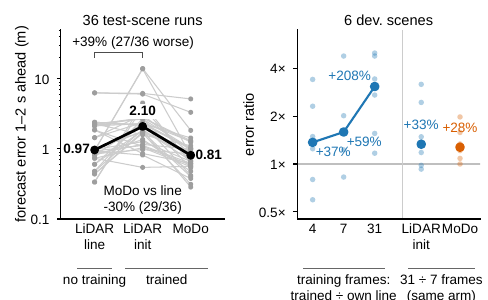}
  \caption{\textbf{Photometric training degrades the measured motion.} Left: forecast error 1--2\,s ahead, one line per test-scene run (black: median): training from the LiDAR line makes it worse (median of the per-run changes $+39\%$, 27 of 36 runs); \ours{} recovers it ($-30\%$ against the line, 29 of 36). Right: six development scenes, 60k iterations: trained LiDAR-init error over its own line with 4, 7 and 31 training frames, and 31- over 7-frame error; dots: scenes, bold: median; velocity over the last 0.1\,s.}
  \label{fig:degrade}
\end{figure}

\Cref{fig:degrade} shows the test-scene runs one by one (left) and the role of the history density on the development scenes (right, one run).
On the test scenes the trained LiDAR-init model is $+39\%$ [$+15$, $+189$] worse than its own LiDAR line (worse in 27 of 36 runs; the row of Tab.~3 of the paper), and \ours{} is 30\% better than that line ([$-41$, $-15$], 29 of 36 runs).
The trained LiDAR-init model is worse than its own line with 4 (the 1.5\,s history of \cref{sec:supp:fc15}), 7 and 31 training frames ($+37\%$, $+59\%$ and $+208\%$; 4, 5 and 6 of 6 scenes).
With 31 frames both models also forecast worse than with seven at the same 60k iterations ($+33\%$ for LiDAR init, $+28\%$ for \ours{}), so the denser history is confounded with fewer iterations per frame (\cref{sec:supp:readout}); we conclude only that a denser history does not prevent the damage.
The rule fixed before the 31-frame runs, that the radar gain holds if \ours{} is at least 30\% better than LiDAR init in at least five of the six scenes, is met ($-71\%$ [$-80$, $-55$], 6 of 6 scenes; \cref{tab:readout}); against the training-free line the gain with 31 frames is small ($-10\%$, 4 of 6 scenes).

\subsection{Training damage under one scoring rule}
\label{sec:supp:unified}
The training-free LiDAR line and the trained models are scored differently: the line on the SAM2 instance with the most LiDAR points per vehicle, the trained models on all object Gaussians in the box.
To test whether this difference creates the training damage, we use a model whose velocity stays frozen at the LiDAR line while its appearance trains: it forecasts with the line's velocity but is scored exactly like the trained models.
On the same (vehicle, frame) pairs 1.1--1.9\,s ahead (development scenes; \cref{tab:unified}) the two scorings of the line differ by $+3\%$ (median), and trained LiDAR init is $+49\%$ worse than the frozen line (5 of 6 scenes), against $+59\%$ under the original scoring: the scoring rule explains at most a small part of the training damage.
\begin{table}[h]
\caption{\textbf{One scoring rule for the LiDAR line.} Median displacement error (m) 1.1--1.9\,s ahead on the pairs shared by all four estimates.}
\label{tab:unified}
\centering\small
\setlength{\tabcolsep}{3pt}
\resizebox{\linewidth}{!}{%
\begin{tabular}{lccccc}
\toprule
 & & \multicolumn{2}{c}{LiDAR line scored on} & & \\
\cmidrule(lr){3-4}
scene & pairs & instance & Gaussians (frozen) & LiDAR init & \ours{} \\
\midrule
633416 & 90 & 1.34 & 1.45 & 2.71 & 0.93 \\
833427 & 18 & 1.70 & 1.68 & 1.40 & 0.49 \\
633424 & 49 & 0.67 & 0.77 & 1.09 & 0.74 \\
933451 & 45 & 1.99 & 2.10 & 2.44 & 0.98 \\
633496 & 27 & 1.63 & 1.64 & 2.56 & 1.21 \\
933468 & 31 & 0.73 & 0.47 & 3.50 & 0.41 \\
\bottomrule
\end{tabular}}
\end{table}

\paragraph{Constant-velocity instances.}
The damage could come from the flexible temporal basis of the rigid instances, which lets the velocity at $t_c$ depart from the mean motion.
We therefore retrained LiDAR init with every instance held to constant linear and angular velocity: after initialization and after each update, the basis coefficients of its translation and rotation are projected onto the constant-plus-linear subspace.
The rule, fixed before the runs, kept the training-damage finding if this model is at least 20\% worse than its training-free line in at least 4 of 6 scenes.
It is $+22\%$ worse (5 of 6 development scenes; also $+22\%$ against the frozen line of \cref{tab:unified}), against $+59\%$ with the flexible basis, and \ours{} is 55\% better than it (6 of 6).
The basis amplifies the damage but does not cause it.
With radar the result reverses: on the pairs shared by the three models, \ours{} restricted to constant velocity is 33\% better than constant-velocity LiDAR init (5 of 6 scenes) but 24\% worse than \ours{} (better in 1 of 6), so once Doppler supervises the velocity, the flexible basis helps rather than harms.

\subsection{Velocity at $t_c$: end point or mean slope}
\label{sec:supp:readout}
The forecast propagates the model's own end-point velocity, the backward difference of the instance translation over 0.1\,s before $t_c$.
To test whether the excess of the trained LiDAR-init model over its training-free line is a property of the motion or of how the velocity is taken, we re-read the same trained models with the mean slope over the last 0.5\,s and 1\,s and an 11-point least-squares slope over 1\,s; the 0.1\,s difference reproduces the paper's values to $3\times10^{-4}$\,m (\cref{tab:readout}).
On the 18 development runs the excess shrinks from $+59\%$ to $+2\%$ at 1\,s, and on the three test scenes retrained on the A800 (\cref{sec:supp:xmachine}) from $+17\%$ to $-18\%$, while \ours{}'s gain over LiDAR init stays between $-43\%$ and $-56\%$; the end-point velocity of LiDAR init differs from its 1\,s mean slope by 0.80\,m/s (median; 90th percentile 3.8) against 0.28\,m/s for \ours{}.
With the 10\,Hz history (31 frames) the excess over the 31-frame line shrinks but stays positive with the mean slope ($+208\%\to+73\%$ [$-15$, $+150$]), and LiDAR init at 10\,Hz is $+70\%$ worse than at 2\,Hz with the 1\,s mean slope (5 of 6 scenes; $+33\%$ at 0.1\,s); for anchored LiDAR (12 development runs) the gain over LiDAR init shrinks from $-41\%$ to $-10\%$ and \ours{}'s gain over it grows from $-21\%$ to $-29\%$.
The 36 test-scene runs of Tab.~2 of the paper cannot be re-read exactly, because their trained weights are not available to us; an approximation from the keyframe box velocities differs from the exact value by 0.43\,m/s (median) and is not reported.

\begin{table*}[t]
\caption{\textbf{The forecast with the velocity at $t_c$ taken over different windows (exact, from the trained weights).} Median relative change over runs, 95\% scene-cluster interval, runs in which the first-named model (or, in the third column, the training-free line) is better; last column: run medians of the displacement error 1.1--1.9\,s ahead. Development: six scenes $\times$ three runs; test: 933427, 233404 and 733462 trained once on the A800; 10\,Hz: the 31-frame history, where the training-free LiDAR+radar line uses all sweeps; with 31 frames it coincides with the LiDAR line within 0.03\,m in every scene, and \ours{} is 10\% better than either (4 of 6 scenes).}
\label{tab:readout}
\centering\small\setlength{\tabcolsep}{3pt}
\resizebox{\ifdim\width>\textwidth\textwidth\else\width\fi}{!}{\begin{tabular}{l l c c c c}
\toprule
runs & velocity over & \ours{} vs.\ LiDAR init & LiDAR init vs.\ LiDAR line & \ours{} vs.\ LiDAR+radar line & LiDAR init / \ours{} (m) \\
\midrule
dev., 18 & 0.1\,s (paper) & $-56\%$ [$-78$, $-48$], 18/18 & $+59\%$ [$-7$, $+244$], 15/18 & $-34\%$ [$-40$, $-9$] & 2.17 / 0.78 \\
dev., 18 & 0.5\,s & $-54\%$ [$-78$, $-35$], 15/18 & $+16\%$ [$+1$, $+155$], 13/18 & $-41\%$ [$-51$, $-9$] & 1.93 / 0.73 \\
dev., 18 & 1\,s & $-43\%$ [$-67$, $-19$], 15/18 & $+2\%$ [$-19$, $+99$], 9/18 & $-32\%$ [$-46$, $-3$] & 1.41 / 0.81 \\
dev., 18 & 1\,s, least squares & $-43\%$ [$-63$, $-9$], 16/18 & $+7\%$ [$-18$, $+90$], 11/18 & $-29\%$ [$-45$, $-3$] & 1.40 / 0.80 \\
\midrule
test, 3 & 0.1\,s & $-43\%$, 3/3 & $+17\%$, 2/3 & $+12\%$ & 2.04 / 1.04 \\
test, 3 & 1\,s & $-45\%$, 3/3 & $-18\%$, 1/3 & $-26\%$ & 1.84 / 0.95 \\
\midrule
10\,Hz dev., 6 & 0.1\,s & $-71\%$ [$-80$, $-55$], 6/6 & $+208\%$ [$+36$, $+390$], 6/6 & $-10\%$ (all sweeps) & -- \\
10\,Hz dev., 6 & 1\,s & $-59\%$ [$-66$, $+0$], 5/6 & $+73\%$ [$-15$, $+150$], 4/6 & $-13\%$ (all sweeps) & -- \\
\bottomrule
\end{tabular}}
\end{table*}

\paragraph{Training longer does not add to the damage.}
For LiDAR init on five development scenes (933468 excluded) we saved the 15k, 30k and 60k checkpoints of one training run and forecast from each on the pairs shared with the 60k run of Tab.~2 of the paper, \ours{} and the training-free line (\cref{tab:p3}).
With both read-outs of the velocity (0.1\,s and 1\,s) the excess over the training-free line is already present at 15k iterations and does not grow afterwards (pre-registered rule: accumulation needs a monotonic scene median with at least four of five scenes worse at 60k than at 15k; it fails with both).
The damage thus arises early in training, so this check cannot separate the larger damage with 31 training frames (\cref{tab:readout}) from the fewer iterations per frame under the same 60k budget.

\paragraph{Run-to-run variation.}
The repeated run also measures how much a model changes when it is retrained: against the original 60k model of the same scene and settings, the repeated 60k checkpoint differs in median displacement error by $+6/+15/+31/-39/-12\%$ (0.1\,s velocity) and $+43/-35/+10/+17/+26\%$ (1\,s) on 633416, 833427, 633424, 933451 and 633496, that is by 6--43\% in magnitude, the range quoted in Sec.~6 of the paper; only 633496 was retrained with identical code ($-12\%$ / $+26\%$); the other four used a later version whose added options were switched off.

\begin{table*}[t]
\caption{\textbf{Damage of the measured velocity along training.} Scene-level median relative change of the 1.1--1.9\,s displacement error against the training-free LiDAR line, 95\% scene-cluster interval, five development scenes (pairs shared by all models: 90 / 18 / 49 / 45 / 27). The three checkpoints come from one repeated training run; "original" is the LiDAR-init run of Tab.~2 of the paper.}
\label{tab:p3}
\centering\small\setlength{\tabcolsep}{4pt}
\resizebox{\ifdim\width>\textwidth\textwidth\else\width\fi}{!}{\begin{tabular}{l c c c c c}
\toprule
LiDAR init vs.\ its training-free line & 15k & 30k & 60k (repeat) & 60k (original) & \ours{} \\
\midrule
velocity over 0.1\,s & $+55\%$ [$-8$, $+171$] & $+52\%$ [$-20$, $+131$] & $+39\%$ [$-25$, $+114$] & $+57\%$ [$-17$, $+102$] & $-31\%$ [$-71$, $+10$] \\
velocity over 1\,s & $+21\%$ [$-34$, $+117$] & $+25\%$ [$-32$, $+69$] & $+29\%$ [$-50$, $+55$] & $-2\%$ [$-23$, $+38$] & $-36\%$ [$-71$, $+25$] \\
\bottomrule
\end{tabular}}
\end{table*}

\subsection{Post-hoc override: inserting the measurement after training}
\label{sec:supp:override}
This section tests whether the measured velocity can be inserted into an already trained scene instead of being kept during training.  For the 18 LiDAR-init development models (six scenes, three runs) we replace every instance's motion by the straight line of the training-free fusion, the LiDAR track fused with the radar of the whole history (\emph{3\,s line}) or of its last second (\emph{1\,s line}, the LiDAR+radar line of the paper), anchored at $t_c$ so that the state at $t_c$ is unchanged, and render the 24 history frames that were never trained on, the \emph{unseen history frames} of the paper (frames 1--4, 6--9, \dots, 26--29; six of them carry evaluation boxes).  The override reproduces the training-free motion by construction (per-run median $|\Delta|\le 0.035$\,m against the training-free estimate) and reproduces the unmodified model bit for bit when fed the model's own velocity (12 of 12 identity checks on the first two runs).  \Cref{tab:override,fig:override} give the result: in all six scenes the unseen history frames degrade, while the frozen model, trained from the start on the same line (available for five scenes), does not.  The damage remains for vehicles that move within 0.5\,m of the line ($+22\%$ box LPIPS, post hoc): appearance and geometry are fitted to the trained, partly wrong trajectory (the velocity ambiguity of Sec.~3 of the paper), so changing the trajectory afterwards requires refitting appearance; a short appearance refit after the override recovers most of the damage (next paragraph).

\begin{table*}[t]
\caption{\textbf{Post-hoc override on the development scenes.} Scene-level medians (runs averaged), 95\% scene-cluster intervals; "scenes" counts those meeting the pre-registered collapse rule (box LPIPS $\ge +10\%$, dynamic-ROI PSNR $\le -1$\,dB, or LiDAR surface error $\ge +20\%$).  The third run of 633424 is excluded, because re-rendering its unmodified model does not reproduce its RTX 4090 renders exactly (up to 5 gray levels); including it does not change the verdict.  Future-frame motion of the override equals training-free extrapolation by construction.}
\label{tab:override}
\centering\small\setlength{\tabcolsep}{4pt}
\resizebox{\ifdim\width>\textwidth\textwidth\else\width\fi}{!}{\begin{tabular}{l c c c}
\toprule
history frames, vs.\ the unmodified model & $\Delta$ box LPIPS & $\Delta$ dynamic-ROI PSNR & scenes \\
\midrule
override, 3\,s line & $+31\%$ [$+26$, $+51$] & $-1.9$\,dB & 6/6 worse \\
override, 1\,s line & $+30\%$ [$+26$, $+51$] & $-1.7$\,dB & 6/6 worse \\
frozen (trained on the 3\,s line) & within 1\% & $+0.8$\,dB & 0/5 worse \\
\midrule
future frames, override vs.\ \ours{} & $-0.1\%$ (tie) & -- & motion $+55\%$ [$+14$, $+106$] \\
\bottomrule
\end{tabular}}
\end{table*}

\begin{figure*}[t]
  \centering
  \includegraphics[width=\textwidth]{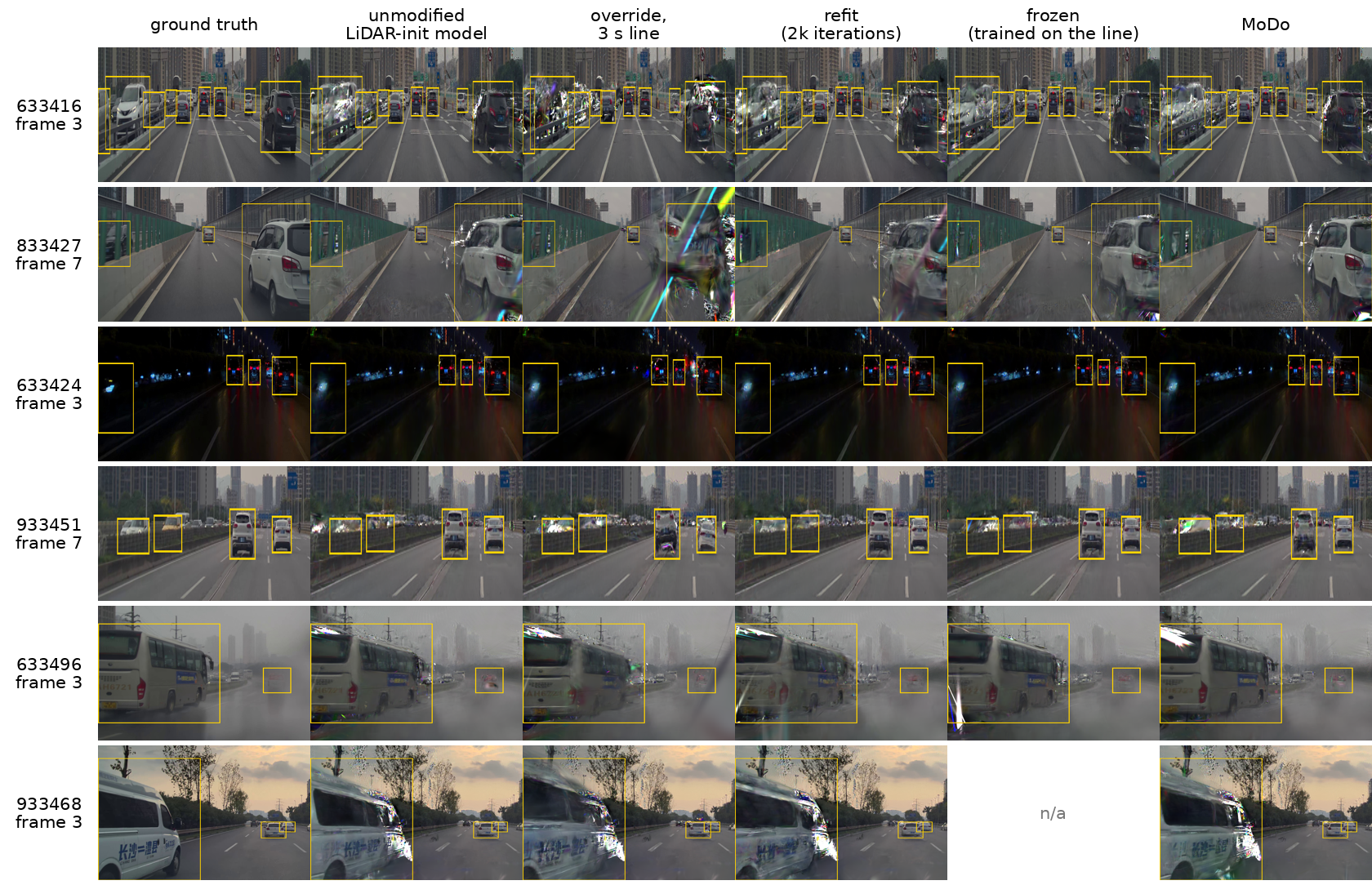}
  \caption{\textbf{Unseen history frames after the override, with and without an appearance refit (first run; the frame whose dynamic-ROI PSNR drop is closest to the scene median).} Columns: ground truth, unmodified LiDAR-init model, override with the 3\,s line, refit (the same line plus a 2k-iteration appearance refit with the motion frozen), frozen (trained on the line from the start; none for 933468), \ours{}. The refit closes most of the gaps the override opens; the white SUV of 833427 and the bus of 633496 keep visible seams that the frozen model does not have.}
  \label{fig:phft}
\end{figure*}

\begin{figure*}[t]
  \centering
  \includegraphics[width=\textwidth]{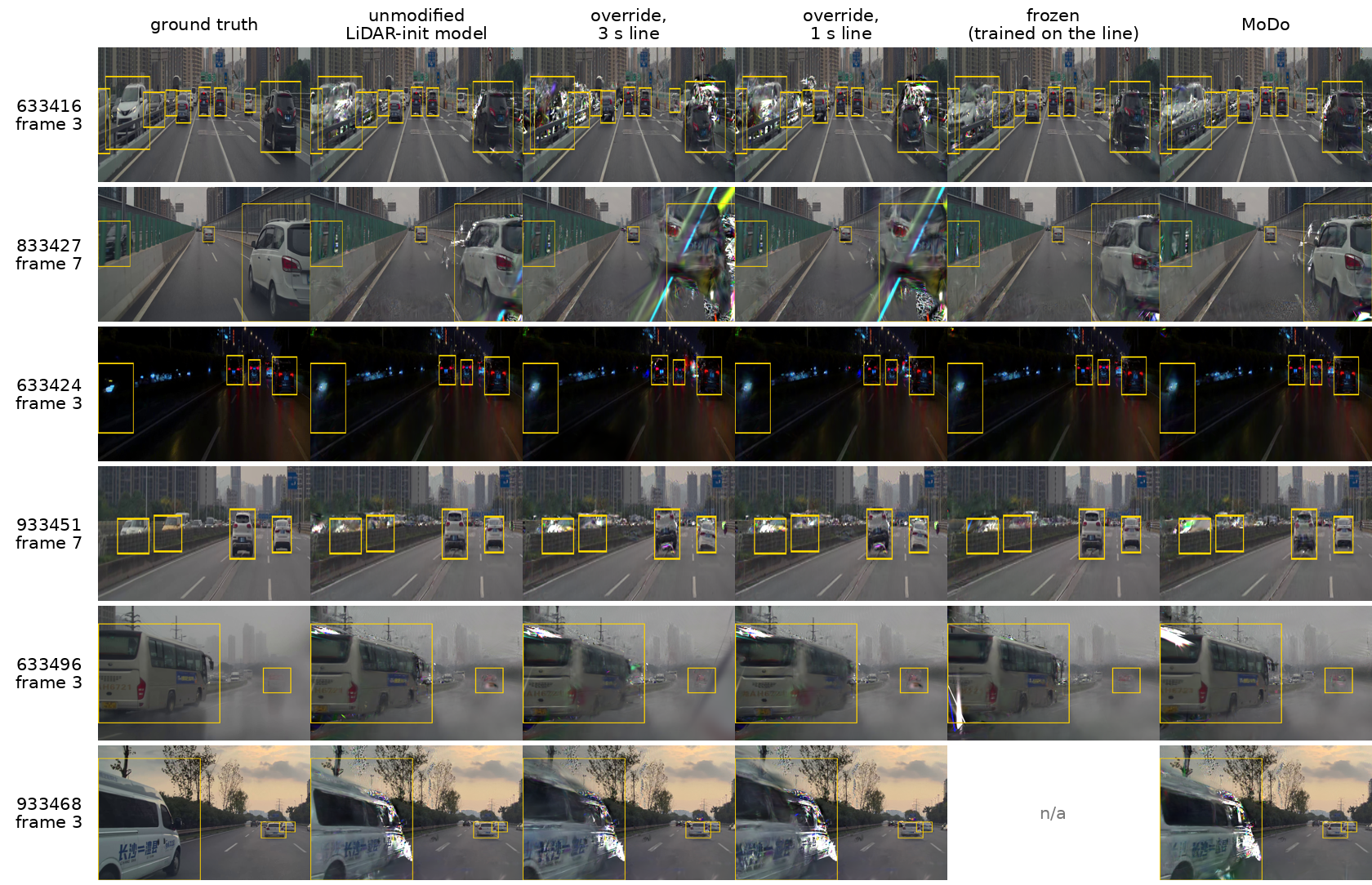}
  \caption{\textbf{Unseen history frames after the post-hoc override (first run; the frame whose dynamic-ROI PSNR drop is closest to the scene median).} Columns: ground truth, unmodified LiDAR-init model, override with the 3\,s line, override with the 1\,s line, frozen (trained on the line), \ours{}.  Vehicles whose appearance was fitted to the trained trajectory break up once the trajectory is replaced; the frozen model does not.}
  \label{fig:override}
\end{figure*}

\paragraph{Refitting appearance after the override, and overriding only the main vehicles.}
Two follow-ups on the six development scenes (first run), pre-registered and scored with the same six unseen history frames (\cref{tab:phft}; here scene values come from the first run, whereas \cref{tab:override} averages the runs first, which is why the override reads $+35\%$ [$+28$, $+43$] here and $+31\%$ [$+26$, $+51$] there).
\emph{Refit}: the trained LiDAR-init model receives the measured 3\,s line, the instance motion is frozen and appearance and geometry are refit for 2{,}000 iterations on the seven training frames; the frozen motion is verified bit for bit and the resulting forecast matches that of the training-free fusion (median $|\Delta|\le0.02$\,m).
The refit recovers about 80\% of the damage (\cref{fig:phft}; box LPIPS $+5.9\%$ [$-4$, $+18$] against the unmodified model, 4 of 6 scenes within $+10\%$; 833427 and 633496 stay at $+20\%$ and $+17\%$) and restores the training frames (44--48\,dB), but remains worse than the frozen model trained on the same line from the start ($+10\%$ [$+6$, $+25$], worse in all five scenes that have both models; dynamic-ROI PSNR $-1.1$\,dB).
On the future frames its images tie \ours{} (box LPIPS $+0.5\%$) while its motion is, by construction, training-free extrapolation ($+0.7\%$ against the fusion), $+54\%$ worse than \ours{} with the velocity over the last 0.1\,s and $+80\%$ with the 1\,s mean slope.
\emph{Main vehicles only}: overriding only the instances matched to a ground-truth vehicle, with every other instance keeping its trained motion, breaks the history frames as much as overriding all of them ($+32\%$ [$+28$, $+50$], 6 of 6 scenes, dynamic-ROI PSNR $-2.1$\,dB; $-0.2\%$ relative to the full override): the damage is in the vehicles themselves, not in displaced fragments.

\begin{table*}[t]
\caption{\textbf{Refitting after the override, and overriding the main vehicles only.} Scene-level medians (first run) with 95\% scene-cluster intervals over the six unseen history frames; the count is the number of scenes at or above $+10\%$ box LPIPS. The main-vehicle override pools the three runs (14 of the 18 models: the third run of 633424 is left out as in \cref{tab:override}, and so are three models whose unmodified re-render is not reproduced byte for byte).}
\label{tab:phft}
\centering\small\setlength{\tabcolsep}{4pt}
\resizebox{\ifdim\width>\textwidth\textwidth\else\width\fi}{!}{\begin{tabular}{l c c c}
\toprule
history frames (first run) & $\Delta$ box LPIPS & $\Delta$ dynamic-ROI PSNR & $\Delta$ PSNR outside the ROI \\
\midrule
override, all instances, vs.\ unmodified & $+35.1\%$ [$+28$, $+43$], 6/6 & $-2.30$\,dB & $-0.84$\,dB \\
override, main vehicles only, vs.\ unmodified & $+32.2\%$ [$+28$, $+50$], 6/6 & $-2.10$\,dB & $-0.57$\,dB \\
refit vs.\ unmodified & $+5.9\%$ [$-4$, $+18$], 2/6 & $+0.31$\,dB & $-0.11$\,dB \\
refit vs.\ override & $-18.3\%$ [$-32$, $-11$], 0/6 & $+2.60$\,dB & $+0.63$\,dB \\
refit vs.\ frozen (5 scenes) & $+10.0\%$ [$+6$, $+25$], 2/5 & $-1.06$\,dB & $-0.84$\,dB \\
\bottomrule
\end{tabular}}
\end{table*}

\subsection{Shorter history: 1.5\,s}
\label{sec:supp:fc15}
The 3\,s history and 1.9\,s horizon follow the 2\,Hz annotation rate and the 50-frame clips.  \Cref{tab:fc15} repeats the development-scene comparison with a 1.5\,s history (training frames 0, 5, 10, 15; radar up to frame 15) and a horizon up to 3.4\,s, with the 1\,s radar-window variant of \ours{}.  The relative gain at 1.1--1.9\,s is unchanged ($-61\%$ vs.\ $-62\%$ with 3\,s), absolute errors grow with fewer training frames, and the gain shrinks to $-41\%$ at 2--3.4\,s.

\begin{table*}[t]
\caption{\textbf{A shorter history.} Six development scenes, shared pairs of LiDAR init and \ours{} in each window, scene-cluster bootstrap.}
\label{tab:fc15}
\centering\small\setlength{\tabcolsep}{4pt}
\resizebox{\ifdim\width>\textwidth\textwidth\else\width\fi}{!}{\begin{tabular}{l l c c c}
\toprule
history & window & LiDAR init $\to$ \ours{} (m) & \ours{} vs.\ LiDAR init & 1\,s radar window \\
\midrule
1.5\,s & 1.1--1.9\,s & 2.53 $\to$ 1.15 & $-61\%$ [$-79$, $-39$], 6/6 & $-55\%$ [$-64$, $-24$], 6/6 \\
1.5\,s & 2--3.4\,s & 3.85 $\to$ 2.38 & $-41\%$ [$-64$, $-23$], 6/6 & $-35\%$ [$-58$, $-19$], 6/6 \\
3\,s & 1.1--1.9\,s & 2.50 $\to$ 0.83 & $-62\%$ [$-77$, $-42$], 6/6 & -- \\
\bottomrule
\end{tabular}}
\end{table*}

\section{What radar adds: controls}
\label{sec:supp:F}

\subsection{Time-matched radar}
\label{sec:supp:tm50}
\ours{} trains on every radar sweep before $t_c$ (about 40 at 13.2\,Hz), whereas LiDAR init uses the seven training frames at 2\,Hz. To separate the Doppler measurement from the denser sampling of the motion, we keep only the sweeps within 50\,ms of a training frame (about seven; the three passes of the initialization and the loss all see only these sweeps) and retrain \ours{} on the six development scenes (\cref{tab:tm50}; the rule, written before the runs, was that the gain is attributed to Doppler if the median change against LiDAR init stays below $-30\%$ and at least five of six scenes improve).

\begin{table}[h]
\caption{\textbf{Time-matched radar.} Median displacement error (m) at 1.1--1.9\,s on the (vehicle, frame) pairs shared by the three models of each scene; relative change against LiDAR init in parentheses; last column: vehicles whose median error improves under the time-matched radar. Restricting the radar to the training-frame times changes the gain by at most 7 points on four scenes and shrinks it by 18 and 20 points on 633424 and 933468; the scene-cluster bootstrap interval of the median change is $[-64\%,-32\%]$.}
\label{tab:tm50}
\centering\small
\setlength{\tabcolsep}{4pt}
\resizebox{\linewidth}{!}{%
\begin{tabular}{lrrrrr}
\toprule
Scene & Pairs / veh. & LiDAR init & All sweeps & Time-matched & Veh.\ better \\
\midrule
633416 & 90 / 10 & 2.70 & 0.93 ($-66\%$) & 1.11 ($-59\%$) & 8/10 \\
833427 & 18 / 2 & 1.40 & 0.49 ($-65\%$) & 0.54 ($-61\%$) & 2/2 \\
633424 & 49 / 6 & 1.09 & 0.74 ($-32\%$) & 0.93 ($-14\%$) & 4/6 \\
933451 & 36 / 4 & 1.68 & 0.86 ($-49\%$) & 0.84 ($-50\%$) & 3/4 \\
633496 & 27 / 3 & 2.56 & 1.21 ($-53\%$) & 1.02 ($-60\%$) & 1/3 \\
933468 & 31 / 4 & 3.50 & 0.41 ($-88\%$) & 1.14 ($-68\%$) & 3/4 \\
\midrule
Median & & & $-59\%$ & $-59\%$ & 6/6 scenes \\
\bottomrule
\end{tabular}}
\end{table}

\subsection{Controls on the test scenes}
\label{sec:supp:round3}
We trained six more variants on the 20 test scenes, on the A100 and with the code of Tab.~2 of the paper; the variants and their decision rules were fixed before the runs: radar initialization without the Doppler loss, LiDAR init with the gated and with the not-gated Doppler loss, deformable AD-GS without radar, the fused velocity frozen while appearance trains (two runs), and LiDAR init with a LiDAR depth loss (together with \ours{} plus the same loss). All have one run unless stated.
The depth loss projects the LiDAR points of each training frame into its image (object points moved to the camera time with their LiDAR-track velocity) and applies a Huber loss ($\beta=0.1$, weight 0.5, 4096 random points per step) to $z_\text{LiDAR}/d_\text{render}-1$ at pixels with rendered opacity above 0.5; it uses no box.
Point-wise Doppler on AD-GS was trained on the A800 (\cref{sec:supp:pointwise}).
Tables with several variants use the pairs shared by all of them; two-model comparisons use the pairs of their two models, as in Tab.~2 of the paper.

\paragraph{Ablation.}
\Cref{tab:r3_ablation} repeats the ablation of the paper on the test scenes, with one run per scene; it is the test block of Tab.~4 of the paper.
The not-gated loss lowers the error of LiDAR init by 22\% (14 of 18 scenes), the gated loss by 54\% (17 of 18), radar initialization alone by 23\% (14 of 18), and \ours{} by 53\% (18 of 18).
Radar initialization on top of the gated loss changes the median little (displacement $+2\%$, velocity at $t_c$ $+3\%$, \ours{} better in 7 of 18 scenes), because its effect splits by scene: it rescues the two scenes in which the variants started from the LiDAR track fail after training, 633436 (gated loss alone vs.\ \ours{}: 14.44 vs.\ 1.84\,m; velocity at $t_c$ 9.95 vs.\ 0.88\,m/s) and 933355 (1.75 vs.\ 0.86\,m), and costs in three others, 633351 (1.32 vs.\ 2.91\,m), 733462 (0.60 vs.\ 1.03) and 033331 (2.51 vs.\ 3.34).
\paragraph{The gate.}
Two rules were fixed before the not-gated loss was trained on the test scenes: the gate stays a named part of the method if the gated loss is better than the not-gated one in at least 12 of the 18 scenes, and a gain on the test scenes below half the development gain is named as a limitation.
On the pairs the two variants share, the gated loss is 32\% better than the not-gated one ([$-47$, $-8$]; better in 15 of 18 scenes; 1.01 against 1.52\,m), against 38\% on the development scenes with two runs ([$-80$, $-22$], 11 of 12 runs; \cref{sec:supp:abl2}).
Both rules are met.
Against LiDAR init, on the pairs of these two, the not-gated loss is 18\% better ([$-59$, $-5$]; 15 of 19 scenes).

\begin{table}[t]
\caption{\textbf{Ablation on the test scenes (one run).} Median over the 18 scenes of the median displacement error 1--2\,s ahead on the pairs shared by the five variants (795 pairs, 9--117 per scene; 633408 has no moving vehicle and \ours{} loses the vehicle of 433491), relative change against LiDAR init with a 95\% scene-cluster interval and scenes better, median velocity error at $t_c$ (m/s). The development block of Tab.~4 of the paper pools two runs (\cref{sec:supp:abl2}).}
\label{tab:r3_ablation}
\centering\small\setlength{\tabcolsep}{4pt}
\resizebox{\linewidth}{!}{\begin{tabular}{l c c c}
\toprule
 & disp.\ (m) & vs.\ LiDAR init & vel.\ \\
\midrule
LiDAR init & 2.10 & -- & 1.53 \\
\quad + Doppler loss, not gated & 1.35 & $-22\%$ [$-59$, $-7$], 14/18 & 0.62 \\
\quad + gated Doppler loss & 0.98 & $-54\%$ [$-74$, $-44$], 17/18 & 0.40 \\
Radar init, no Doppler loss & 2.20 & $-23\%$ [$-29$, $-14$], 14/18 & 1.35 \\
\quad + gated Doppler loss (\ours{}) & \textbf{0.91} & $-53\%$ [$-75$, $-45$], 18/18 & \textbf{0.38} \\
\bottomrule
\end{tabular}}
\end{table}

\paragraph{Deformable AD-GS.}
Without radar, AD-GS recovers 13\% of the true speed at $t_c$ on the test scenes (3--22\% per scene; LiDAR init 89\%, \ours{} 98\%, on the pairs of all three) and is 14.7\,m off 1--2\,s ahead against 0.97\,m for \ours{} ($-93\%$ [$-96$, $-90$], 18 of 18 scenes; official subset $-92\%$, 13 of 13) and 2.49\,m for LiDAR init (LiDAR init against AD-GS: $-84\%$ [$-87$, $-63$], 17 of 18), each on the pairs of its two models; on the development scenes \ours{} is $-95\%$ (6 of 6; AD-GS on the A100, \ours{} on the A800).
Point-wise Doppler on AD-GS was trained for the test scenes on the A800 (\cref{tab:pointwise}), where AD-GS itself matches its A100 runs within 1\% (\cref{sec:supp:xmachine}).

\paragraph{Frozen fused velocity.}
Freezing the fused velocity while appearance trains, \ie the LiDAR+radar measurement scored like the trained models, is the simplest way to keep the measurement; it has two runs on the test scenes.
The rule fixed before these runs was to report the comparison whatever it is, to call the two equal if the interval includes zero, and to say that the simpler variant works as well if it is at least 15\% better than \ours{}.
On the pairs of the two models \ours{} is 16\% better than the frozen variant ([$-36$, $-7$]; better in 25 of 36 runs and 12 of 18 scenes; medians over runs 0.90 against 1.09\,m), with a velocity error at $t_c$ of 0.42 against 0.49\,m/s.
By run the change is $-9\%$ [$-40$, $+26$] (11 of 18 scenes) and $-24\%$ [$-35$, $-8$] (14 of 18).
On the development scenes the frozen variant was 20\% worse than \ours{} (\cref{tab:ledger}).
Scored like the trained models, the frozen variant stays at the level of the training-free 3\,s LiDAR+radar line ($+1\%$ [$-4$, $+6$], scene level over both runs), so the scoring does not favor the training-free lines.
Its forecast images do not differ from those of \ours{} (box LPIPS $+0.5\%$ [$-5$, $+6$], lower in 8 of 18 scenes).

\paragraph{LiDAR depth.}
The pre-registered rule for this control held radar to add to depth if \ours{} without depth is at least 20\% better than LiDAR init with depth in at least two thirds of the scenes.
It holds: $-52\%$ [$-64$, $-38$], 18 of 18 scenes (0.95 vs.\ 1.79\,m).
The depth loss lowers the error of LiDAR init by 16\% ([$-36$, $-2$], 14 of 19 scenes), and \ours{} with the same loss is 38\% better than LiDAR init with it (17 of 18).
It fixes geometry rather than motion: it pulls the car surface of LiDAR init 24\% closer to the held-out LiDAR 1--2\,s ahead (13 of 18 scenes) but leaves the forecast images unchanged (box LPIPS $+1\%$).
Added to \ours{}, the depth loss does not improve the forecast images either ($+1\%$, 9 of 18 scenes) and worsens the forecast ($+22\%$, scene level), so it does not meet the rule fixed for a visual variant (\cref{tab:ledger}), as on the development scenes.

\subsection{Sensitivity to the gate threshold and the loss weight}
\label{sec:supp:sensitivity}
We retrained \ours{} on the six development scenes with the gate threshold at 0.6 and 0.95 instead of 0.8, and the Doppler weight $\lambda$ at 0.003 and 0.03 instead of 0.01 (\cref{tab:sensitivity}).
The rule, fixed before the runs, called the method robust if every variant beats LiDAR init in at least five of six scenes and stays within $\pm25\%$ of \ours{}; all four do, and we keep 0.8 and 0.01.
The variants lose mainly on the hard scene 933468.
\begin{table}[h]
\caption{\textbf{Sensitivity of \ours{} to its two hyper-parameters (forecast).} Median over scenes of the relative change of the scene-median displacement error 1--2\,s ahead, on the pairs shared by the variant, \ours{} and LiDAR init; scenes in which the variant is better.}
\label{tab:sensitivity}
\centering\small
\setlength{\tabcolsep}{4pt}
\resizebox{\linewidth}{!}{%
\begin{tabular}{lcccc}
\toprule
6 dev.\ scenes & vs.\ \ours{} & better & vs.\ LiDAR init & better \\
\midrule
gate threshold 0.6 & $+7\%$ & 3/6 & $-58\%$ & 6/6 \\
gate threshold 0.95 & $+6\%$ & 2/6 & $-57\%$ & 6/6 \\
$\lambda = 0.003$ & $+11\%$ & 2/6 & $-59\%$ & 6/6 \\
$\lambda = 0.03$ & $+11\%$ & 3/6 & $-66\%$ & 6/6 \\
\bottomrule
\end{tabular}}
\end{table}

\subsection{Component ablation, per run}
\label{sec:supp:abl2}
The ablation of the paper (Tab.~4) pools two training runs of the six development scenes.
Three of its variants received their second run for this table, under a rule fixed beforehand: report the result without a threshold and name the cells whose two runs disagree.
\Cref{tab:abl2} lists each run and the direct comparisons.
Pooled over the two runs on the pairs shared by all five variants, as in Tab.~4 of the paper, the changes against LiDAR init are $-27\%$ [$-47$, $+5$] for the not-gated loss (8 of 12 runs), $-61\%$ [$-79$, $-54$] for the gated loss (12 of 12), $-11\%$ [$-25$, $+4$] for radar initialization alone (7 of 12) and $-51\%$ [$-85$, $-48$] for \ours{} (12 of 12).

The gated loss lowers the error of LiDAR init in all six scenes in both runs.
The not-gated loss is better than LiDAR init in five scenes in the first run and in three in the second, and its sign flips between the runs in 633416 and 933468; on the pairs the two variants share, the gate lowers its error by 38\% ([$-80$, $-22$], 11 of 12 runs, 5 of 6 scenes).
Radar initialization does not move the median.
Alone it changes the error of LiDAR init by $-4\%$ ([$-18$, $+8$]) on the pairs of these two variants, against $-11\%$ on the pairs of all five, and \ours{} is 11\% above the gated loss alone ([$-17$, $+17$], better in 5 of 12 runs).
In the first run, adding radar initialization to the gated loss lowered the velocity error at $t_c$ (0.47 vs.\ 0.56\,m/s); in the second it did not (0.39 vs.\ 0.35).
Its value is the rescue of scenes in which both variants started from the LiDAR track fail (\cref{sec:supp:round3}).
With instance preparation (\cref{sec:instprep}) as a sixth variant, the shared pairs shrink to 475 and the 12-run medians are 0.89\,m for \ours{} and 0.75\,m with the preparation ($-68\%$ [$-81$, $-55$] against LiDAR init, 12 of 12 runs).

\begin{table*}[t]
\caption{\textbf{Component ablation per training run (forecast, six development scenes).} Top, per run: median over the six scenes of the scene-median displacement error 1--2\,s ahead (m) on the pairs shared by the five variants of that run, scenes better than LiDAR init, median change with a scene-bootstrap 95\% interval, median velocity error at $t_c$ (m/s); Tab.~4 of the paper pools the two runs (484 pairs). Bottom: median per-run change of the first-named variant with a 95\% scene-cluster interval; a scene counts as better if the mean change of its two runs is below zero.}
\label{tab:abl2}
\centering\small\setlength{\tabcolsep}{5pt}
\begin{tabular}{l cccc cccc}
\toprule
 & \multicolumn{4}{c}{Run 1 (233 pairs)} & \multicolumn{4}{c}{Run 2 (251 pairs)} \\
\cmidrule(lr){2-5}\cmidrule(l){6-9}
rigid instances & disp. & better & change [95\% CI] & vel. & disp. & better & change [95\% CI] & vel. \\
\midrule
LiDAR init & 2.81 & -- & -- & 1.97 & 2.00 & -- & -- & 1.39 \\
\quad + Doppler loss, not gated & 1.44 & 5/6 & $-40\%$ [$-66$, $-1$] & 1.14 & 1.89 & 3/6 & $+1\%$ [$-52$, $+134$] & 1.48 \\
\quad + gated Doppler loss & 0.80 & 6/6 & $-65\%$ [$-79$, $-20$] & 0.56 & 0.66 & 6/6 & $-61\%$ [$-77$, $-53$] & 0.35 \\
Radar init, no Doppler loss & 2.15 & 4/6 & $-19\%$ [$-42$, $+57$] & 1.94 & 2.05 & 3/6 & $-4\%$ [$-23$, $+8$] & 1.24 \\
\quad + gated Doppler loss (\ours{}) & 0.83 & 6/6 & $-59\%$ [$-86$, $-18$] & 0.47 & 0.90 & 6/6 & $-49\%$ [$-76$, $-46$] & 0.39 \\
\bottomrule
\end{tabular}

\vspace{2mm}
\begin{tabular}{l c cc c}
\toprule
Direct comparison (12 runs, pairs of the two variants) & change [95\% CI] & runs better & scenes better & medians (m) \\
\midrule
gated vs.\ not-gated Doppler loss, both on LiDAR init & $-38\%$ [$-80$, $-22$] & 11/12 & 5/6 & 0.80 vs.\ 1.44 \\
\ours{} vs.\ gated Doppler loss on LiDAR init & $+11\%$ [$-17$, $+17$] & 5/12 & 1/6 & 0.89 vs.\ 0.75 \\
radar init vs.\ LiDAR init, no Doppler loss & $-4\%$ [$-18$, $+8$] & 6/12 & 4/6 & 2.06 vs.\ 2.31 \\
\ours{} vs.\ LiDAR init & $-56\%$ [$-77$, $-48$] & 12/12 & 6/6 & 0.89 vs.\ 2.31 \\
\bottomrule
\end{tabular}
\end{table*}

\subsection{Fewer radar returns}
\label{sec:supp:thin}
To measure how much of the gain survives a sparser radar, we keep each front-radar return independently with probability 0.5 or 0.1 (sweep times, the cut at $t_c$ and all other fields unchanged; the initialization and the Doppler loss both see only the thinned radar) and retrain \ours{} on the six development scenes, one run each (\cref{tab:thin}).
The rule, written before the runs, is the one of the time-matched radar (\cref{sec:supp:tm50}): the gain is retained if the median change against LiDAR init stays below $-30\%$ and at least five of six scenes improve.

With half of the returns the result does not change ($-61\%$ against $-62\%$ with all returns; $+3\%$ [$-5$, $+63$] against full-radar \ours{} on the shared pairs).
With a tenth, \ours{} still beats LiDAR init in all six scenes and passes the rule ($-34\%$ [$-53$, $-24$]), but about half of the gain is gone: its error is 38\% above full-radar \ours{} ([$+3$, $+344$], better in none of the six scenes) and the velocity error at $t_c$ rises from 0.34 to 0.92\,m/s, with 3.2 instead of 23.4 object returns passing the gate per sweep.
The drop in gain is uneven: 833427 and 633424 hardly change, while 933468 returns almost to LiDAR init (2.83 vs.\ 3.50\,m).
A radar with far fewer returns than the one we train on should therefore be expected to give a smaller gain, which may contribute to the weaker result on View-of-Delft (\cref{sec:supp:vod}).

\paragraph{Radar coverage.}
Filling the front radar's coverage holes with simulated returns of the ground-truth boxes, the most coverage a radar could give, yields a median displacement error of 0.89\,m over the six development scenes, against 0.83\,m with the real radar (22 and 24 of 30 vehicles better than LiDAR init).
The coverage of the real radar is therefore not what limits \ours{}.

\begin{table}[h]
\caption{\textbf{\ours{} with a thinned front radar (forecast, six development scenes, one run).} Median displacement error (m) 1--2\,s ahead on the (vehicle, frame) pairs shared by the four models of each scene; the changes against LiDAR init use the pairs of each two-model comparison, as in \cref{tab:tm50}, with a scene-bootstrap 95\% interval. Velocity error at $t_c$ in m/s; gated returns: object returns that pass the gate per training sweep (median over scenes). Five vehicles are lost under every radar density.}
\label{tab:thin}
\centering\small
\setlength{\tabcolsep}{4pt}
\resizebox{\linewidth}{!}{%
\begin{tabular}{lrrrrr}
\toprule
Scene & Pairs & LiDAR init & All returns & 50\% & 10\% \\
\midrule
633416 & 90 & 2.70 & 0.93 & 0.90 & 1.89 \\
833427 & 18 & 1.40 & 0.49 & 0.53 & 0.49 \\
633424 & 49 & 1.09 & 0.74 & 0.69 & 0.78 \\
933451 & 45 & 2.44 & 0.98 & 0.96 & 1.42 \\
633496 & 27 & 2.56 & 1.21 & 1.41 & 1.59 \\
933468 & 31 & 3.50 & 0.41 & 0.87 & 2.83 \\
\midrule
Median of scenes & & 2.50 & 0.83 & 0.89 & 1.51 \\
vs.\ LiDAR init & & & $-62\%$ & $-61\%$ & $-34\%$ \\
\quad 95\% interval & & & [$-77$, $-42$] & [$-71$, $-41$] & [$-53$, $-24$] \\
\quad scenes better & & & 6/6 & 6/6 & 6/6 \\
vs.\ all returns & & & & $+3\%$ & $+38\%$ \\
\quad 95\% interval & & & & [$-5$, $+63$] & [$+3$, $+344$] \\
Vel.\ error at $t_c$ & & & 0.34 & 0.50 & 0.92 \\
Gated returns & & & 23.4 & 16.6 & 3.2 \\
\bottomrule
\end{tabular}}
\end{table}

\section{Other data and machines}
\label{sec:supp:G}

\subsection{Synthetic scenes, per scenario}
\label{sec:supp:carla}
\Cref{tab:carla} lists the numbers behind Fig.~5 of the paper, including the line-of-sight and lateral parts. The synthetic radar is a ray caster whose detection model is calibrated to the front-radar statistics of OmniHD-Scenes (resolution cells, detection probability, noise, static false alarms); it has no moving clutter or multipath.

\paragraph{Calibrated radar defects.}
On five scenarios we retrained \ours{} with a synthetic radar that adds defects calibrated to OmniHD-Scenes: moving clutter outside the boxes, height effects, missed detections near targets and the Doppler acceptance window.
Against LiDAR init the gain changes by at most 6 points on s03, s06 and s07 ($-76\%$, $-86\%$, $-76\%$ against $-72\%$, $-92\%$, $-81\%$ with the radar of \cref{tab:carla}), shrinks on s02 ($-48\%$ and $-22\%$ in two runs, against $-69\%$) and disappears on s10, a single slow vehicle whose LiDAR error is only 0.3\,m ($-10\%$ and $+234\%$, against $-40\%$ and $-64\%$).

\begin{table*}[t]
\caption{\textbf{Synthetic scenes with exact motion, two training runs.} Median displacement error (m) 1--2\,s ahead on the (vehicle, frame) pairs shared within a run, the shuffled-Doppler control (run 1, on the pairs it shares with LiDAR init), its line-of-sight and lateral parts (run 1), and the mean velocity error (m/s) at $t_c$ against the simulator on vehicles present in both models of a run.}
\label{tab:carla}
\centering\small
\setlength{\tabcolsep}{2.5pt}
\resizebox{\textwidth}{!}{%
\begin{tabular}{l ccc cc cc cc cc}
\toprule
 & \multicolumn{3}{c}{displacement, run 1} & \multicolumn{2}{c}{run 2} & \multicolumn{2}{c}{line of sight / lateral, run 1} & \multicolumn{2}{c}{vel.\ at $t_c$, run 1} & \multicolumn{2}{c}{run 2} \\
\cmidrule(lr){2-4}\cmidrule(lr){5-6}\cmidrule(lr){7-8}\cmidrule(lr){9-10}\cmidrule(lr){11-12}
scenario & LiDAR & \ours{} & shuffled & LiDAR & \ours{} & LiDAR & \ours{} & LiDAR & \ours{} & LiDAR & \ours{} \\
\midrule
s01 lead car brakes & 1.11 & \textbf{0.48} & 2.22 & 0.96 & \textbf{0.57} & 1.10 / 0.10 & 0.48 / 0.04 & 0.89 & \textbf{0.35} & 0.74 & \textbf{0.39} \\
s02 oncoming & 3.89 & \textbf{1.22} & 2.77 & 3.85 & \textbf{1.18} & 3.05 / 0.39 & 1.18 / 0.09 & 2.60 & \textbf{1.07} & 2.68 & \textbf{0.96} \\
s03 crossing & 7.65 & \textbf{2.15} & 3.94 & 7.23 & \textbf{0.48} & 7.27 / 2.37 & 0.79 / 1.99 & 5.54 & \textbf{1.67} & 5.88 & \textbf{0.42} \\
s04 cut-in & 2.02 & \textbf{1.76} & 1.96 & 2.03 & \textbf{1.78} & 1.16 / 1.65 & 0.06 / 1.76 & 1.29 & \textbf{1.11} & 1.30 & \textbf{1.12} \\
s05 night, rain & 0.48 & \textbf{0.26} & 3.27 & 0.56 & \textbf{0.33} & 0.46 / 0.13 & 0.16 / 0.18 & 0.36 & \textbf{0.18} & 0.45 & \textbf{0.22} \\
s06 mixed traffic & 4.66 & \textbf{0.35} & 9.61 & 4.79 & \textbf{0.31} & 2.58 / 0.15 & 0.35 / 0.10 & 2.59 & \textbf{0.34} & 4.10 & \textbf{0.62} \\
s07 highway & 5.68 & \textbf{1.10} & 13.70 & 5.37 & \textbf{0.61} & 5.68 / 0.80 & 0.42 / 0.25 & 4.52 & \textbf{0.29} & 3.32 & \textbf{0.50} \\
s08 stop and go & 4.49 & \textbf{4.28} & 5.41 & 4.66 & \textbf{4.41} & 4.49 / 0.17 & 4.28 / 0.18 & 0.30 & \textbf{0.23} & 0.39 & \textbf{0.25} \\
s09 left turn & 0.16 & \textbf{0.04} & 5.51 & 1.56 & \textbf{0.94} & 0.15 / 0.03 & 0.01 / 0.04 & 0.11 & \textbf{0.01} & 1.37 & \textbf{0.82} \\
s10 night, oncoming & 0.26 & \textbf{0.16} & 5.33 & 0.33 & \textbf{0.12} & 0.22 / 0.14 & 0.10 / 0.12 & 0.16 & \textbf{0.07} & 0.21 & \textbf{0.07} \\
s11 queue & 0.95 & \textbf{0.14} & 2.90 & 0.91 & \textbf{0.12} & 0.95 / 0.05 & 0.13 / 0.07 & 0.75 & \textbf{0.26} & 0.79 & \textbf{0.28} \\
s12 rain, cut-in & 1.75 & \textbf{1.45} & 4.65 & 1.64 & \textbf{1.57} & 0.48 / 1.68 & 0.07 / 1.45 & 0.56 & \textbf{0.32} & 0.47 & \textbf{0.40} \\
\bottomrule
\end{tabular}}
\end{table*}

\subsection{Second dataset: View-of-Delft}
\label{sec:supp:vod}
We evaluated View-of-Delft in three groups of 50-frame windows. Each group and its reporting rule were fixed before its training: the headline is the summary over all moving targets with the OmniHD-Scenes rule for moving objects; the summary without pedestrians and the per-class split are reported next to it, never instead of it.
The first group has eight windows and a shuffled-Doppler control; group A adds eleven windows, the primary test beyond the first group, and group B ten more, from clips shared with the earlier groups but with no shared frames.
Each group compares LiDAR init with \ours{} over two training runs (\cref{tab:vod}); intervals resample whole clips, since the windows of one clip are not independent.
The first group shows a clear gain.
In groups A and B the median still favors \ours{}, but the intervals include zero, and in five of the eleven windows of A the two runs disagree in sign: View-of-Delft gives weaker support than OmniHD-Scenes.
The gain sits mostly on cyclists and on the cars of the first group and of B; pedestrians, which the rigid-instance assumption does not fit, get slightly worse, and on A the pooled car error rises ($+7\%$, 11 cars in four windows).
A post-hoc check found that 9 of these 11 cars pass the moving cutoff (box speed above 1\,m/s over 0.1\,s) yet move only 0.03--0.30\,m/s over the next 1.5\,s, so the moving-object rule is sensitive to its time scale there.
Only the first group has a shuffled control. LiDAR init and \ours{} differ in both the initial velocity and the loss, so View-of-Delft does not separate the two.

\begin{table*}[t]
\caption{\textbf{View-of-Delft, forecast protocol.} Median over runs of the median displacement error 1.1--1.9\,s ahead on the pairs shared by the two models; median relative change over runs, 95\% clip-cluster bootstrap interval, runs where \ours{} is better (one run of the first eight has no target left without pedestrians). Per class on the pooled pairs, cars / cyclists / other vehicles / pedestrians: first eight 5.11 / 2.07 / 1.72 / 1.40 $\to$ 1.50 / 1.14 / 1.35 / 1.60\,m; A 1.21 / 2.24 / 1.90 / 1.31 $\to$ 1.30 / 1.69 / 1.95 / 1.41; B 2.13 / 1.56 / 1.20 / 0.76 $\to$ 1.53 / 1.19 / 0.64 / 0.84. Velocity error at $t_c$, first eight: mean 3.37 $\to$ 1.41\,m/s, 61 of 104 targets better.}
\label{tab:vod}
\centering\small\setlength{\tabcolsep}{3pt}
\resizebox{\ifdim\width>\textwidth\textwidth\else\width\fi}{!}{\begin{tabular}{l c c c c}
\toprule
group (windows / clips) & runs & LiDAR init $\to$ \ours{} (m) & all moving targets (headline) & without pedestrians \\
\midrule
first eight (8 / 6) & 16 & 2.26 $\to$ 1.35 & $-23\%$ [$-48$, $-9$], 13/16 & $-29\%$ [$-48$, $-9$], 15/16 \\
A (11 / 9) & 22 & 1.65 $\to$ 1.42 & $-11\%$ [$-39$, $+5$], 15/22 & $-18\%$ [$-41$, $+10$], 14/22 \\
B (10 / 7) & 20 & 2.11 $\to$ 1.88 & $-25\%$ [$-40$, $+17$], 14/20 & $-33\%$ [$-45$, $+15$], 15/20 \\
first eight + A (19 / 11; supplementary) & 38 & 1.81 $\to$ 1.39 & $-21\%$ [$-32$, $-5$], 28/38 & $-27\%$ [$-39$, $-9$], 29/38 \\
\midrule
shuffled Doppler vs.\ LiDAR init (first eight, one run) & 8 & 1.69 $\to$ 3.89 & $+115\%$, 0/8 & \\
\bottomrule
\end{tabular}}
\end{table*}

\subsection{Cross-machine checks}
\label{sec:supp:xmachine}
Three test scenes re-trained once on the A800 reproduce the A100 numbers within the run-to-run spread: on the pairs shared by both machines, LiDAR init 2.79 vs.\ 2.88\,m and \ours{} 1.71 vs.\ 1.62\,m on 933427 (117 pairs), 1.71 vs.\ 2.19 and 0.97 vs.\ 1.08\,m on 233404 (81 pairs), 5.29 vs.\ 5.48 and 0.83 vs.\ 0.78\,m on 733462 (54 pairs), \ie LiDAR init $-3$/$-22$/$-3\%$ and \ours{} $+6$/$-10$/$+7\%$ relative to the A100, against a run-to-run spread of $-14$/$-0$/$-31\%$ (LiDAR init) and $-33$/$+14$/$-34\%$ (\ours{}) on the A100; the change from LiDAR init to \ours{} is $-38$/$-43$/$-74\%$ here vs.\ $-44$/$-51$/$-81\%$ there, and the one difference above 20\% (233404, LiDAR init) goes against \ours{}.
On the development scene 633424 an A100 run differs more (LiDAR init 1.85 vs.\ 1.09\,m on the A800, \ours{} 0.84 vs.\ 0.74\,m).
Deformable AD-GS, retrained on the A800 for all 20 test scenes, matches its A100 runs: the median per-run change is $+0\%$ [$-2$, $+1$] (14.09 vs.\ 14.13\,m on 800 shared pairs).
The comparisons of \ours{} (A100) with point-wise Doppler (A800) in Tab.~2 of the paper therefore do not reflect the machine.

\section{Downstream use of the corrected motion}
\label{sec:supp:H}
\label{sec:supp:downstream}
A check fixed before its computation scored two downstream uses of the forecast, the minimum gap to other vehicles and brake warnings, and the forecast front surface against the held-out LiDAR, on 54 runs (18 development, 36 test).
The error of the minimum gap between the ego vehicle and each other vehicle over the next 1--2\,s falls from 1.16\,m with LiDAR init to 0.19\,m with \ours{} ($-77\%$, 50 of 54 runs), but the training-free LiDAR+radar line already reaches 0.16\,m.
The scenes contain no ground-truth conflict closer than 2\,m, so no safety decision can change; brake warnings (time to collision below 2\,s) are wrong 28 times with LiDAR init and 21 times with \ours{}.
The error of the held-out LiDAR front surface 1--2\,s ahead falls by 28\% (42 of 54 runs), short of the pre-registered 30\% in 80\% of the runs.

\section{Pre-registered variants and checks}
\label{sec:supp:ledger}
The forecasting experiments run after the method was fixed on the development scenes were registered before their runs: the variants, the rule for which pairs count and the decision rule were committed first, and later revisions of decision rules are recorded together with what had been seen when they were made (\eg, the visual variants, revised after interim numbers).
The method reported in the paper was fixed before the test scenes were run.
Each registered experiment is reported with its rule in the section it belongs to: the test-scene comparison, anchored LiDAR and the ground-truth lines (\cref{sec:supp:forecast}), lost vehicles (\cref{sec:supp:lost}), the detector and tracker (\cref{sec:supp:tracker}), the dense protocol on the development scenes, on the test scenes and on KITTI (\cref{sec:supp:dense,sec:supp:dense_heldout,sec:supp:kitti}), point-wise Doppler (\cref{sec:supp:pointwise}), the checks of the training damage (\cref{sec:supp:density,sec:supp:unified,sec:supp:readout,sec:supp:override}), the radar controls (\cref{sec:supp:tm50,sec:supp:round3,sec:supp:sensitivity,sec:supp:abl2,sec:supp:thin}), the calibrated radar defects and View-of-Delft (\cref{sec:supp:carla,sec:supp:vod}), the cross-machine checks (\cref{sec:supp:xmachine}) and the downstream use (\cref{sec:supp:downstream}).
\Cref{tab:ledger} lists the five registered variants of \ours{} that have no section of their own; none of them met its rule, and none was adopted.

\begin{table*}[t]
\caption{\textbf{Pre-registered variants of \ours{} that were not adopted.} OmniHD-Scenes development scenes unless stated; each variant is compared with \ours{} on the shared pairs 1.1--1.9\,s ahead. Negative is better for the variant.}
\label{tab:ledger}
\centering\footnotesize\setlength{\tabcolsep}{4pt}
\begin{tabular}{p{0.23\textwidth} p{0.21\textwidth} p{0.34\textwidth} p{0.14\textwidth}}
\toprule
Variant & Pre-registered rule & Outcome (median relative change, 95\% scene-cluster CI, runs or scenes better) & Verdict \\
\midrule
\ours{} + velocity anchor to its own initialization & adopt if $\le -10\%$ vs.\ \ours{} and $\ge 4$ of 6 scenes & $+24\%$ [$-22$, $+43$], 2/6 & fail, not adopted \\
\ours{} with 1\,s radar window for the initial velocity & adopt if $\le -10\%$ vs.\ \ours{} and $\ge 8$ of 12 runs better; accelerating vehicles reported; an adopted variant must also be $\le -15\%$ vs.\ the LiDAR+radar line on the test scenes & $+7\%$ [$+1$, $+18$], 2/12 & fail \\
\ours{} with recency-weighted Doppler loss ($\tau = 1$\,s) & same & $+2\%$ [$-6$, $+39$], 6/12 & fail \\
Frozen fused velocity (appearance only) & same & $+20\%$ [$+1$, $+47$], 2/12 & fail \\
\ours{} + LiDAR depth as a visual variant, test scenes & adopt if forecast box LPIPS $\le -5\%$ in $\ge 2/3$ of the scenes and the forecast is non-inferior & box LPIPS $+1\%$; forecast $+22\%$ & not adopted \\
\bottomrule
\end{tabular}
\end{table*}


{
    \small
\begin{thebibliography}{65}
\providecommand{\natexlab}[1]{#1}
\providecommand{\url}[1]{\texttt{#1}}
\expandafter\ifx\csname urlstyle\endcsname\relax
  \providecommand{\doi}[1]{doi: #1}\else
  \providecommand{\doi}{doi: \begingroup \urlstyle{rm}\Url}\fi

\bibitem[Agro et~al.(2024)Agro, Sykora, Casas, Gilles, and Urtasun]{UnO}
Ben Agro, Quinlan Sykora, Sergio Casas, Thomas Gilles, and Raquel Urtasun.
\newblock {UnO}: Unsupervised occupancy fields for perception and forecasting.
\newblock In \emph{CVPR}, 2024.

\bibitem[Asiimwe and Vondrick(2025)]{EvoGS}
Arnold~Caleb Asiimwe and Carl Vondrick.
\newblock {4D Gaussian Splatting as a Learned Dynamical System}.
\newblock \emph{arXiv preprint arXiv:2512.19648}, 2025.

\bibitem[Borts et~al.(2024)Borts, Liang, Br{\"o}dermann, Ramazzina, Walz,
  Palladin, Sun, Bruggemann, Sakaridis, Van~Gool, Bijelic, and
  Heide]{RadarFields}
David Borts, Erich Liang, Tim Br{\"o}dermann, Andrea Ramazzina, Stefanie Walz,
  Edoardo Palladin, Jipeng Sun, David Bruggemann, Christos Sakaridis, Luc
  Van~Gool, Mario Bijelic, and Felix Heide.
\newblock Radar fields: Frequency-space neural scene representations for {FMCW}
  radar.
\newblock In \emph{SIGGRAPH (Conference Papers)}, 2024.

\bibitem[Caesar et~al.(2020)Caesar, Bankiti, Lang, Vora, Liong, Xu, Krishnan,
  Pan, Baldan, and Beijbom]{nuScenes}
Holger Caesar, Varun Bankiti, Alex~H. Lang, Sourabh Vora, Venice~Erin Liong,
  Qiang Xu, Anush Krishnan, Yu Pan, Giancarlo Baldan, and Oscar Beijbom.
\newblock {nuScenes}: A multimodal dataset for autonomous driving.
\newblock In \emph{CVPR}, 2020.

\bibitem[Chen et~al.(2026)Chen, Huang, and Bagchi]{GEM}
Cheng Chen, Hao Huang, and Saurabh Bagchi.
\newblock {GEM}: Gaussian evolution model for occupancy forecasting and motion
  planning.
\newblock \emph{arXiv preprint arXiv:2605.17682}, 2026.

\bibitem[Chen et~al.(2023)Chen, Gu, Jiang, Zhu, and Zhang]{PVG}
Yurui Chen, Chun Gu, Junzhe Jiang, Xiatian Zhu, and Li Zhang.
\newblock {Periodic Vibration Gaussian: Dynamic Urban Scene Reconstruction and
  Real-time Rendering}.
\newblock \emph{arXiv preprint arXiv:2311.18561}, 2023.

\bibitem[Chen et~al.(2025)Chen, Yang, Huang, de~Lutio, Martinez~Esturo,
  Ivanovic, Litany, Gojcic, Fidler, Pavone, Song, and Wang]{OmniRe}
Ziyu Chen, Jiawei Yang, Jiahui Huang, Riccardo de Lutio, Janick
  Martinez~Esturo, Boris Ivanovic, Or Litany, Zan Gojcic, Sanja Fidler, Marco
  Pavone, Li Song, and Yue Wang.
\newblock {OmniRe}: Omni urban scene reconstruction.
\newblock In \emph{ICLR}, 2025.

\bibitem[Cheng et~al.(2026)Cheng, Di, Li, Liu, and Liang]{RadarMP}
Ruiqi Cheng, Huijun Di, Jian Li, Feng Liu, and Wei Liang.
\newblock {RadarMP}: Motion perception for {4D} mmwave radar in autonomous
  driving.
\newblock In \emph{AAAI}, 2026.

\bibitem[Ding et~al.(2023)Ding, Palffy, Gavrila, and Lu]{CMFlow}
Fangqiang Ding, Andras Palffy, Dariu~M. Gavrila, and Chris~Xiaoxuan Lu.
\newblock Hidden gems: {4D} radar scene flow learning using cross-modal
  supervision.
\newblock In \emph{CVPR}, 2023.

\bibitem[Dosovitskiy et~al.(2017)Dosovitskiy, Ros, Codevilla, L{\'o}pez, and
  Koltun]{CARLA}
Alexey Dosovitskiy, German Ros, Felipe Codevilla, Antonio L{\'o}pez, and
  Vladlen Koltun.
\newblock {CARLA}: An open urban driving simulator.
\newblock In \emph{CoRL}, pages 1--16, 2017.

\bibitem[Fu et~al.(2026)Fu, Xiang, and Zhao]{IterFlow}
Jingyun Fu, Zhiyu Xiang, and Na Zhao.
\newblock Weakly supervised cross-modal learning for {4D} radar scene flow
  estimation.
\newblock In \emph{ICML}, 2026.

\bibitem[Gao et~al.(2022)Gao, Li, Tulsiani, Russell, and Kanazawa]{DyCheck}
Hang Gao, Ruilong Li, Shubham Tulsiani, Bryan Russell, and Angjoo Kanazawa.
\newblock {Monocular Dynamic View Synthesis: A Reality Check}.
\newblock In \emph{NeurIPS}, 2022.

\bibitem[Geiger et~al.(2012)Geiger, Lenz, and Urtasun]{KITTI}
Andreas Geiger, Philip Lenz, and Raquel Urtasun.
\newblock Are we ready for autonomous driving? {The KITTI} vision benchmark
  suite.
\newblock In \emph{CVPR}, 2012.

\bibitem[Guo et~al.(2026)Guo, Hsu, Ding, and Zhang]{UncertaintyMatters}
Fengzhi Guo, Chih-Chuan Hsu, Sihao Ding, and Cheng Zhang.
\newblock Uncertainty matters in dynamic gaussian splatting for monocular {4D}
  reconstruction.
\newblock In \emph{ICLR}, 2026.

\bibitem[Guo et~al.(2025)Guo, Aguilar, Talbot, Tuna, Hutter, and
  Cadena]{CaRLiV}
Landson Guo, Andres M.~Diaz Aguilar, William Talbot, Turcan Tuna, Marco Hutter,
  and Cesar Cadena.
\newblock {CaRLi-V: Camera-RADAR-LiDAR Point-Wise 3D Velocity Estimation}.
\newblock \emph{arXiv preprint arXiv:2511.01383}, 2025.

\bibitem[Han et~al.(2025)Han, Jia, Li, Wang, Ivanovic, You, Liu, Wang, Pavone,
  Feng, and Li]{EUVS}
Xiangyu Han, Zhen Jia, Boyi Li, Yan Wang, Boris Ivanovic, Yurong You, Lingjie
  Liu, Yue Wang, Marco Pavone, Chen Feng, and Yiming Li.
\newblock Extrapolated urban view synthesis benchmark.
\newblock In \emph{ICCV}, 2025.

\bibitem[Han et~al.(2026)Han, Wu, Zhang, Ghaffari, and Wang]{RIGS}
Zeyu Han, Junzhe Wu, Fang Zhang, Maani Ghaffari, and Jianqiang Wang.
\newblock {RIGS}: Radar-informed gaussian splatting for uncertainty-aware {3D}
  occupancy and motion prediction.
\newblock In \emph{ECCV}, 2026.

\bibitem[Hess et~al.(2025)Hess, Lindstr{\"o}m, Fatemi, Petersson, and
  Svensson]{SplatAD}
Georg Hess, Carl Lindstr{\"o}m, Maryam Fatemi, Christoffer Petersson, and
  Lennart Svensson.
\newblock {SplatAD}: Real-time lidar and camera rendering with {3D} gaussian
  splatting for autonomous driving.
\newblock In \emph{CVPR}, 2025.

\bibitem[Huang et~al.(2026)Huang, Wei, Zheng, An, Lu, Zhan, Tomizuka, Keutzer,
  and Zhang]{S3Gaussian}
Nan Huang, Xiaobao Wei, Wenzhao Zheng, Pengju An, Ming Lu, Wei Zhan, Masayoshi
  Tomizuka, Kurt Keutzer, and Shanghang Zhang.
\newblock {S$^3$Gaussian}: Self-supervised street gaussians for autonomous
  driving.
\newblock In \emph{ICRA}, 2026.

\bibitem[Huang et~al.(2024)Huang, Miller, Prabhakara, Jin, Laroia, Kolter, and
  Rowe]{DART}
Tianshu Huang, John Miller, Akarsh Prabhakara, Tao Jin, Tarana Laroia, Zico
  Kolter, and Anthony Rowe.
\newblock {DART}: Implicit doppler tomography for radar novel view synthesis.
\newblock In \emph{CVPR}, 2024.

\bibitem[Karaev et~al.(2025)Karaev, Makarov, Wang, Neverova, Vedaldi, and
  Rupprecht]{CoTracker3}
Nikita Karaev, Iurii Makarov, Jianyuan Wang, Natalia Neverova, Andrea Vedaldi,
  and Christian Rupprecht.
\newblock {CoTracker3}: Simpler and better point tracking by pseudo-labelling
  real videos.
\newblock In \emph{ICCV}, 2025.

\bibitem[Karhade et~al.(2026)Karhade, Keetha, Zhang, Gupta, Sharma, Scherer,
  and Ramanan]{Any4D}
Jay Karhade, Nikhil Keetha, Yuchen Zhang, Tanisha Gupta, Akash Sharma,
  Sebastian Scherer, and Deva Ramanan.
\newblock {Any4D}: Unified feed-forward metric {4D} reconstruction.
\newblock In \emph{CVPR}, 2026.

\bibitem[Keidar et~al.(2026)Keidar, Borreda, Nandakumar, and Litany]{DyRAD}
Merav Keidar, Tomer Borreda, Rajalakshmi Nandakumar, and Or Litany.
\newblock {DyRAD}: Radar novel view synthesis for dynamic driving scenes.
\newblock \emph{arXiv preprint arXiv:2609.39841}, 2026.

\bibitem[Kellner et~al.(2014)Kellner, Barjenbruch, Klappstein, Dickmann, and
  Dietmayer]{KellnerDoppler}
Dominik Kellner, Michael Barjenbruch, Jens Klappstein, J{\"u}rgen Dickmann, and
  Klaus Dietmayer.
\newblock Instantaneous full-motion estimation of arbitrary objects using dual
  {Doppler} radar.
\newblock In \emph{IEEE Intelligent Vehicles Symposium (IV)}, pages 324--329,
  2014.

\bibitem[Kerbl et~al.(2023)Kerbl, Kopanas, Leimk{\"u}hler, and
  Drettakis]{Kerbl3DGS}
Bernhard Kerbl, Georgios Kopanas, Thomas Leimk{\"u}hler, and George Drettakis.
\newblock {3D} gaussian splatting for real-time radiance field rendering.
\newblock \emph{ACM Transactions on Graphics}, 42\penalty0 (4), 2023.

\bibitem[Kim et~al.(2026{\natexlab{a}})Kim, Kim, Choi, Roh, and Han]{PhysGaia}
Mijeong Kim, Gunhee Kim, Jungyoon Choi, Wonjae Roh, and Bohyung Han.
\newblock {PhysGaia}: A physics-aware benchmark with multi-body interactions
  for dynamic novel view synthesis.
\newblock In \emph{CVPR}, 2026{\natexlab{a}}.

\bibitem[Kim et~al.(2026{\natexlab{b}})Kim, Kim, and Han]{GP4DGS}
Mijeong Kim, Jungtaek Kim, and Bohyung Han.
\newblock {GP-4DGS}: Probabilistic {4D} gaussian splatting from monocular video
  via variational gaussian processes.
\newblock In \emph{CVPR}, 2026{\natexlab{b}}.

\bibitem[Kung et~al.(2025)Kung, Harisha, Vasudevan, Eid, and
  Skinner]{RadarSplat}
Pou-Chun Kung, Skanda Harisha, Ram Vasudevan, Aline Eid, and Katherine~A.
  Skinner.
\newblock {RadarSplat}: Radar gaussian splatting for high-fidelity data
  synthesis and {3D} reconstruction of autonomous driving scenes.
\newblock In \emph{ICCV}, 2025.

\bibitem[Lang et~al.(2019)Lang, Vora, Caesar, Zhou, Yang, and
  Beijbom]{PointPillars}
Alex~H. Lang, Sourabh Vora, Holger Caesar, Lubing Zhou, Jiong Yang, and Oscar
  Beijbom.
\newblock {PointPillars}: Fast encoders for object detection from point clouds.
\newblock In \emph{CVPR}, 2019.

\bibitem[Lee et~al.(2026)Lee, Kim, Kim, Kim, and Park]{FreeTimeGSpp}
Lucas~Yunkyu Lee, Soonho Kim, Youngwook Kim, Sangmin Kim, and Jaesik Park.
\newblock {FreeTimeGS++: Secrets of Dynamic Gaussian Splatting and Their
  Principles}.
\newblock \emph{arXiv preprint arXiv:2605.03337}, 2026.

\bibitem[Liang et~al.(2026)Liang, Kong, Yan, Liu, Yang, Huang, Yin, Zuo, Hu,
  Zhu, Lu, Liu, Jiang, Li, Li, Zhuo, Ng, Cottereau, Gao, Pan, Ooi, and
  Liu]{WorldLens}
Ao Liang, Lingdong Kong, Tianyi Yan, Hongsi Liu, Wesley Yang, Ziqi Huang, Wei
  Yin, Jialong Zuo, Yixuan Hu, Dekai Zhu, Dongyue Lu, Youquan Liu, Guangfeng
  Jiang, Linfeng Li, Xiangtai Li, Long Zhuo, Lai~Xing Ng, Benoit~R. Cottereau,
  Changxin Gao, Liang Pan, Wei~Tsang Ooi, and Ziwei Liu.
\newblock {WorldLens}: Full-spectrum evaluations of driving world models in
  real world.
\newblock In \emph{CVPR}, 2026.

\bibitem[Ljungbergh et~al.(2024)Ljungbergh, Tonderski, Johnander, Caesar,
  {\AA}str{\"o}m, Felsberg, and Petersson]{NeuroNCAP}
William Ljungbergh, Adam Tonderski, Joakim Johnander, Holger Caesar, Kalle
  {\AA}str{\"o}m, Michael Felsberg, and Christoffer Petersson.
\newblock {NeuroNCAP}: Photorealistic closed-loop safety testing for autonomous
  driving.
\newblock In \emph{ECCV}, 2024.

\bibitem[Long et~al.(2021)Long, Morris, Liu, Castro, Chakravarty, and
  Narayanan]{FullVelocityRadarCam}
Yunfei Long, Daniel Morris, Xiaoming Liu, Marcos Castro, Punarjay Chakravarty,
  and Praveen Narayanan.
\newblock Full-velocity radar returns by radar-camera fusion.
\newblock In \emph{ICCV}, 2021.

\bibitem[Lu and Zhao(2026)]{VeloGauss}
Nengbo Lu and Bin Zhao.
\newblock {VeloGauss}: Learning physically consistent gaussian velocity fields
  from videos.
\newblock In \emph{ICME}, 2026.

\bibitem[Palffy et~al.(2022)Palffy, Pool, Baratam, Kooij, and Gavrila]{VoD}
Andras Palffy, Ewoud Pool, Srimannarayana Baratam, Julian F.~P. Kooij, and
  Dariu~M. Gavrila.
\newblock Multi-class road user detection with {3+1D} radar in the
  {View-of-Delft} dataset.
\newblock \emph{IEEE Robotics and Automation Letters}, 7\penalty0 (2):\penalty0
  4961--4968, 2022.

\bibitem[Papais et~al.(2026)Papais, Wang, Jain, Rezaei, and
  Waslander]{BeyondSight}
Sandro Papais, Letian Wang, Mudit Jain, Behnaz Rezaei, and Steven~L. Waslander.
\newblock {BeyondSight}: Object permanence for end-to-end autonomous driving.
\newblock In \emph{ECCV}, 2026.

\bibitem[Peng et~al.(2025)Peng, Zhang, Wang, Xu, Xie, Zheng, Keutzer, Tomizuka,
  and Zhan]{DeSiReGS}
Chensheng Peng, Chengwei Zhang, Yixiao Wang, Chenfeng Xu, Yichen Xie, Wenzhao
  Zheng, Kurt Keutzer, Masayoshi Tomizuka, and Wei Zhan.
\newblock {DeSiRe-GS}: {4D} street gaussians for static-dynamic decomposition
  and surface reconstruction for urban driving scenes.
\newblock In \emph{CVPR}, 2025.

\bibitem[Prutsch et~al.(2026)Prutsch, Fruhwirth-Reisinger, Schinagl, and
  Possegger]{SHARP}
Alexander Prutsch, Christian Fruhwirth-Reisinger, David Schinagl, and Horst
  Possegger.
\newblock {SHARP}: Short-window streaming for accurate and robust prediction in
  motion forecasting.
\newblock In \emph{CVPR}, 2026.

\bibitem[Ravi et~al.(2025)Ravi, Gabeur, Hu, Hu, Ryali, Ma, Khedr, R{\"a}dle,
  Rolland, Gustafson, Mintun, Pan, Alwala, Carion, Wu, Girshick, Doll{\'a}r,
  and Feichtenhofer]{SAM2}
Nikhila Ravi, Valentin Gabeur, Yuan-Ting Hu, Ronghang Hu, Chaitanya Ryali,
  Tengyu Ma, Haitham Khedr, Roman R{\"a}dle, Chloe Rolland, Laura Gustafson,
  Eric Mintun, Junting Pan, Kalyan~Vasudev Alwala, Nicolas Carion, Chao-Yuan
  Wu, Ross Girshick, Piotr Doll{\'a}r, and Christoph Feichtenhofer.
\newblock {SAM 2}: Segment anything in images and videos.
\newblock In \emph{ICLR}, 2025.

\bibitem[Singh et~al.(2020)Singh, Sil, and Sharma]{InstantVelocityHeading}
Nihal Singh, Dibakar Sil, and Ankit Sharma.
\newblock {Parallelized Instantaneous Velocity and Heading Estimation of
  Objects using Single Imaging Radar}.
\newblock \emph{arXiv preprint arXiv:2012.12618}, 2020.

\bibitem[Song et~al.(2026{\natexlab{a}})Song, Liu, and Skinner]{CRISP}
Jingyu Song, Yi Liu, and Katherine~A. Skinner.
\newblock {CRISP: A Spatiotemporal Camera-Radar Backbone for Driving via
  Forecasting-Based World-Model Pretraining}.
\newblock \emph{arXiv preprint arXiv:2607.04541}, 2026{\natexlab{a}}.

\bibitem[Song et~al.(2026{\natexlab{b}})Song, He, Zhang, Fu, Zhao, Yang, Jiang,
  Huang, and Yang]{Envision4D}
Qi Song, Yifei He, Chi Zhang, Zheng Fu, Xuhe Zhao, Mengmeng Yang, Kun Jiang,
  Rui Huang, and Diange Yang.
\newblock {Envision4D}: Envisioning visual futures via feed-forward {4D}
  gaussian splatting for autonomous driving.
\newblock \emph{arXiv preprint arXiv:2606.10656}, 2026{\natexlab{b}}.

\bibitem[Su et~al.(2026)Su, Wu, Peng, Deng, Liu, and Wang]{DIALGS}
Chenpeng Su, Wenhua Wu, Chensheng Peng, Tianchen Deng, Zhe Liu, and Hesheng
  Wang.
\newblock {DIAL-GS}: Dynamic instance aware reconstruction for label-free
  street scenes with {4D} gaussian splatting.
\newblock In \emph{ICRA}, 2026.

\bibitem[Sun et~al.(2020)Sun, Kretzschmar, Dotiwalla, Chouard, Patnaik, Tsui,
  et~al.]{Waymo}
Pei Sun, Henrik Kretzschmar, Xerxes Dotiwalla, Aurelien Chouard, Vijaysai
  Patnaik, Paul Tsui, et~al.
\newblock Scalability in perception for autonomous driving: {Waymo} open
  dataset.
\newblock In \emph{CVPR}, 2020.

\bibitem[Sun and Hariharan(2023)]{DynamoDepth}
Yihong Sun and Bharath Hariharan.
\newblock {Dynamo-Depth}: Fixing unsupervised depth estimation for dynamical
  scenes.
\newblock In \emph{NeurIPS}, 2023.

\bibitem[Sykora et~al.(2026)Sykora, Biswas, Diehl, Cunningham, Gilles, and
  Urtasun]{TriO}
Quinlan Sykora, Sourav Biswas, Christopher Diehl, Andrew Cunningham, Thomas
  Gilles, and Raquel Urtasun.
\newblock {TriO}: Tri-modal unsupervised occupancy world model for anything
  perception.
\newblock In \emph{ECCV}, 2026.

\bibitem[Tan et~al.(2026)Tan, Xie, Huang, Luo, Li, Wang, Guan, and
  Li]{PhysConsistent4D}
Bowyn Tan, Yutong Xie, Bai Huang, Fan Luo, Xiao Li, Naizheng Wang, Yang Guan,
  and Shengbo~Eben Li.
\newblock Towards physically consistent {4D} scene reconstruction for
  closed-loop autonomous driving simulation.
\newblock \emph{arXiv preprint arXiv:2605.21032}, 2026.

\bibitem[Tang et~al.(2025)Tang, Zhuo, Wang, Zheng, Huang, Zheng, Chen, and
  Lu]{FourDRadarGS}
Xiao Tang, Guirong Zhuo, Cong Wang, Boyuan Zheng, Minqing Huang, Lianqing
  Zheng, Long Chen, and Shouyi Lu.
\newblock {4DRadar-GS: Self-Supervised Dynamic Driving Scene Reconstruction
  with 4D Radar}.
\newblock \emph{arXiv preprint arXiv:2509.12931}, 2025.

\bibitem[Tonderski et~al.(2024)Tonderski, Lindstr{\"o}m, Hess, Ljungbergh,
  Svensson, and Petersson]{NeuRAD}
Adam Tonderski, Carl Lindstr{\"o}m, Georg Hess, William Ljungbergh, Lennart
  Svensson, and Christoffer Petersson.
\newblock {NeuRAD}: Neural rendering for autonomous driving.
\newblock In \emph{CVPR}, 2024.

\bibitem[Wang et~al.(2026)Wang, Rim, Tian, Lao, Wong, and
  Sundaramoorthi]{ODEGS}
Daniel Wang, Patrick Rim, Tian Tian, Dong Lao, Alex Wong, and Ganesh
  Sundaramoorthi.
\newblock {ODE-GS}: Latent {ODEs} for dynamic scene extrapolation with {3D}
  gaussian splatting.
\newblock In \emph{ICLR}, 2026.

\bibitem[Wang et~al.(2025)Wang, Che, Chen, Yang, Goli, Manivasagam, and
  Urtasun]{Flux4D}
Jingkang Wang, Henry Che, Yun Chen, Ze Yang, Lily Goli, Sivabalan Manivasagam,
  and Raquel Urtasun.
\newblock {Flux4D}: Flow-based unsupervised {4D} reconstruction.
\newblock In \emph{NeurIPS}, 2025.

\bibitem[Wang and Miller(2026)]{ThreeDGSRealSurfaces}
Songhe Wang and David~Johnathan Miller.
\newblock When {3D} gaussian splatting recovers real surfaces.
\newblock In \emph{ECCV}, 2026.

\bibitem[Weng et~al.(2020)Weng, Wang, Held, and Kitani]{AB3DMOT}
Xinshuo Weng, Jianren Wang, David Held, and Kris Kitani.
\newblock {3D} multi-object tracking: A baseline and new evaluation metrics.
\newblock In \emph{IROS}, 2020.

\bibitem[Xie et~al.(2026)Xie, Lisus, and Barfoot]{DopplerTracking}
Eric Xie, Daniil Lisus, and Timothy~D. Barfoot.
\newblock Do spinning radar doppler velocity measurements improve vehicle
  detection and tracking?
\newblock \emph{arXiv preprint arXiv:2609.21000}, 2026.

\bibitem[Xu et~al.(2025)Xu, Deng, Fan, Wang, Xie, and Yang]{ADGS}
Jiawei Xu, Kai Deng, Zexin Fan, Shenlong Wang, Jin Xie, and Jian Yang.
\newblock {AD-GS}: Object-aware b-spline gaussian splatting for self-supervised
  autonomous driving.
\newblock In \emph{ICCV}, 2025.

\bibitem[Yan et~al.(2024)Yan, Lin, Zhou, Wang, Sun, Zhan, Lang, Zhou, and
  Peng]{StreetGaussians}
Yunzhi Yan, Haotong Lin, Chenxu Zhou, Weijie Wang, Haiyang Sun, Kun Zhan,
  Xianpeng Lang, Xiaowei Zhou, and Sida Peng.
\newblock Street gaussians: Modeling dynamic urban scenes with gaussian
  splatting.
\newblock In \emph{ECCV}, 2024.

\bibitem[Yang et~al.(2024{\natexlab{a}})Yang, Ivanovic, Litany, Weng, Kim, Li,
  Che, Xu, Fidler, Pavone, and Wang]{EmerNeRF}
Jiawei Yang, Boris Ivanovic, Or Litany, Xinshuo Weng, Seung~Wook Kim, Boyi Li,
  Tong Che, Danfei Xu, Sanja Fidler, Marco Pavone, and Yue Wang.
\newblock {EmerNeRF}: Emergent spatial-temporal scene decomposition via
  self-supervision.
\newblock In \emph{ICLR}, 2024{\natexlab{a}}.

\bibitem[Yang et~al.(2025)Yang, Huang, Chen, Wang, Li, You, Sharma, Igl,
  Karkus, Xu, Ivanovic, Wang, and Pavone]{STORM}
Jiawei Yang, Jiahui Huang, Yuxiao Chen, Yan Wang, Boyi Li, Yurong You, Apoorva
  Sharma, Maximilian Igl, Peter Karkus, Danfei Xu, Boris Ivanovic, Yue Wang,
  and Marco Pavone.
\newblock {STORM}: Spatio-temporal reconstruction model for large-scale outdoor
  scenes.
\newblock In \emph{ICLR}, 2025.

\bibitem[Yang et~al.(2024{\natexlab{b}})Yang, Kang, Huang, Zhao, Xu, Feng, and
  Zhao]{DepthAnythingV2}
Lihe Yang, Bingyi Kang, Zilong Huang, Zhen Zhao, Xiaogang Xu, Jiashi Feng, and
  Hengshuang Zhao.
\newblock Depth anything {V2}.
\newblock In \emph{NeurIPS}, 2024{\natexlab{b}}.

\bibitem[Zhang et~al.(2026{\natexlab{a}})Zhang, Li, Wang, and Wen]{RF4D}
Jiarui Zhang, Zhihao Li, Chong Wang, and Bihan Wen.
\newblock {RF4D}: Neural radar fields for novel view synthesis in outdoor
  dynamic scenes.
\newblock In \emph{CVPR}, 2026{\natexlab{a}}.

\bibitem[Zhang et~al.(2018)Zhang, Isola, Efros, Shechtman, and Wang]{LPIPS}
Richard Zhang, Phillip Isola, Alexei~A. Efros, Eli Shechtman, and Oliver Wang.
\newblock {The Unreasonable Effectiveness of Deep Features as a Perceptual
  Metric}.
\newblock In \emph{CVPR}, 2018.

\bibitem[Zhang et~al.(2026{\natexlab{b}})Zhang, Xiao, Huang, Zheng, and
  Zhang]{SE3BSplineGS}
Xuankai Zhang, Junjin Xiao, Shangwei Huang, Wei-shi Zheng, and Qing Zhang.
\newblock Learning explicit continuous motion representation for dynamic
  gaussian splatting from monocular videos.
\newblock In \emph{CVPR}, 2026{\natexlab{b}}.

\bibitem[Zheng et~al.(2024)Zheng, Yang, Lin, Ai, Liu, Lu, Liu, Ren, Mo, Bai,
  Bai, Ma, and Zhu]{OmniHDScenes}
Lianqing Zheng, Long Yang, Qunshu Lin, Wenjin Ai, Minghao Liu, Shouyi Lu,
  Jianan Liu, Hongze Ren, Jingyue Mo, Xiaokai Bai, Jie Bai, Zhixiong Ma, and
  Xichan Zhu.
\newblock {OmniHD-Scenes}: A next-generation multimodal dataset for autonomous
  driving.
\newblock \emph{arXiv preprint arXiv:2412.10734}, 2024.
\newblock accepted to IEEE TPAMI.

\bibitem[Zhou et~al.(2024)Zhou, Shao, Xu, Bai, Qiu, Liu, Wang, Geiger, and
  Liao]{HUGS}
Hongyu Zhou, Jiahao Shao, Lu Xu, Dongfeng Bai, Weichao Qiu, Bingbing Liu, Yue
  Wang, Andreas Geiger, and Yiyi Liao.
\newblock {HUGS}: Holistic urban {3D} scene understanding via gaussian
  splatting.
\newblock In \emph{CVPR}, 2024.

\bibitem[Zhou et~al.(2026)Zhou, Lin, Wang, Lu, Bai, Liu, Wang, Geiger, and
  Liao]{HUGSIM}
Hongyu Zhou, Longzhong Lin, Jiabao Wang, Yichong Lu, Dongfeng Bai, Bingbing
  Liu, Yue Wang, Andreas Geiger, and Yiyi Liao.
\newblock {HUGSIM}: A real-time, photo-realistic and closed-loop simulator for
  autonomous driving.
\newblock \emph{IEEE Transactions on Pattern Analysis and Machine
  Intelligence}, 2026.
\newblock doi:10.1109/TPAMI.2025.3647952.

\end{thebibliography}
}
\end{document}